%% file: main.tex
\documentclass{article}
\usepackage[margin=1in]{geometry}
\usepackage[utf8]{inputenc}
\usepackage{natbib}
\usepackage{authblk, caption, floatrow}
\usepackage{palatino}
\usepackage{booktabs}
\usepackage{ifthen}
\usepackage{enumitem}
\usepackage{comment}
\newboolean{ARXIV}  
\setboolean{ARXIV}{True}
\include{defs}

\usepackage[dvipsnames]{xcolor}
\definecolor{avocado}{HTML}{568203}

\title{A reliable AI-powered Kaplan-Meier estimator}
\author[1]{Rebecca Farina}
\author[2]{Allen Goodman}
\author[3]{Nikita Makarov}
\author[4]{Clara Fannjiang}

\affil[1]{Department of Statistics and Data Science, Carnegie Mellon University}
\affil[2]{OpenAI}
\affil[3]{Reversal}
\affil[4]{Prescient Design, Genentech}

\date{}

\begin{document}

\maketitle

\begin{abstract}
A major failure mode for clinical trials is enrolling too few patients to draw meaningful conclusions, particularly when the outcome of interest is an \emph{event time}---the duration of time until some adverse event, such as a cardiac event or cancer progression---which we may not observe for every patient.
Suppose one also has access to the covariates of many more individuals from the same population, who are not in the trial and whose outcomes are unknown.
We describe a nonparametric estimator for the population survival function, the \emph{AI-powered Kaplan-Meier estimator}, that combines the trial data, the covariates of these \emph{covariate-only} individuals, and any machine-learning predictor of event times.
The estimator builds upon the celebrated Kaplan-Meier estimator \citep{kaplan1958nonparametric} and inherits its favorable statistical properties: it is a uniformly consistent and asymptotically normal estimator of the population survival function, regardless of the event-time predictor used.
At the same time, the AI-powered Kaplan-Meier estimator leverages information contained in the event-time predictions to exhibit a larger effective sample size, and therefore tighter confidence intervals, than the Kaplan-Meier estimator based on the trial data alone.
The better the predictions, the greater this boost in effective sample size, which enables investigators to translate advances in prediction into improved statistical power.
The approach naturally yields analogous AI-powered estimators for scalar quantities derived from the survival function, such as the median survival time and the restricted mean survival time.
We demonstrate the benefits of the AI-powered Kaplan-Meier estimator on tabular, histopathology, and radiography datasets, with a suite of event-time predictors ranging from Cox models to tabular and vision foundation models.
\end{abstract}

\section{Introduction}

A long-standing challenge in conducting clinical trials is enrolling enough patients to draw meaningful conclusions \citep{Prescott1999-jv, McDonald2006-go, Fogel2018-vs}.
This challenge is amplified for trials that evaluate \emph{event time}, or the time until a patient experiences some adverse event, such as a cardiac event, vision loss, cancer progression, or death.
Some events can take years to occur, in which case it is typical for some patients to either leave the trial or not experience the event before the trial ends.
The result is \emph{censored} data: we observe the event times for some patients, but for other patients, we only have their \emph{censoring time}: the time at which we stopped being able to observe them, which is a lower bound on their event time.

\begin{figure}[!t]
\centering
\includegraphics[width=\textwidth]{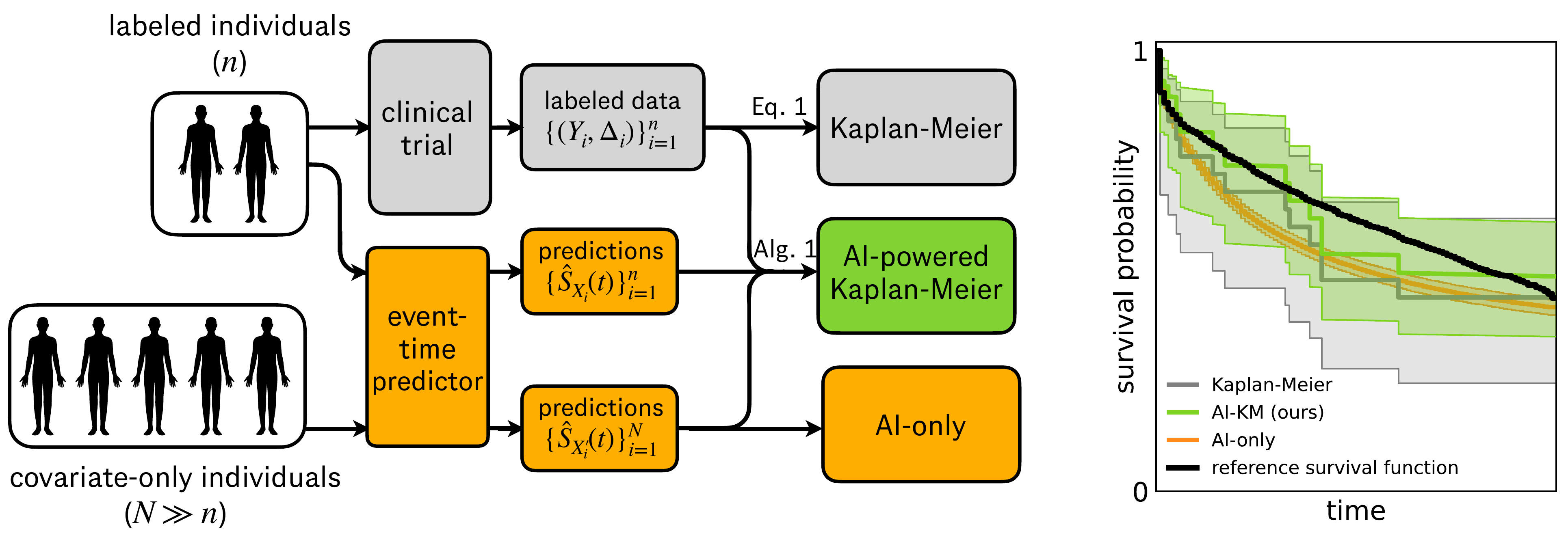} 
\caption{
\emph{The AI-powered Kaplan-Meier estimator.} 
\emph{Left}:
Labeled individuals ($n$) enter a clinical trial, which produces censored event-time data called the \emph{labeled data}, which is used to compute the Kaplan-Meier (KM) estimator (Eq.~\eqref{eq:km-failure}; gray box).
Additionally, an event-time predictor is used to predict the conditional survival functions given the covariates of both the labeled individuals and $N \gg n$ \emph{covariate-only} individuals, whose event times are unknown.
Finally, Algorithm~\ref{alg:xpp-km} combines the labeled data, labeled individuals' predicted conditional survival functions, and covariate-only individuals' predicted conditional survival functions to form the AI-powered Kaplan-Meier (AI-KM) estimator (green box), which has the same guarantees of uniform consistency and asymptotic normality as the KM estimator, while leveraging information present in the predictions to increase effective sample size.
In contrast, a naive ``AI-only" estimator that treats the predicted conditional survival functions as observed event times (rightmost orange box) is biased due to prediction error.
\emph{Right}: For an example tabular dataset, \texttt{TRACE}, the reference KM estimate computed using all $1,878$ \texttt{TRACE} participants (solid black line), the KM estimate (solid gray line) based on a random subset of $n = 25$ labeled individuals, the AI-KM estimate (solid green line) using SurvPFN cross-fitted on the same $n$ labeled individuals, and the AI-only estimate (solid orange line), which averages SurvPFN's predicted conditional survival functions over the $N = 1,853$ covariate-only individuals, given the same $n = 25$ labeled individuals as context.
Shaded regions are respective 95\% confidence intervals.} 
\label{fig:aikm-overview} 
\end{figure}

At the same time, two resources are increasingly available to investigators.
The first are the covariates of \emph{covariate-only} individuals outside the trial---for example, from patient registries or historical trials---in the form of electronic health records (EHRs), histopathology and radiography images, genomics, and other data modalities.
The second is increasingly powerful machine-learning predictors of event times from these modalities, including predictors based on language models \citep{Makarov2026TwinWeaver} and vision \citep{Wang2024-gc, Scalbert2026-fq}, EHR \citep{steinberg2024motor}, and tabular foundation models \citep{Bohm2026-hb, qi2026survivalpfn}. 
Although predicted event times for the covariate-only individuals offer a convenient way to augment trial data, predictions contain errors, and naively treating them as observed event times can lead to biased conclusions (Fig.~\ref{fig:aikm-overview}, orange).
How can an investigator leverage not only the censored trial data, which we call the \emph{labeled data}, but also increasingly available covariate-only individuals and event-time predictors, to draw statistically reliable conclusions about event times?

We propose the \emph{AI-powered Kaplan-Meier} (AI-KM) estimator, an estimator for the population survival function that incorporates all three elements: the labeled data, covariate-only individuals, and any event-time predictor.
Like the celebrated Kaplan-Meier (KM) estimator \citep{kaplan1958nonparametric}, a workhorse tool in survival analysis, the AI-KM estimator is uniformly consistent and asymptotically normal, enabling the construction of asymptotically valid confidence intervals.
These properties hold under the same assumption underlying the KM estimator, that event and censoring times are independent, and an additional assumption that the covariate-only and trial patients' covariates are from the same distribution.
Nothing is assumed about the outcomes of the covariate-only patients.
When the predictions are informative, the AI-KM estimator has a larger effective sample size than the KM estimator, resulting in tighter and therefore more informative confidence intervals; when the predictions are bad, the estimator gracefully pulls back to the KM estimator, and as such its time-integrated asymptotic variance is never worse.

To accomplish this, we extend ideas from prediction-powered inference \citep{Angelopoulos2023-ly, angelopoulos2026ppi++, zrnic2024cross}, a framework for valid statistical inference when using predictions for unlabeled data, which uses labeled data to ``debias'' the resulting estimator from prediction error.
We use the core ideas to handle a setting where the labeled data is censored, the estimand is a functional, and instead of debiasing a loss or its gradient, we debias the influence-function representation of an existing estimator.
The resulting AI-KM estimator also naturally yields estimators for common scalar estimands derived from the population survival function, such as the median survival time and the restricted mean survival time.

Across thirty-four tabular datasets, three histopathology datasets, and a radiography dataset, with seven predictors ranging from classical models to tabular and vision foundation models, AI-KM confidence intervals closely match the empirical coverage of KM confidence intervals and are typically tighter, with relative efficiency up to about $1.25$---the equivalent of up to about 25\% more trial patients.
A practical lesson is that this gain is governed not by standard metrics for prediction quality, but rather by how correlated predicted survival functions are with the influence function of the KM estimator.
The AI-KM estimator thereby lets the advancements in prediction translate to improved statistical power, while retaining the guarantees of the Kaplan-Meier estimator.

The paper is organized as follows.
Section~\ref{sect:pp-km} describes a \emph{prediction-powered Kaplan-Meier} estimator, based on a fixed predictor trained on data independent from both the labeled and covariate-only data.
We use this simple setting to build intuition for how event-time predictions can reduce estimator variance, and to show the core arguments for uniform consistency and asymptotic normality.
More practical is the \emph{cross-prediction-powered Kaplan-Meier} (XPP-KM) estimator described in Section~\ref{sect:xpp-km}, which uses cross-fitting to train or fine-tune an event-time predictor on the labeled data.
Algorithm~\ref{alg:xpp-km} gives the final estimator we recommend in practice, the \emph{AI-powered Kaplan-Meier} (AI-KM) estimator, which adjusts the XPP-KM estimator to guarantee efficiency relative to the KM estimator in terms of time-integrated asymptotic variance, regardless of the predictor, and non-increasing and $[0, 1]$-bounded confidence intervals.
Section~\ref{sect:median-rmst} gives analogous AI-powered estimators of the median survival time and the restricted mean survival time.
We discuss related work in Section~\ref{sect:related}, present experiments on real tabular, histopathology, and radiography datasets in Section~\ref{sect:experiments}, and conclude with final observations and open directions in Section~\ref{sect:discussion}.

\section{A prediction-powered Kaplan-Meier estimator}
\label{sect:pp-km}

We first establish notation.
The \emph{labeled data} consists of tuples $(X_i, Y_i, \Delta_i)$ for \emph{labeled individuals} $i = 1, \ldots, n$, where $X_i \in \mathcal{X}$ denotes the individual's covariates from some domain $\mathcal{X}$, the \textit{observed time} $Y_i = \min\{T_i, C_i\}$ is the lesser of the \emph{event time} $T_i > 0$ and the \emph{censoring time} $C_i > 0$, and the \emph{event indicator} $\Delta_i = \mathbf{1}[T_i \leq C_i]$ indicates whether the observed time is the event time (as opposed to the censored time).
We assume that these tuples are i.i.d. from some joint distribution, with marginal distributions denoted $P_X$, $P_T$, and $P_C$, for the covariates, event times, and censoring times, respectively, and furthermore that the event and censoring times are independent of each other, $T \indep C$.
The goal is to estimate the population survival function of the event times, $S(t) = P_{T}(T > t)$.
It will also be useful to define the population c.d.f. of the event times, $F(t) = 1 - S(t) = P_T(T \leq t)$.

\subsection{The Kaplan-Meier estimator}

The Kaplan-Meier (KM) estimator \citep{kaplan1958nonparametric} is the workhorse estimator for $S(t)$ when event and censoring times are independent. 
Let $t_1 < t_2 < \cdots < t_J$ denote the unique observed event times, sorted in increasing order.
For any time $u$, let $d(u) = \sum_{i=1}^{n}\mathbf{1}(Y_i=u,\Delta_i=1)$ denote the number of individuals who experience the event, and let $\mathcal{Y}(u)=\sum_{i=1}^{n}\mathbf{1}(Y_i\ge u)$ denote the number of individuals at risk for experiencing the event, equivalent to the number who have neither experienced the event nor been censored before time $u$.
The KM estimator of $S(t)$ is given by
\begin{align}
\label{eq:km-failure}
    \Skm(t) = \prod_{j: t_j \leq t} \left(1 - \frac{d(t_j)}{\mathcal{Y}(t_j)}\right),
\end{align}
which is a product over the $J$ unique observed event times.
Each term in the product can be interpreted as an estimate of the probability of the event time surpassing $t_j$, conditioned on the event not having occurred before $t_j$.

\subsection{Improving efficiency with a fixed event-time predictor}

In addition to the labeled data, we have \emph{covariate-only data} that consists of covariates, $X'_i \sim P_X, i = 1, \ldots, N$, from $N \gg n$ \emph{covariate-only individuals}, for which we do not have observed times.\footnote{Note that the labeled and covariate-only individuals need not be from the same population, so long as the covariates are from the same covariate distribution, $P_X$. Our development remains valid if, for example, the labeled and covariate-only individuals have different distributions of event times, or different distributions of other covariates besides $X$.}
Suppose we have a fixed predictor that, given covariates, $X$, gives a prediction, $\hat{S}_{X}(t)$, of the conditional survival function, $S_X(t) = P_{T \mid X}(T > t | X)$.
We also denote by $\hat{F}_X(t) = 1 - \hat{S}_X(t)$ the predicted conditional c.d.f., which analogously approximates the conditional c.d.f., \mbox{$F_X(t) = 1 - S_X(t) = P_{T \mid X}(T \leq t \mid X)$}.
The predictor can be anything that produces conditional survival function predictions, from a Cox proportional hazards model \citep{Cox1972-qa} to a supervised deep learning model \citep{katzman2018deepsurv} to a large language model \citep{Makarov2026TwinWeaver}, so long as its training data is independent of both the labeled and covariate-only data.
Indeed, the predictor could be trained on data from a different distribution, or data collected under a different intervention or no intervention.
Alternatively, it could be not trained on data at all, but rather based on domain knowledge or physics-based simulations.
It need not be well-specified or sufficiently accurate in any sense for the proposed estimator to be uniformly consistent and asymptotically normal---though, as we will see shortly, the better the predictor, the tighter the resulting confidence intervals.

\paragraph{The estimator.}
The \emph{prediction-powered Kaplan-Meier \emph{(PP-KM)}} estimator, $\Spp(t)$, leverages the labeled data, as well as predicted conditional survival functions for both the labeled individuals, $\hat{S}_{X_i}(t), i = 1, \ldots, n$, and the covariate-only individuals, $\hat{S}_{X'_i}(t), i = 1, \ldots, N$:
\begin{align}
\label{eq:simple-ppKM}
    \Spp(t) & = \Skm(t)+ \frac{1}{N} \sum_{i = 1}^N \hat{S}_{X'_i}(t) - \frac{1}{n} \sum_{i = 1}^n \hat{S}_{X_i}(t).
\end{align}
Because the two sample means in Eq.~\eqref{eq:simple-ppKM} have the same expectation, $\mathbb{E}_{X \sim P_X}[\hat{S}_X(t)]$, this estimator is equal to the KM estimator plus a mean-zero term.
Its finite-sample bias is therefore equal to that of the KM estimator.

\paragraph{Shape of the estimate.}
The visual form of the PP-KM estimator is also evident from Eq.~\eqref{eq:simple-ppKM}.
The KM estimator is a piecewise-constant, right-continuous, non-increasing function, with jumps at each event time in the labeled data (Fig.~\ref{fig:aikm-overview}).
Many models for predicting conditional survival functions, from Cox models to random survival forests \citep {Ishwaran2008-cy} to deep learning models such as DeepSurv \citep{katzman2018deepsurv}, also produce piecewise-constant, right-continuous, non-increasing functions, with jumps at event times in the training data.
The PP-KM estimator with such predictors is consequently also piecewise-constant and right-continuous.
If instead the predicted conditional survival functions are continuous, as produced by parametric models, then $\Spp(t)$ is right-continuous but no longer piecewise-constant; with discretized approximations of continuous functions, as produced by the tabular foundation models SurvPFN \citep{Bohm2026-hb} and SurvivalPFN \citep{qi2026survivalpfn}, $\Spp(t)$ becomes a discretized approximation of a right-continuous function.
In any case, due to the subtracted sample mean, $\Spp(t)$ is not guaranteed to be non-increasing or to lie in $[0,1]$, but simple post-processing can enforce both properties (see Appendix~\ref{app:monotonicity}).

\begin{figure}[t!]
\centering
\includegraphics[width=\textwidth]{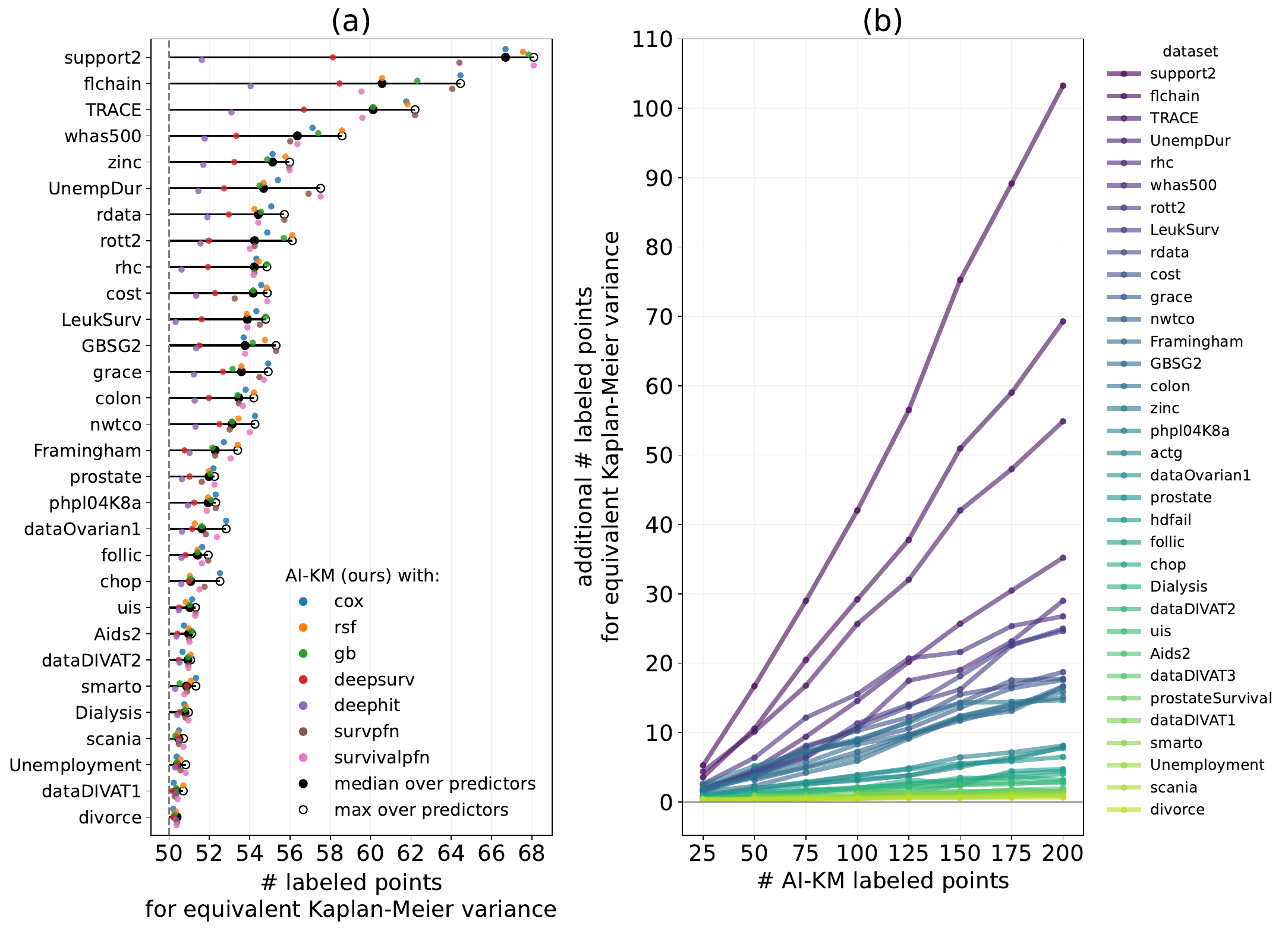}
\caption{
\emph{The AI-powered restricted mean survival time (RMST) estimator increases effective sample size across dozens of real tabular datasets.}
(a) Number of labeled individuals the Kaplan-Meier-based RMST estimator would need to match the variance of the AI-powered RMST estimator (Alg.~\ref{alg:xpp-RMST}; see Appendix~\ref{app:metrics} for details) with $n = 50$ labeled individuals (vertical dashed gray line), for each dataset (rows) and predictor (colors).
Rows are in descending order of the median over predictors.
(b) Additional number of labeled individuals the Kaplan-Meier-based RMST estimator would need for the same variance, against the number of labeled individuals, $n$, used by the AI-powered RMST estimator, taking the median over predictors for each dataset.
Variances are estimated as in Alg.~\ref{alg:xpp-RMST} and averaged over $200$ trials, with $\hat\lambda$ tuned for the RMST.
For each dataset, the time horizon, $\taurmst$,  defining the RMST was set to the time at which half of the full dataset is still at risk.
}
\label{fig:tabscalar-rmst}
\end{figure}

\paragraph{How predictions tighten confidence intervals.}
We now build intuition for how the PP-KM estimator can provide tighter confidence intervals than the KM estimator.
First, consider the setting of no censoring, where the observed time is the event time, $Y = T$.
The KM estimator simplifies to
\begin{align*}
    \Skm(t) = 1 - \frac{1}{n} \sum_{i = 1}^n \mathbf{1}[T_i \leq t],
\end{align*}
due to the product in Eq.~\eqref{eq:km-failure} telescoping, since, without censoring, the number at risk at each event time decreases by exactly the number of events at the preceding event time \citep{kaplan1958nonparametric}.
This expression is unbiased for the survival function since $\mathbb{E}[\mathbf{1}[T \leq t]] = P_T(T \leq t)$.
Substituting in this expression for $\Skm(t)$, rewriting in terms of the predicted conditional c.d.f., $\hat{F}_{X}(t) = 1 - \hat{S}_X(t)$, and rearranging terms then gives the PP-KM estimator as
\begin{align}
\label{eq:ppkm-no-censoring}
    \Spp(t) & = 1 - \left(\frac{1}{N} \sum_{i = 1}^N \hat{F}_{X'_i}(t) + \frac{1}{n} \sum_{i = 1}^n \left(\mathbf{1}[T_i \leq t] - \hat{F}_{X_i}(t)\right) \right).
\end{align}
Since both the KM and PP-KM estimators in this setting are composed of sample means of i.i.d. quantities, we can use the central limit theorem to form $95\%$ confidence intervals as
\begin{align*}
    \underbrace{\Skm(t) \pm 1.96 \sqrt{\frac{\sigma^2_{\mathbf{1}}}{n}}}_{\text{Kaplan-Meier interval}} \qquad \text{and} \qquad
    \underbrace{\Spp(t) \pm 1.96\sqrt{\frac{\sigma^2_{\hat{F}}}{N} + \frac{\sigma^2_{\mathbf{1} - \hat{F}}}{n}}}_{\text{prediction-powered Kaplan-Meier interval}},
\end{align*}
where $\sigma^2_{\mathbf{1}} = \Var_{T}(\mathbf{1}[T \leq t]) = F(t)(1 - F(t))$ is the variance of the indicator of the event time not surpassing $t$, which is the variance of a Bernoulli random variable with probability $F(t)$, $\sigma^2_{\hat{F}} = \Var_X(\hat{F}_{X}(t))$ is the variance of the predicted conditional c.d.f., and $\sigma^2_{\mathbf{1} - \hat{F}} = \Var_{X, T}(\mathbf{1}[T \leq t] - \hat{F}_{X}(t))$ is the variance of the residual between the indicator and the prediction. 

We focus on the setting of $N \gg n$, where $\sigma^2_{\hat{F}} / N$ is negligible.
The width of the PP-KM interval is then largely driven by $\sigma^2_{\mathbf{1} - \hat{F}} / n$, while the width of the Kaplan-Meier interval is determined by $\sigma^2_{\mathbf{1}} /n$.
The key idea is that if $\hat{F}_X(t)$ is a good prediction of the conditional c.d.f., $F_X(t) = P_{T \mid X}(T \leq t \mid X)$, then $\hat{F}_X(t)$ is close to $\mathbf{1}[T \leq t]$.
Correspondingly, we will have $\sigma^2_{\mathbf{1} - \hat{F}} < \sigma^2_{\mathbf{1}}$, and the PP-KM interval will be smaller than the Kaplan-Meier interval.
For example, if the prediction equals the true conditional c.d.f., then $\sigma^2_{\mathbf{1} - \hat{F}} = F(t)(1 - F(t)) - \Var_X(F_X(t)) < \sigma^2_{\mathbf{1}} = F(t)(1 - F(t))$, where the variance is reduced by $\Var_X(F_X(t))$ (see Appendix~\ref{app:var-reduction-perfect-predictions}).
That is, the more the covariates explain variation in the conditional survival functions across individuals, the more the PP-KM estimator can reduce variance compared to the KM estimator.

\paragraph{Extending the intuition to censored data.}
We build upon the intuition above to address censoring, where we have access to $Y = \min(T, C)$ instead of $T$.
Consider the following inverse-probability-of-censoring-weighted reformulation of the KM estimator \citep{Satten2001-jo}.
Let $G(t) = P_C(C > t)$ denote the population survival function of the censoring times, and denote the left-hand limit as $G(t^-) = \lim_{s \rightarrow t^-} G(s) = P_C(C \geq t)$.
By the law of total expectation, conditioning on $T$, the following inverse-probability-of-censoring-weighted sample mean is unbiased for $S(t)$:
\begin{align*}
    1 - \frac{1}{n} \sum_{i = 1}^n \frac{\Delta_i}{G(T^-_i)} \mathbf{1}[T_i \leq t] = 1 - \frac{1}{n} \sum_{i = 1}^n \frac{\Delta_i}{G(Y^-_i)} \mathbf{1}[Y_i \leq t],
\end{align*}
where we can write the expression in terms of $Y_i$ on the right-hand side, because the summand is non-zero if and only if $\Delta_i = 1$ (i.e., $Y_i = T_i$).
In practice, we do not know $G(t)$, so consider an estimate from the data.
In particular, by swapping the interpretation of the event and censoring times---that is, by considering event times as censoring times and vice versa---we can get the KM estimator for the survival function of the censoring times, denoted $\Gkm(t)$.
\citet{Satten2001-jo} show that the KM estimator for $S(t)$ can be equivalently written as
\begin{align*}
    \Skm(t) = 1 - \frac{1}{n} \sum_{i = 1}^n \frac{ \Delta_i}{\Gkm(Y^-_i)} \mathbf{1}[Y_i \leq t].
\end{align*}
Substituting in this expression for $\Skm(t)$ and rearranging terms yields
\begin{align*}
    \Spp(t) & = 1 - \left(\frac{1}{N} \sum_{i = 1}^N \hat{F}_{X'_i}(t) + \frac{1}{n} \sum_{i = 1}^n \left( \frac{ \Delta_i}{\Gkm(Y^-_i)}\mathbf{1}[Y_i \leq t] - \hat{F}_{X_i}(t) \right) \right),
\end{align*}
where the key distinction from the no-censoring PP-KM estimator in Eq.~\eqref{eq:ppkm-no-censoring} is the inverse-probability-of-censoring weights in the second sample mean.
This distinction is not trivial: because  $\Gkm(t)$ is also estimated from the labeled data, the summands in the second sample mean are dependent, and we cannot directly invoke the central limit theorem to form confidence intervals as in the no-censoring setting above.
Regardless, the intuition still holds that to the extent that $\hat{F}_X(t)$ is a good prediction of the conditional c.d.f., the variance of the second sample mean, which is the dominant term in the variance of $\Spp(t)$, should be less than that of $\Skm(t)$.
This intuition will be made precise in Section~\ref{sec:clt}, where we use the asymptotically linear representation of the KM estimator to derive the asymptotic variance of the PP-KM estimator.

We now show that the PP-KM estimator retains desirable statistical properties of the KM estimator---namely, uniform consistency and asymptotic normality---regardless of the predictor.

\subsection{Uniform consistency}

We first establish uniform consistency of the prediction-powered Kaplan-Meier (PP-KM) estimator over the time interval $[0, \tau]$ for some fixed $\tau$, under three assumptions.
The first two are already required for uniform consistency of the Kaplan-Meier (KM) estimator.
All proofs and derivations are deferred to Appendix~\ref{sec:proofs}.

\begin{assumption}\label{ass:indep_cens} 
$T \indep C$.
\end{assumption}

\begin{assumption}\label{ass:risk_set_positivity}
    For fixed $\tau$, $P(Y\ge \tau) > 0.$
\end{assumption}
Throughout the paper, $[0,\tau]$ will serve as the time window over which we wish to estimate the survival function. 
Assumption \ref{ass:risk_set_positivity} means there is a positive probability that an individual is still under observation, having neither experienced the event nor been censored, at time $\tau$ \citep{breslow1974large, gill1983}.


\begin{assumption}\label{ass:S_nonincr}
    For any $x \in \mathcal{X}$, $t \mapsto \hat{S}_x(t)$ is non-increasing and takes values in $[0,1]$. 
\end{assumption}
This last assumption is simply that the predicted conditional survival functions satisfy two (not even all) of the basic properties needed to be valid survival functions.
As such, the assumption is satisfied by event-time predictors commonly being used and developed today.

\begin{theorem}\label{thm:pp-unifc}
    Under Assumptions ~\ref{ass:indep_cens}--\ref{ass:S_nonincr}, the prediction-powered Kaplan-Meier estimator, Eq.~\eqref{eq:simple-ppKM}, is uniformly consistent over the interval $[0, \tau]$:
    \begin{align*}
        \sup_{t \in [0, \tau]} |\Spp(t) - S(t)| \overset{p}{\rightarrow} 0.
    \end{align*}
\end{theorem}
See Appendix~\ref{app:proof-pp-unifc} for the proof.
Note that beyond the two basic properties in Assumption~\ref{ass:S_nonincr}, the predicted conditional survival functions can be arbitrary.
The key idea is that the sample means of the predictions for the labeled and covariate-only individuals in Eq.~\eqref{eq:simple-ppKM} cancel in the limit, regardless of how well they approximate the true conditional survival functions.

\subsection{Asymptotic normality}\label{sec:clt}

We now show that the PP-KM estimator is pointwise asymptotically normal, like the KM estimator, and provide consistent estimators for its asymptotic variance that can be used to construct confidence intervals.
We start with the classic result that the KM estimator is asymptotically linear \citep{Reid1981-eg, Lo1986-qg}, meaning it admits the following representation:
\begin{align}
\label{eq:asymp-linear}
    \Skm(t) - S(t)=\frac1n\sum_{i=1}^n \phi_i(t)+o_p\left(\frac{1}{\sqrt{n}}\right),
\end{align}
where $\phi_i(t)$ is a mean-zero, finite-variance quantity computed from the $i$-th data point, known in the semiparametrics literature as the \emph{influence function} of an estimator.
For the KM estimator, the influence function has the form \citep{fleming1991counting, andersen1993statistical}
\begin{align}
\label{eq:km-if}
  \phi_i(t) = -S(t)\int_0^t\frac{dM_i(u)}{S(u)G(u^-)},
\end{align}
where $M_i(u)$ is known as the counting process martingale for the $i$-th individual, and quantifies the deviation between its observed and expected count of events up to time $u$ (see Appendix~\ref{app:km-if} for details).

Since the $n$ individuals, and therefore their corresponding influence functions, are i.i.d., the influence function can be interpreted as characterizing the contribution of the $i$-th individual to the estimator, when approximated by a sample mean of i.i.d. random variables.
With $\sigma^2_{\mathrm{KM}}(t) = \Var(\phi(t))$ denoting the variance of the influence function, the central limit theorem gives the classic result that, for fixed $t \in [0,\tau]$ under Assumptions~\ref{ass:indep_cens}--\ref{ass:risk_set_positivity} \citep{gill1983, andersen1993statistical},
\begin{align}
\label{eq:km-normal}
  \sqrt{n}\left(\Skm(t) - S(t)\right)
  \xrightarrow{d}
  \mathcal{N}\left(0, \sigma^2_{\mathrm{KM}}(t) \right).
\end{align}
We now give the analogous result for the PP-KM estimator.
\begin{theorem}\label{thm:pp-clt}
    Define the variances
    \[
    \sigma_{\phi - \hat{S}}^2(t) = \Var\left( \phi(t) - \hat{S}_X(t) \right), \qquad \sigma^2_{\hat{S}}(t) = \Var\left(\hat{S}_X(t)\right).
    \]
    Fix $t\in[0,\tau]$ and let $n/N \to p$ for some fixed $p \in(0,\infty)$.
    Under Assumptions~\ref{ass:indep_cens}--\ref{ass:S_nonincr},
    \begin{align*}
        \sqrt{n}\left( \Spp(t) - S(t) \right) \xrightarrow{d} \mathcal{N}\left(0, \sigma^2_\mathrm{PP}(t)\right),
    \end{align*}
    where
    \begin{align*}
        \sigma^2_\mathrm{PP}(t) = p \, \sigma_{\hat{S}}^2(t) + \sigma_{\phi - \hat{S}}^2(t).
    \end{align*}
\end{theorem}
See proof in Appendix~\ref{app:proof-pp-clt}.
For a consistent estimator of $\sigma^2_\mathrm{PP}(t)$, we plug in the empirical influence function, $\hat{\phi}_i(t)$ (see Appendix~\ref{app:km-if} for details), to get the estimator
\begin{align}
\label{eq:ppkm_est_var}
\hat{\sigma}_\mathrm{PP}^2(t)= \frac{n}{N} \hatVar_N\left(\hat{S}_{X'_i}(t)\right)
+ \hatVar_n\left(\hat\phi_i(t) - \hat{S}_{X_i}(t)\right),
\end{align}
where, for a sample, $A_1, \ldots, A_m$, $\hatVar_m(A_i) = \frac{1}{m}\sum_{i=1}^m \big(A_i - \frac{1}{m}\sum_{k=1}^m A_k\big)^2$ denotes the empirical variance and $\hatCov_m(A_i, B_i)$ the empirical covariance, defined analogously.


Theorem~\ref{thm:pp-clt} gives pointwise asymptotic normality of $\Spp(t)$, for each time $t$.
This result can be strengthened to a functional version: $\sqrt{n}(\Spp(\cdot)- S(\cdot))$ can be shown to converge to a mean-zero Gaussian process in $\ell^{\infty}([0,\tau])$, which follows by combining the functional central limit theorem for the KM term \citep{gill1983,vandervaart1996weak} with Assumption~\ref{ass:S_nonincr}, so that the prediction sample-means also converge weakly as processes. 
Such a result would enable simultaneous confidence bands for $S(t)$ over $[0,\tau]$; we leave the details to future work.

\subsection{A power-tuned prediction-powered Kaplan-Meier estimator}
\label{sect:power-tuning-pp-km}

Comparing $\sigma^2_\mathrm{KM}$ to $\sigma^2_\mathrm{PP}$, the prediction-powered Kaplan-Meier (PP-KM) estimator is at least as efficient as the Kaplan-Meier (KM) estimator at time $t$ when 
\begin{equation}
  \label{eq:are-condition}
  \Cov\left(\phi(t),\hat{S}_X(t)\right)\ge
  \frac12(1 + p)\sigma^2_{\hat{S}}(t).
\end{equation}
See Appendix~\ref{app:proof-are} for the derivation.
This condition requires the predicted conditional survival functions to covary sufficiently with the KM influence function, compared to their own variance.
Power-tuning \citep{angelopoulos2026ppi++} acts as a safeguard when the predictions do not satisfy Eq.~\eqref{eq:are-condition}, by introducing and setting a scalar hyperparameter $\lambda \in \mathbb{R}$ that interpolates between the KM estimator (at $\lambda=0$) and the PP-KM estimator (at $\lambda=1$):
\begin{equation}
\label{eq:ppkm-tuned}
\hat S^{\mathrm{PP},\lambda}(t)
=\Skm(t)
+\lambda \left(\frac1N\sum_{i=1}^N\hat S_{X'_i}(t)
-\frac1n\sum_{i=1}^n\hat S_{X_i}(t)\right).
\end{equation}
As with the PP-KM estimator in Eq.~\eqref{eq:simple-ppKM}, this \emph{$\lambda$-weighted PP-KM} estimator is equal to the Kaplan-Meier estimator plus a term that is mean-zero for any $\lambda \in \mathbb{R}$.
The proofs of uniform consistency and asymptotic normality also go through for any $\lambda \in \mathbb{R}$ (see Appendix~\ref{app:proof-pp-lambda}), with an asymptotic variance of
\begin{align}
\label{eq:var-tuned-ppkm}
    \sigma^2_{\mathrm{PP},\lambda}(t) = p \, \lambda^2\sigma_{\hat{S}}^2(t) + \Var\left(\phi(t)-\lambda\hat S_X(t)\right).
\end{align}
We set $\lambda$ to ensure our estimator is at least as efficient as the KM estimator ($\lambda = 0$).
Specifically, since our goal is to estimate the survival function over time, not just its value at a fixed time, $t$, we seek the value of $\lambda$ that minimizes asymptotic variance integrated over $[0, \tau]$,
\begin{align*}
    \mathcal V(\lambda)=\int_0^\tau \sigma^2_{\mathrm{PP},\lambda}(t)\,dt = \int_0^\tau \left[p\,\lambda^2\sigma_{\hat{S}}^2(t)+ \Var \left(\phi(t)-\lambda \hat S_X(t) \right) \right]dt.
\end{align*}
This time-integrated variance, $\mathcal V(\lambda)$, is a quadratic function of $\lambda$ with a unique minimizer at
\begin{align*}
\lambda^\star
=\frac{\displaystyle\int_0^\tau\Cov \left(\phi(t), \hat S_X(t)\right) dt}
{\displaystyle(1+p)\int_0^\tau\Var \left(\hat S_X(t)\right) dt},
\end{align*}
which we estimate using the corresponding empirical quantities:
\begin{align}
\label{eq:lambda-glob}
\hat\lambda
=\frac{\int_0^\tau \hatCov_n\left(\hat\phi_i(t),\hat S_{X_i}(t)\right)dt}
{\left(1+\frac nN\right)\int_0^\tau \hatVar_{N}\left(\hat S_{X'_i}(t)\right)dt}.
\end{align}
We refer to the $\hat{\lambda}$-weighted PP-KM estimator, $\hat{S}^{\mathrm{PP}, \hat{\lambda}}(t)$, as the \emph{power-tuned PP-KM} estimator.

\paragraph{How much the predictions help.}
Substituting $\lambda^\star$ into $\mathcal V(\lambda)$ gives the time-integrated relative efficiency of the power-tuned PP-KM estimator with respect to the KM estimator as (Appendix~\ref{app:efficiency-rho}):
\begin{equation}
\label{eq:are-rho}
    \frac{\int_0^\tau \sigma^2_{\mathrm{KM}}(t)\,dt}{\mathcal V(\lambda^\star)} = \frac{1}{1 - \rho^2/(1+p)},
    \qquad
    \rho = \frac{\int_0^\tau \Cov\left(\phi(t), \hat S_X(t)\right) dt}{\sqrt{\int_0^\tau \Var\left(\phi(t)\right) dt \int_0^\tau \Var\left(\hat S_X(t)\right) dt}},
\end{equation}
where $\rho \in [-1, 1]$ is the time-integrated correlation between the predicted conditional survival functions and the KM influence function.
That is, to match the time-integrated variance of the power-tuned PP-KM estimator using $n$ labeled individuals, the KM estimator needs $n/(1 - \rho^2/(1+p))$ labeled individuals, or approximately $n/(1 - \rho^2)$ when $N \gg n$.
How large $\rho^2$ can be is capped, regardless of the predictor, by how much of the variation in the KM influence function the covariates explain (Appendix~\ref{app:ceiling}).

\paragraph{Interpreting $\lambda$.}
Although $\lambda=0$ recovers the KM estimator and $\lambda=1$ recovers the PP-KM estimator, $\lambda^\star$ and $\hat{\lambda}$ are not guaranteed to lie in $[0,1]$.
For example, if the predictions are anti-correlated with the influence function, then $\lambda^\star < 0$; when the predictions are correlated with the influence function but don't vary enough, then $\lambda^\star > 1$.  
In practice, we clip $\hat{\lambda}$ to $[0, 1]$ to regularize against instability when labeled data are few or heavily censored.
Since $\mathcal V(\lambda)$ is convex, the clipped $\lambda^\star$ minimizes $\mathcal V$ over $[0,1]$, so the clipped $\lambda^\star$-weighted PP-KM estimator remains at least as efficient as the KM estimator at $\lambda = 0$, with respect to $\mathcal V$. 
Finally, note that at $\lambda = 0$, the variance estimator $\hat{\sigma}^2_{\mathrm{PP}, \lambda}(t)$ reduces to $\hatVar_n(\hat\phi_i(t))$, the standard Greenwood variance estimate of $\sigma^2_{\mathrm{KM}}(t)$ \citep{greenwood1926} (see Appendix~\ref{app:greenwood}). 

\section{A cross-prediction-powered Kaplan-Meier estimator}
\label{sect:xpp-km}
We have so far treated the predictor as a fixed model, trained on data independent from both the labeled and covariate-only data.
If such a model is not available, or is but one desires to use the labeled data to fine-tune it, we propose an estimator that uses cross-fitting \citep{zrnic2024cross}, as follows.
Algorithm~\ref{alg:xpp-km} gives the full procedure developed in this section, which we call the \emph{AI-powered Kaplan-Meier} (AI-KM) estimator.

\begin{algorithm}[p!]
\caption{The AI-powered Kaplan-Meier (AI-KM) estimator and confidence intervals.}
\label{alg:xpp-km}
\begin{algorithmic}[1]

    \Input Labeled data $\{(X_i, Y_i, \Delta_i)\}_{i = 1}^n$, covariate-only data $\{(X'_i)\}_{i = 1}^N$, number of folds $K$, horizon $\tau$, time grid $\mathcal{T} = \{t_1 < t_2 < \dots < t_M = \tau\}$ on which to estimate $S(t)$, level $\alpha$.

    \State Partition labeled indices into $K$ disjoint folds, $I_1, \ldots, I_K$. Let $j(i)$ denote the fold containing labeled individual $i$.

    \State Compute the Kaplan-Meier estimates of the event- and censoring-time survival functions, $\Skm(t)$ and $\Gkm(t)$, and the empirical influence functions $\hat\phi_i(t)$ (Eq.~\eqref{eq:phi-hat}), for $i = 1, \ldots, n$ and $t \in \mathcal{T}$.

    \State For each fold $j$, train the predictor on the labeled data outside fold $j$ to obtain $\hat{S}^{(j)}$. Compute the out-of-fold predictions $\hat S^{(j(i))}_{X_i}(t)$ for labeled individuals and the fold-averaged predictions $\hat S^{\mathrm{avg}}_{X'_i}(t) = \frac1K\sum_{j=1}^K \hat S^{(j)}_{X'_i}(t)$ for covariate-only individuals.

    \State Fit power-tuning hyperparameter:
    \[
    \hat\lambda
  \leftarrow \frac{\int_0^{\tau} \widehat{\mathrm{Cov}}_n\bigl(\hat\phi_i(t), \hat S^{(j(i))}_{X_i}(t)\bigr)\,dt}
         {\bigl(1 + \frac{n}{N}\bigr) \int_0^{\tau} \hatVar_N\bigl(\hat S^{\mathrm{avg}}_{X'_i}(t)\bigr)\,dt}.
    \]

    \State Clip the weight: $\hat\lambda \leftarrow\min\{1,\max\{0,\hat\lambda\}\}$.

    \For{each time $t \in \mathcal{T}$}
        \State Compute variance estimate:
        \[  \hat{{\sigma}}_{\mathrm{XPP},\hat\lambda}^2(t) \leftarrow \hat{\lambda}^2 \frac{n}{N} \hatVar_N\left(\hat S^{\mathrm{avg}}_{X'_i}(t)\right) + \hatVar_n \left(\hat\phi_i(t)- \hat{\lambda} \, \hat{S}^{(j(i))}_{X_i}(t)\right)
        \]

        \State Compute raw point estimate:
        \[
        \hat{S}^\mathrm{XPP, \hat{\lambda}}(t) \leftarrow \Skm(t) + \hat{\lambda}\left(\frac{1}{N} \sum_{i=1}^{N} \hat S^{\mathrm{avg}}_{X'_i}(t) -\frac1n\sum_{i=1}^n \hat S^{(j(i))}_{X_i}(t) \right) 
        \] 

        \State Clip point estimate to $[0, 1]$:
        \[
        \hat{S}^\mathrm{XPP, \hat{\lambda}}(t) \leftarrow \max\left\{0, \min\left\{1, \hat{S}^\mathrm{XPP, \hat{\lambda}}(t)\right\}\right\}
        \]

        \State Construct confidence interval, $[l(t), u(t)]$, where, if $\hat{S}^\mathrm{XPP, \hat{\lambda}}(t) \in (0, 1)$,
        \begin{align*}
            l(t) & = \exp(-\exp(c_+(t))), \qquad u(t) = \exp(-\exp(c_-(t))), \\
            c_\pm(t) & = \log(-\log \hat{S}^\mathrm{XPP, \hat{\lambda}}(t))
            \pm
            z_{1-\alpha/2}
            \sqrt{
            \frac{\hat\sigma^2_{\mathrm{XPP},\hat\lambda}(t)}{n \hat{S}^\mathrm{XPP, \hat{\lambda}}(t)^2(\log \hat{S}^\mathrm{XPP, \hat{\lambda}}(t))^2}}.
        \end{align*}
        If $\hat{S}^\mathrm{XPP, \hat{\lambda}}(t) \in \{0, 1\}$, set $l(t) = u(t) = \hat{S}^\mathrm{XPP, \hat{\lambda}}(t)$.

    \EndFor

    \State Sort $\{\hat{S}^{\mathrm{XPP}, \hat{\lambda}}(t_m)\}_{m=1}^M$ in non-increasing order to obtain rearranged point estimates $\{\hat{S}^{\star\mathrm{XPP}, \hat{\lambda}}(t_m)\}_{m=1}^M$.
    
    \State Sort $\{l(t_m)\}_{m=1}^M$ and $\{u(t_m)\}_{m=1}^M$ independently in non-increasing order to obtain rearranged bounds $\{l^\star(t_m)\}_{m=1}^M$ and $\{u^\star(t_m)\}_{m=1}^M$.
    
    \Output Rearranged point estimates $\{\hat{S}^{\star\mathrm{XPP}, \hat{\lambda}}(t_m)\}_{m=1}^M$ and confidence intervals $\{[l^\star(t_m), u^\star(t_m)]\}_{m=1}^M$.
    
\end{algorithmic}
\end{algorithm}

We partition the labeled indices, $[n]$, into $K$ disjoint folds, $I_j \subset [n], j = 1, \ldots, K$, such that $|I_j| = n/K$ and $\bigcup_{j=1}^{K} I_j = [n]$.\footnote{We assume that $n$ is divisible by $K$ for notational simplicity, and that $K$ is fixed.}
Let $\mathcal{D}_{-I_j} = \{(X_i,Y_i,\Delta_i)\}_{i\notin I_j}$ denote the labeled data excluding fold $j$, and let $\hat{S}^{(j)}_x (t)$ denote the conditional survival function predicted by the model trained on $\mathcal{D}_{-I_j}$.
The \emph{cross-prediction-powered Kaplan-Meier} (XPP-KM) estimator is
\begin{align}
\label{eq:xppkm}
 \Sxpp(t) & = \Skm(t)
+ \frac{1}{N}\sum_{i=1}^N \hat S^{\mathrm{avg}}_{X'_i}(t) - \frac{1}{n}\sum_{i=1}^n \hat S^{(j(i))}_{X_i}(t),
\end{align}
where $\hat S^{\mathrm{avg}}_{x}(t) = \frac{1}{K}\sum_{j=1}^K \hat S^{(j)}_{x}(t)$ is the average predicted conditional survival function for $x$ from the $K$ cross-fitted predictors, and $j(i)$ denotes the fold containing the $i$-th labeled individual.
Comparing to the prediction-powered Kaplan-Meier (PP-KM) estimator in Eq.~\eqref{eq:simple-ppKM}, both estimators are centered on the Kaplan-Meier estimator, the first term in both Eq.~\eqref{eq:simple-ppKM} and Eq.~\eqref{eq:xppkm}.
Both estimators add a sample mean of predictions for the $N$ covariate-only individuals, where in Eq.~\eqref{eq:simple-ppKM} the predictor is fixed, while in Eq.~\eqref{eq:xppkm} we take the average of the $K$ cross-fitted predictors.
Finally, both estimators subtract a sample mean of predictions for the $n$ labeled individuals.
In Eq.~\eqref{eq:simple-ppKM}, the predictor is again fixed, while in Eq.~\eqref{eq:xppkm}, for the $i$-th labeled individual we use the prediction from the model trained without the $i$-th labeled individual, $\hat{S}_{X_i}^{(j(i))}(t)$.

The XPP-KM estimator is uniformly consistent and asymptotically normal, under an additional condition on the  stability---but not accuracy---of the predictor's training procedure. 
\begin{theorem}\label{thm:xpp-unifc}
    Under Assumptions ~\ref{ass:indep_cens}--\ref{ass:S_nonincr}, the cross-prediction-powered Kaplan-Meier estimator is uniformly consistent over the interval $[0, \tau]$:
    \begin{align}
        \sup_{t \in [0, \tau]} |\hat{S}^{\mathrm{XPP}}(t) - S(t)| \overset{p}{\rightarrow} 0.
    \end{align}
\end{theorem}
See Appendix~\ref{app:proof-xpp-unifc} for the proof.
Note that Eq.~\eqref{eq:xppkm} reduces to Eq.~\eqref{eq:simple-ppKM} if the $K$ models are identical, in that they produce the same predicted conditional survival functions.
Consistent with this observation, assuming that the $K$ models obey some notion of ``stability,'' in that they converge to a fixed reference model, asymptotic normality of the XPP-KM estimator can be shown in a similar way as the PP-KM estimator.
To make precise this required notion of stability, first define, for any $x \in \mathcal{X}$, the average predicted conditional survival function,
\[
\bar{S}_x(t)=\mathbb{E}\left[\hat{S}^{(1)}_x(t)\right],
\]
where the expectation is taken over training the predictor on $n - n/K$ i.i.d.\ labeled data points, as well as any
internal randomness in the training procedure.\footnote{Note that since the labeled cohort is i.i.d., $\bar{S}_x(t) = \mathbb{E}[\hat{S}^{(j)}_x(t)]$ for every $j$. We define the quantity arbitrarily in terms of $j = 1$ by convention.}  
\begin{assumption}
\label{ass:stability}
    For fixed $t\in[0,\tau]$, as $n \to \infty$,
    \[
    \Var\left(\hat{S}^{(1)}_X(t)-\bar{S}_X(t)\big|\mathcal{D}_{-I_1}\right)\xrightarrow{p}0.
    \]
    where the variance is taken over $X\sim P_X$, holding the training sample $\mathcal{D}_{-I_1}$ and any internal randomness of the training procedure fixed.
\end{assumption}
This is a condition on the stability of the training procedure, not the accuracy of the predictor: it says that as the labeled data grows, the predicted conditional survival functions cease to depend on which particular training sample was drawn.
It does not require the predictor to be sufficiently accurate in any sense.
Note that since the labeled data are i.i.d., the fitted predictors, $\hat{S}^{(1)},\dots, \hat{S}^{(K)}$, are identically distributed, so if the assumption holds then it holds for every fold.
For fixed $K$, this condition is equivalent to the stability condition of \citet{zrnic2024cross} (see Appendix~\ref{app:proof-xpp-clt}).

Assumption~\ref{ass:stability} cannot be verified from the data, but holds for a broad class of training procedures.
It suffices that the fitted predictor converges to a fixed limit, regardless of whether that limit is correct.
For example, a Cox model with a fixed ridge penalty, fit by maximum partial likelihood, converges to a limit even when the proportional hazards assumption is violated \citep{Struthers1986-nb, Lin1989-gw}.
For neural networks, there are fewer guarantees, but regularization and ensembling tend to promote related notions of stability \citep{Bousquet2002-dx, Buhlmann2002-ve, Elisseeff2005-gw, Soloff2024-yd}.
Note that uniform consistency (Theorem~\ref{thm:xpp-unifc}) does not require Assumption~\ref{ass:stability}; only asymptotic normality, and hence the validity of the confidence intervals, does.
Empirically, our estimator's confidence intervals achieved coverage closely matching KM confidence intervals across all seven predictors we considered (Section~\ref{sect:experiments}, Figs.~\ref{fig:tabular-coverage-all-datasets}, \ref{fig:tabular-coverage-grid1}, \ref{fig:tabular-coverage-grid2}).
\begin{theorem}\label{thm:xpp-clt}
Fix $t\in[0,\tau]$. Define the variances
\[
\sigma_{\phi - \bar{S}}^2(t) = \Var\left( \phi(t) - \bar{S}_X(t) \right), \qquad \sigma_{\bar{S}}^2(t) = \Var\left(\bar{S}_X(t)\right).
\]
Assume $\sigma_{\phi - \bar{S}}^2(t)$ and $\sigma_{\bar{S}}^2(t)$ have nonzero limits. Under Assumptions~\ref{ass:indep_cens}--\ref{ass:stability},
as $n,N\to\infty$ such that $n / N \to p$ for some fixed $p \in (0, \infty)$,
\[
\frac{\sqrt n \left(\hat{S}^{\mathrm{XPP}}(t)-S(t)\right)}{\sigma_\mathrm{XPP}(t) }\xrightarrow{d}
\mathcal N \left(0,  1\right),
\]
where
\begin{align*}
    \sigma^2_\mathrm{XPP}(t) = p \, \sigma_{\bar{S}}^2(t)+\sigma_{\phi - \bar{S}}^2(t).
\end{align*}
\end{theorem}
See Appendix~\ref{app:proof-xpp-clt} for the proof.
An estimator of the asymptotic variance is
\begin{equation}
\label{eq:xpp-var-est}
\hat\sigma^2_\mathrm{XPP}(t)
  =  \frac{n}{N}\hatVar_N \bigl( \hat S^{\mathrm{avg}}_{X'_i}(t) \bigr)
  + 
  \hatVar_n\bigl(\hat\phi_i(t)- \hat S^{(j(i))}_{X_i}(t)\bigr),
\end{equation}
which, under Assumptions~\ref{ass:indep_cens}--\ref{ass:S_nonincr} and a slightly stronger stability condition (Assumption~\ref{ass:stability2}), is consistent (see Appendix~\ref{app:proof-xpp-var} for the proof).
Note that this estimator uses $\hat S^{\mathrm{avg}}$ as an estimate of the unknown expected model, $\bar{S}$.
An alternative is to approximate it using the bootstrap \citep{zrnic2024cross}.

\subsection{A power-tuned cross-prediction-powered Kaplan-Meier estimator}

Mirroring Section~\ref{sect:power-tuning-pp-km}, we can power-tune the cross-prediction-powered (XPP-KM) estimator to ensure efficiency compared to the Kaplan-Meier (KM) estimator. 
For $\lambda \in \mathbb{R}$, the \emph{$\lambda$-weighted XPP-KM} estimator is
\begin{equation}
\label{eq:xppkm-tuned}
\hat S^{\mathrm{XPP},\lambda}(t) = \Skm(t) + \lambda\left(\frac{1}{N}\sum_{i=1}^N \hat S^{\mathrm{avg}}_{X'_i}(t) - \frac{1}{n}\sum_{i=1}^n \hat S^{(j(i))}_{X_i}(t)\right),
\end{equation}
with asymptotic variance
\begin{equation}
\label{eq:xpp-tuned-avar}
    \sigma^2_{\mathrm{XPP},\lambda}(t) = p\,\lambda^2\,\sigma^2_{\bar S}(t) + \Var\left(\phi(t) - \lambda\,\bar S_X(t)\right),
\end{equation}
which is equivalent to the asymptotic variance of the $\lambda$-weighted PP-KM estimator in Eq.~\eqref{eq:var-tuned-ppkm} with the fixed predictor, $\hat S$, replaced by the expected predictor, $\bar S$.
Similarly, the value of $\lambda$ that minimizes this variance integrated over $[0,\tau]$ is
\begin{equation}
\label{eq:lambda-star-xpp}
    \lambda^\star = \frac{\int_0^\tau \Cov\left(\phi(t), \bar S_X(t)\right) dt}{\left(1 + p\right)\int_0^\tau \sigma^2_{\bar S}(t) dt}.
\end{equation}
The corresponding efficiency gain is given by Eq.~\eqref{eq:are-rho}, with $\hat S$ replaced by $\bar S$.
To estimate $\lambda^\star$, since $\bar{S}$ is unknown,  we estimate its predictions using the cross-fitted ones: each labeled individual receives its out-of-fold prediction, $\hat S^{(j(i))}_{X_i}(t)$, and each covariate-only individual its average prediction, $\hat S^{\mathrm{avg}}_{X'_i}(t)$:
\begin{equation}
\label{eq:lambda-hat-xpp}
  \hat\lambda
  = \frac{\int_0^{\tau} \widehat{\mathrm{Cov}}_n\bigl(\hat\phi_i(t), \hat S^{(j(i))}_{X_i}(t)\bigr)\,dt}
         {\bigl(1 + \frac{n}{N}\bigr) \int_0^{\tau} \hatVar_N\bigl(\hat S^{\mathrm{avg}}_{X'_i}(t)\bigr)\,dt},
\end{equation}
We refer to $\hat{S}^{\mathrm{XPP}, \hat{\lambda}}(t)$ as the \emph{power-tuned XPP-KM} estimator, and estimate its asymptotic variance as
\begin{equation}
\label{eq:xpp-tuned-var-est}
  \hat\sigma^2_{\mathrm{XPP},\hat{\lambda}}(t)
  = \frac{n}{N} \, \hat{\lambda}^2 \,
    \hatVar_N \bigl( \hat S^{\mathrm{avg}}_{X'_i}(t) \bigr)
  + \hatVar_n\bigl(\hat\phi_i(t) - \hat\lambda\, \hat S^{(j(i))}_{X_i}(t)\bigr).
\end{equation}
We post-process this estimator as described in Appendix~\ref{app:monotonicity} so that it is non-increasing in time and lies in $[0, 1]$, without changing its asymptotic properties.
Algorithm~\ref{alg:xpp-km} gives the complete procedure for the AI-KM estimator.
\begin{corollary}
\label{cor:alg1-coverage}
    Let the time grid $\mathcal{T} = \{t_1 < \cdots < t_M\}$ of Algorithm~\ref{alg:xpp-km} be fixed and finite, with $1 > S(t_1) > \cdots > S(t_M) > 0$, and fix $t \in \mathcal{T}$. Under Assumptions~\ref{ass:indep_cens}--\ref{ass:S_nonincr} and~\ref{ass:stability2},  if $\Var(\phi(t) - \E[\phi(t) \mid X]) > 0$ and $\liminf_{n\to\infty}\int_0^\tau \sigma^2_{\bar S}(s)\,ds > 0$, then the confidence interval $C^{\mathrm{XPP}, \hat{\lambda}}(t)=[l^\star(t), u^\star(t)]$ constructed by Algorithm~\ref{alg:xpp-km} is asymptotically valid:
    \begin{align*}
        \lim_{\substack{n, N\to\infty \\ n / N \to p}}
        \mathbb{P}\left(S(t) \in C^{\mathrm{XPP}, \hat{\lambda}}(t)\right)
        = 1-\alpha .
    \end{align*}
\end{corollary}
See Appendix~\ref{app:proof-cor-alg1} for the proof.

\section{AI-powered median and restricted mean survival time estimators}
\label{sect:median-rmst}

By serving as a plug-in, the AI-powered Kaplan-Meier (AI-KM) estimator naturally yields estimators for scalar summaries of the event-time distribution that can be derived from the survival function.
In particular, Appendix~\ref{app:median-rmst} details AI-powered estimators and confidence intervals for the median survival time and restricted mean survival time; we sketch out the intuition here.

\paragraph{Median survival time.}
The median survival time is defined as $\theta_\mathrm{med} = \inf\{t \geq 0: S(t) \leq 0.5\}$, and is typically estimated by the first time that the Kaplan-Meier (KM) estimate crosses $0.5$, $\hat{\theta}^\mathrm{KM}_\mathrm{med} = \inf\{t \geq 0: \Skm(t) \leq 0.5\}$.
The standard confidence interval is obtained by inverting pointwise confidence intervals for $S(t)$: it contains every time $t$ at which $0.5$ lies in the exponential Greenwood confidence interval for $S(t)$  \citep{brookmeyer1982confidence}.
We analogously define the AI-powered median estimator as the first time that the AI-KM estimate crosses $0.5$, $\hat{\theta}^{\mathrm{XPP},\hat\lambda}_\mathrm{med} = \inf\{t \in [0,\tau]: \hat{S}^{\star\mathrm{XPP},\hat\lambda}(t) \leq 0.5\}$, 
and similarly form a confidence interval by inverting AI-KM confidence intervals.

\paragraph{Restricted mean survival time.}

The restricted mean survival time (RMST) for time horizon $\tau_\mathrm{mean}$ is defined as
\[
  \theta_\mathrm{mean}=\mathbb{E}\left[\min\{T,\taurmst\}\right]=\int_0^{\taurmst} S(t)dt,
\]
which is the area under the survival function up to $\taurmst$, or the average event-free time over the period $[0,\taurmst]$ \citep{royston2013restricted}, where $\taurmst$ can be any fixed time of scientific interest.
The standard estimator uses the KM estimator as a plug-in,
\begin{align*}
    \hat\theta^\mathrm{KM}_\mathrm{mean} = \int_0^{\taurmst} \Skm(t)dt,
\end{align*}
which reduces to a finite sum of rectangles because $\Skm(t)$ is
piecewise constant \citep{kaplan1958nonparametric}.
Confidence intervals can be derived from this estimator's asymptotically linear representation, where the influence function is simply that of the KM estimator integrated over $[0, \taurmst]$.
We similarly define the AI-powered RMST estimator and confidence intervals using the power-tuned XPP-KM estimator as a plug-in,
\begin{equation}
\label{eq:pp-rmst}
\hat\theta^{\mathrm{XPP},\hat\lambda}_\mathrm{mean} = \int_0^{\taurmst} \hat S^{\mathrm{XPP},\hat\lambda}(t)\,dt,
\end{equation}
where here we tune $\hat\lambda$ based directly on the asymptotic variance of Eq.~\eqref{eq:pp-rmst} (see Appendix~\ref{app:median-rmst} for details).

\section{Related Work}
\label{sect:related}

The AI-powered Kaplan-Meier (AI-KM) estimator uses predictions of conditional survival functions to improve estimation of the population survival function, retaining the uniform consistency and asymptotic normality of the Kaplan-Meier (KM) estimator without requiring the predictor to be sufficiently accurate or correctly specified in any sense.
In doing so, our work bridges ideas from nonparametric survival analysis, machine learning for event-time prediction, and semi-supervised inference.

\paragraph{Nonparametric and covariate-adjusted survival analysis.}
\citet{kaplan1958nonparametric} proposed the canonical nonparametric estimator of a population survival function under independent event and censoring times, $T \indep C$, where their estimator is the nonparametric maximum-likelihood estimator.
When event time and censoring are associated with common covariates, the KM estimator is generally inconsistent \citep{zeng2004estimating}, and a rich line of work addresses conditionally independent censoring,  $T \indep C \mid X$, 
by modeling the conditional survival function of event times \citep{beran1981nonparametric, Dabrowska1987-fh} or of censoring times \citep{Rotnitzky1995-ar}, or both, as in doubly robust augmented inverse-probability-of-censoring-weighted estimators \citep{robins1992recovery, bang2005doubly}.
A separate line of work uses prognostic covariates to improve efficiency \citep{murray1996nonparametric}, including covariate-adjustment methods in randomized trials \citep{Tsiatis2008-bz,Zhang2008-cj,Lu2008-qi}.
Similar to our work, these covariate adjustment approaches protect against model misspecification, with gains in efficiency commensurate with how well the predictions approximate the relevant conditional expectations; however, they only use the covariates of labeled patients.
In contrast, the AI-KM estimator is suited for the emerging setting in which investigators can access covariates from patients outside the trial, whose outcomes are either unknown or irrelevant for the trial at hand---for example, from patient databases, historical trials on the same population, or registry-based trials, in which participants are enrolled from an existing registry that also contains non-enrolled patients \citep{Lauer2013-he}. 
Another differentiating aspect of our work is demonstrating the estimator's compatibility with the high-dimensional patient covariates available today from a variety of modalities, such as histopathology and radiography images, and modern machine learning predictors that can handle such data.

\paragraph{Machine learning advancements in event-time prediction.}
Machine learning methods for predicting event times have progressed from the classical Cox proportional-hazards model \citep{Cox1972-qa} and random survival forests \citep{Ishwaran2008-cy} to neural architectures \citep{katzman2018deepsurv, Lee2018-yf, Kvamme2019-ud}, including for genomics \citep{Poirion2021-hu, Ching2018-ny}, histopathology \citep{Zhu2016-es}, or both \citep{Chen2021-rt, Chen2022-ef, Chen2022-rf}.
More recently, foundation models have emerged for histopathology \citep{Wang2024-gc, Chen2024-ph, Vorontsov2024-mh, Xu2024-ur, Scalbert2026-fq}, electronic health records \citep{Jiang2023-rr, wornow2023, steinberg2024motor}, multi-omics \citep{pmlr-v259-gelard25a, wang2024tmo}, and multiple modalities \citep{Xiang2025-wn, Ding2025-cq, Blankemeier2026-sx}, as well as tabular data \citep{Hollmann2025-bt}, with variants tailored for censored event-time data.  
Such models learn general-purpose representations that can be fine-tuned with smaller labeled datasets for event-time prediction \citep{steinberg2024motor, Wang2024-gc, Xiang2025-wn, Ding2025-cq}.
Any of these models above can be used with the AI-powered Kaplan-Meier estimator.
Though some can yield impressive prediction accuracy or calibration, these individual-level metrics do not by themselves yield frequentist guarantees when used to estimate the population survival function.
Our framework is complementary: it uses labeled data to provably debias the resulting estimator from prediction error, translating improvements in prediction into greater effective sample size.

\paragraph{Semi-supervised inference.}
Statistical inference with missing outcomes is a classical semiparametrics problem, addressed by augmented inverse-probability-weighted (AIPW) estimators \citep{robins1994estimation} and efficient influence function-based estimators \citep{tsiatis2006semiparametric, vanderlaan2006targeted, kennedy2024semiparametric}.
In semi-supervised inference\footnote{Not to be confused with semi-supervised learning. Here, the goal is to estimate some population-level parameter of the outcomes---such as the population survival function---not to train a model predicting outcomes from covariates.}, given a small labeled dataset and an ``unlabeled dataset'' like our covariate-only data, related estimators have been proposed for population means \citep{Zhang2019-zw}, linear regression coefficients \citep{Chakrabortty2018-tw}, and average treatment effects \citep{Kallus2025-pb}, typically focusing on deriving estimand-specific predictions that yield semiparametrically efficient estimators. 
Prediction-powered inference \citep{Angelopoulos2023-ly} (PPI) instead emphasizes the modular use of arbitrary, externally-trained predictors for the broad class of M-estimation problems, with subsequent cross-fitting variants \citep{zrnic2024cross} and tuning hyperparameters for further efficiency \citep{angelopoulos2026ppi++, miao2025assumption, Gan2024-si, Gronsbell2024, Kluger2025, ji2026predictions}.
The framework's prediction-debiasing mechanism also enables finite-sample, not just asymptotic, analysis and guarantees.
Inverse-probability-weighted variants handle labeling that is missing-at-random rather than missing-completely-at-random \citep{Chen2025-hi, Carlson2025-qk, Kluger2025, Testa2025-cf}; this missingness concerns whether a data point is labeled versus covariate-only, not censoring in the labeled data itself.
Our work extends prediction-powered ideas to the KM estimator, accommodating censored labeled data and a functional estimand: rather than debiasing the loss that characterizes an M-estimator or its gradient, we debias the asymptotically linear representation of the KM estimator, whose influence function takes the role of the loss gradient.
The resulting estimator can also be derived through semiparametric techniques for censored data \citep{robins1992recovery, tsiatis2006semiparametric, vanderlaan2006targeted}, treating the observed times of the covariate-only individuals as missing completely at random, and the event times of the labeled individuals as censored.
\citet{poulet2025prediction} also adapt prediction-powered ideas to average treatment effect estimation in randomized two-arm trials without covariate-only individuals outside of the trial, and \citet{tran2026prediction} extend this construction to the difference in restricted mean survival time (RMST) between the treatment and control arms, using arm-specific jackknife pseudo-values.
In contrast, the influence function of the KM estimator enables us to estimate the entire population survival function, and gives way to analogous estimators of the median (or any quantile of) survival time and RMST.

\paragraph{Distinction from historical or external control methods.}
Methods that use historical or external control arms also incorporate patients outside the trial, but use their outcomes.
Such methods consequently require strong assumptions about how patient outcomes can transfer between trials \citep{Pocock1976-zc, Viele2014-sa}, which typically limits their application to control arms, since little can be assumed about outcomes under new treatments.
In contrast, our method requires no outcomes for the covariate-only individuals, only that their covariates are from the same distribution as those of the labeled patients.
The AI-powered Kaplan-Meier estimator can therefore be used to estimate the survival function of a treatment arm as readily as the survival function of a control arm.

\begin{figure}[p]
\centering
\includegraphics[width=0.95\textwidth]{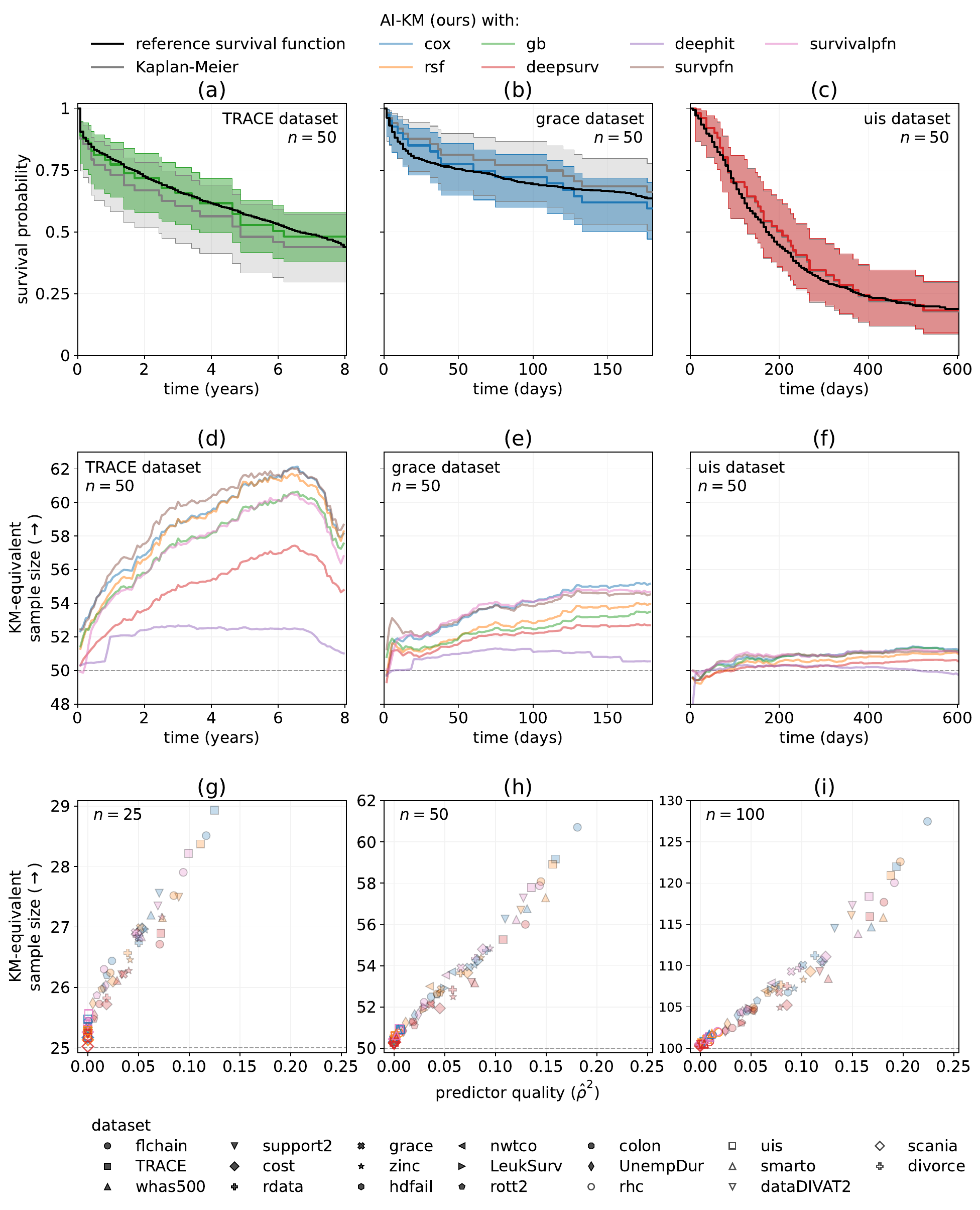} 
\caption{
\scriptsize
\emph{The AI-powered Kaplan-Meier (AI-KM) estimator increases effective sample size across dozens of real tabular datasets.}
(a-c) Examples of the Kaplan-Meier (KM) and AI-KM estimators from single trials with $n = 50$ labeled individuals, in three settings with varying degrees of AI-KM efficiency gain: (a) the \texttt{TRACE} dataset, with gradient-boosted survival trees as the conditional survival function predictor, (b) the \texttt{grace} dataset with a Cox model, and (c) the \texttt{uis} dataset with DeepSurv, a setting where the AI-KM estimator is nearly equivalent to the KM estimator due to poor predictions.
(d-f) For the same datasets, \texttt{TRACE}, \texttt{grace}, and \texttt{uis}, the KM-equivalent sample size over time: the number of labeled individuals the KM estimator would need to match the variance of the AI-KM estimator with $n = 50$ (horizontal dashed gray line; $> n$ favors AI-KM). This is computed as $n$ times the ratio of the KM variance to the AI-KM variance, each averaged over $200$ trials, for AI-KM estimators using different predictors (colors): Cox models, random survival forests, gradient boosted survival trees, DeepSurv, DeepHit, SurvPFN, and SurvivalPFN.
(g-i) Scatterplots for $n = 25$, $n = 50$, and $n = 100$ labeled individuals, respectively, of the KM-equivalent sample size for estimating the whole survival function ($> n$ favors AI-KM), versus a metric of predictor quality ($\hat\rho^2$, the squared time-integrated correlation between the predicted conditional survival functions and the KM influence function; see Appendix~\ref{app:metrics} for details), across $20$ real tabular event-time datasets and four predictors (colors match top legend).  
For clarity of visualization, $20$ out of the $34$ total datasets and four out of the seven total predictors are shown in (g-i); see Fig.~\ref{fig:tabcurve-row3-all} for all datasets and predictors.}
\label{fig:tabular}
\end{figure}

\section{Real data experiments}
\label{sect:experiments}

We demonstrate the efficiency gain of the AI-powered Kaplan-Meier (AI-KM) estimator over the KM estimator on thirty-four real tabular event-time datasets, three histopathology event-time datasets, and a radiography event-time dataset.
To illustrate the method's compatibility with a variety of event-time predictors, we show results with classical models such as Cox proportional-hazards models \citep{Cox1972-qa} and random survival forests \citep{Ishwaran2008-cy}, task-specific deep-learning models \citep{katzman2018deepsurv, Lee2018-yf}, tabular foundation models \citep{Bohm2026-hb, qi2026survivalpfn}, and predictors built on top of image embeddings from vision foundation models \citep{Scalbert2026-fq, Perez-Garcia2025-ln}.

\paragraph{Experiments with tabular data.}
We compared the AI-KM and KM estimators on thirty-four tabular event-time datasets from SurvSet \citep{Drysdale2022-na} (Appendix~\ref{app:experiments}).
For each dataset, containing $N_0$ data points, we ran $R = 200$ trials of the following experiment.
We randomly sampled $n \in \{25, 50, \ldots, 200\}$ data points as the labeled data (for some datasets, the smallest values of $n$ were omitted; see Appendix~\ref{app:tabular-datasets}), from which we computed the KM estimate and $95\%$ exponential Greenwood confidence intervals. 
We then computed the AI-KM estimate and $95\%$ confidence intervals (Alg.~\ref{alg:xpp-km}), using those same $n$ labeled data points, and the covariates of the remaining $N = N_0 - n$ data points as the covariate-only data (that is, simulating not having their observed times, $Y$).
The AI-KM estimator was computed using seven different event-time predictors, ranging from classical to foundation model-based: a Cox proportional-hazards model \citep{Cox1972-qa}, a random survival forest \citep{Ishwaran2008-cy}, gradient-boosted survival trees \citep{Ridgeway1999-bg, polsterl2020}, the deep learning methods DeepSurv \citep{katzman2018deepsurv} and DeepHit \citep{Lee2018-yf}, and the tabular foundation models SurvPFN \citep{Bohm2026-hb} and SurvivalPFN \citep{qi2026survivalpfn}.
All but the foundation models are trained on the labeled data during cross-fitting; the foundation models, which are based on prior-fitted networks \citep{Muller2021-oq}, instead take in the labeled data as context and predict for the held-out fold without updating model parameters.

\paragraph{AI-KM confidence intervals have coverage comparable to KM confidence intervals.}
To check statistical validity empirically, we computed the coverage of the $95\%$ confidence intervals on the eleven tabular datasets with at least $1000$ events, using the KM estimate on the full dataset as a proxy for the true population survival function (Fig.~\ref{fig:tabular-coverage-all-datasets}; coverage over time in Figs.~\ref{fig:tabular-coverage-grid1} and~\ref{fig:tabular-coverage-grid2}).
Across datasets, predictors, and values of $n$, AI-KM coverage is very similar to KM coverage, and where it falls below the nominal level, mainly at small $n$, so does KM coverage.
This behavior is not surprising, given the construction of the AI-KM estimator as the KM estimator plus a mean-zero correction, and suggests that the undercoverage is due to the finite-sample behavior of the KM estimator rather than prediction error.

\paragraph{AI-KM confidence intervals tend to be tighter than KM confidence intervals.}
We computed the KM-equivalent sample size, or the number of labeled individuals the KM estimator needs to match the variance of the AI-KM estimator using $n$ labeled individuals (Figs.~\ref{fig:tabular}d-i, \ref{fig:tabular-coverage-all-datasets}; Appendix~\ref{app:metrics}).
A value $> n$ means that the AI-KM provided a boost in effective sample size.
Across datasets, predictors, and values of $n$ considered, the KM estimator needed at least as many labeled individuals as the AI-KM estimator, and up to about $25\%$ more, to produce intervals of approximately the same width (Figs.~\ref{fig:tabular}g-i, \ref{fig:tabular-coverage-all-datasets}).

\paragraph{AI-KM efficiency gains are commensurate with prediction quality.}
Better prediction quality, as measured by $\hat\rho^2$, the time-integrated squared correlation between predicted conditional survival functions and the KM influence function (Eq.~\eqref{eq:are-rho}), is associated with greater efficiency gains for the AI-KM estimator (Fig.~\ref{fig:tabular}g-i).
The relationship follows the shape predicted by the theory in Section~\ref{sect:power-tuning-pp-km}: the KM-equivalent sample size is approximately $n/(1 - \hat\rho^2)$ when $n \ll N$, so that, for example, $\hat\rho^2 = 0.2$ corresponds to the KM estimator needing about $25\%$ more labeled individuals (see Appendix~\ref{app:metrics} for how $\hat\rho^2$ is estimated).

No single predictor enabled the greatest gain across datasets.
DeepHit and DeepSurv generally provided the least, but the advantage of any particular predictor was dwarfed by the spread over datasets (Fig.~\ref{fig:predictors}), as the gain is fundamentally upper-bounded by how predictive a dataset's covariates are of the event time (Appendix~\ref{app:var-reduction-perfect-predictions}).
The tabular datasets are from diverse sources \citep{Drysdale2022-na} and were collected for a variety of purposes, not necessarily event-time prediction, so their covariates vary in predictiveness.
Settings where domain knowledge can identify predictive covariates---for example, measurements of left-ventricular dysfunction in \texttt{TRACE}, which are predictive of time until death after myocardial infarction---are well-positioned to gain from the AI-KM estimator (Fig.~\ref{fig:tabular}a, d, g-i).
In contrast, datasets with covariates largely collected for administrative reasons, such as the primarily demographic \texttt{scania} and \texttt{divorce} (Table~\ref{tab:datasets}) see little variance reduction, although power-tuning keeps the variance no worse than that of the KM estimator (Fig.~\ref{fig:tabular}g-i).

\paragraph{AI-KM increases effective sample size for estimating the median and restricted mean survival time.}
The same trends hold when comparing the AI-KM-based estimator of the restricted mean survival time (RMST; Alg.~\ref{alg:xpp-RMST}) with its KM-based counterpart, and the AI-KM and KM estimators of the survival function at the median survival time, whose variance determines the width of the median confidence interval (Alg.~\ref{alg:xpp-median}; Appendix~\ref{app:median-width}).
Mirroring the results for the whole survival function above, the gains are largest for datasets with predictive covariates, such as \texttt{support2} and \texttt{TRACE}, and negligible for primarily demographic datasets, such as \texttt{scania} and \texttt{divorce} (Figs.~\ref{fig:tabscalar-rmst}, \ref{fig:tabscalar-median}).
For \texttt{support2}, one of the most favorable cases, the KM-based RMST estimator needs about $68$ labeled individuals to match the AI-KM-based estimator using $n = 50$, and over $300$ to match it using $n = 200$ (Fig.~\ref{fig:tabscalar-rmst}).
The gains for the RMST also tend to exceed those for the whole survival function.
For example, for the five datasets with the largest RMST gains, the KM-equivalent sample size at $n = 200$, taking the median over predictors, ranges from $1.15n$ to $1.52n$ for the RMST (Fig.~\ref{fig:tabscalar-rmst}b), versus $1.03n$ to $1.27n$ for the whole survival function.
 
\paragraph{Experiments with histopathology and radiography data.}
We conducted the same experiments on three histopathology datasets and one radiography dataset (Table~\ref{tab:image-datasets}), changing only the covariates given to the predictors.
The histopathology datasets were H\&E-stained diagnostic whole-slide images from the TCGA Breast Invasive Carcinoma (TCGA-BRCA), Kidney Renal Clear Cell Carcinoma (TCGA-KIRC), and Lung Adenocarcinoma (TCGA-LUAD) data collections \citep{tcga-brca-2012, tcga-kirc-2013, tcga-luad-2014}, paired with the patients' survival or censoring times and death indicators \citep{tcga2013, tcga2018}.
The radiography dataset, MIMIC-CXR, consisted of chest radiographs from MIMIC-CXR-JPG \citep{johnson2019mimiccxr, johnson2024physionet, pollard_physionet_2026}, paired with the patients' survival or censoring times and death indicators from MIMIC-IV \citep{Johnson2023-gh, johnson2024physionet-mimiciv-3.1, pollard_physionet_2026}.
The covariates were the first four principal components of each patient's image embedding from a vision foundation model---H-optimus-1 \citep{Scalbert2026-fq} for the histopathology datasets and RAD-DINO \citep{Perez-Garcia2025-ln} for MIMIC-CXR---concatenated with a few tabular covariates (Table~\ref{tab:image-datasets}; Appendix~\ref{app:image-datasets}).

\begin{figure}[t!]
\centering
\includegraphics[width=\textwidth]{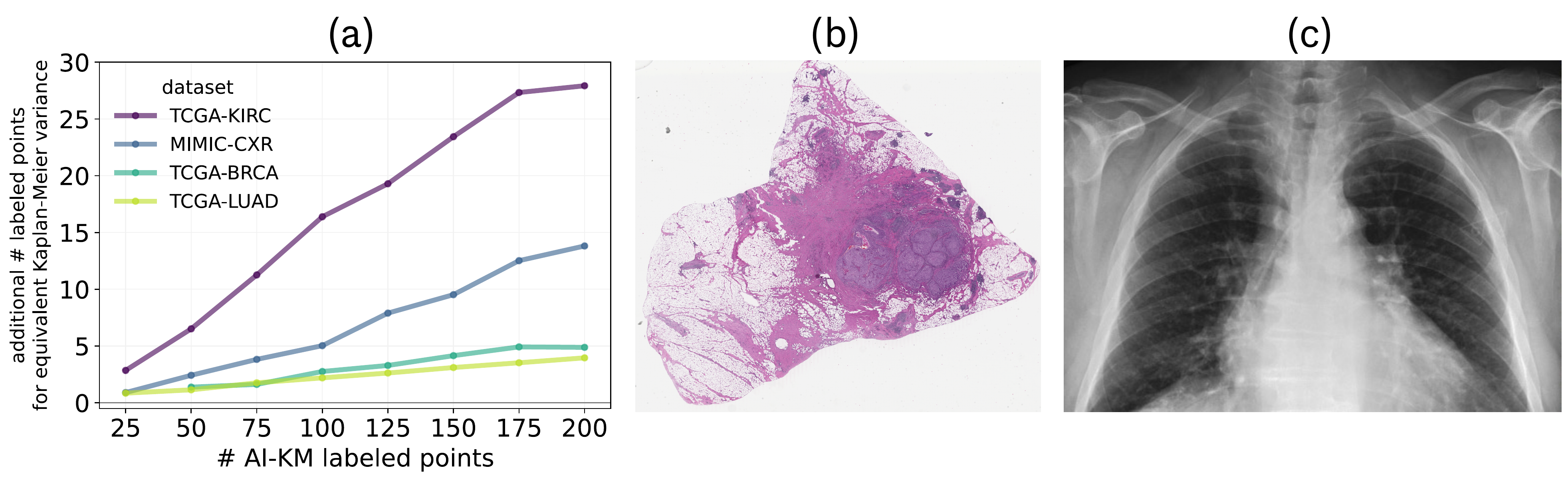} 
\caption{
\emph{The AI-powered Kaplan-Meier (AI-KM) estimator increases effective sample size using event-time predictions from TCGA oncology histopathology and MIMIC-CXR radiography.}
(a) Additional number of labeled individuals the Kaplan-Meier-based RMST estimator needs to match the variance of the AI-powered RMST estimator (Alg.~\ref{alg:xpp-RMST}; see Appendix~\ref{app:metrics} for details), against the number of labeled individuals, $n$, used by the AI-powered RMST estimator, for the TCGA Breast Invasive Carcinoma (TCGA-BRCA), Kidney Renal Clear Cell Carcinoma, and Lung Adenocarcinoma datasets, as well as the MIMIC-CXR chest radiography dataset.
Specifically, the y-axis is the median of the described quantity over the seven predictors described in Section~\ref{sect:experiments}, each trained on top of embeddings of the patient image and a few tabular covariates (see Appendix~\ref{app:image-datasets} for details).
For each dataset, the time horizon, $\taurmst$, defining the RMST was set to the time at which half of the full dataset is still at risk.
(b-c) Examples of histopathology whole-slide image from the TCGA-BRCA dataset (b) and chest radiograph from the MIMIC-CXR dataset (c), from which vision foundation model embeddings were extracted to train event-time predictors.
}
\label{fig:tcga-mimic-main}
\end{figure}

The AI-KM-based RMST estimator was more efficient than its KM-based counterpart across these datasets, predictors, and values of $n$ (Fig.~\ref{fig:tcga-mimic-main}a).
Taking the median over predictors at $n = 200$, the KM-based estimator needs more than $25$ additional labeled patients to match the AI-KM-based estimator for TCGA-KIRC, about $14$ for MIMIC-CXR, and fewer than $5$ for TCGA-LUAD and TCGA-BRCA.
The smaller gains compared to the tabular datasets may reflect that four principal components, chosen to keep the predictors learnable from low-$n$ labeled data points, retain only part of the survival-relevant information in the images.

\section{Discussion}
\label{sect:discussion}

We propose the AI-powered Kaplan-Meier (AI-KM) estimator, which combines censored event-time data, covariates from covariate-only individuals, and any event-time predictor to estimate the population survival function.
It keeps the guarantees of the celebrated Kaplan-Meier (KM) estimator, uniform consistency and asymptotic normality under minimal assumptions, while leveraging the predictions to increase effective sample size and produce tighter confidence intervals.
It also naturally gives way to analogous AI-powered estimators of the median and restricted mean survival time, which inherit these same qualities.
We close with observations from our analysis and experiments that we expect to matter most to practitioners.

\paragraph{Covariate predictiveness limits the gain more than the predictor does.}
No predictor was best across thirty-four real tabular datasets, and the spread in efficiency gain across datasets dwarfed the spread across predictors (Fig.~\ref{fig:predictors}).
Tabular foundation models were competitive but did not systematically outperform Cox models or random survival forests.
These observations are consistent with the fact that efficiency gain is bounded by how much of the variation in event times the covariates can explain (Appendix~\ref{app:var-reduction-perfect-predictions}), and no predictor can recover information that the covariates do not contain.
For investigators, the practical takeaway is to carefully choose covariates known to be prognostic of the event time, as opposed to, for example, gathering as many covariates as possible; datasets with primarily demographic or administrative covariates unrelated to the event time exhibited little efficiency gain (Fig.~\ref{fig:tabular}, Table~\ref{tab:datasets}).

\paragraph{Rich data modalities are limited by how much can be learned from small $n$.}
With the histopathology and radiography datasets, the gains were more modest than for the best tabular datasets (Fig.~\ref{fig:tcga-mimic-main}).
To keep the predictors trainable on as low as $n = 25$ labeled data points, we reduced each image embedding to four principal components, which likely discarded survival-relevant information.
Predictors pretrained on large external datasets are potentially the better route for leveraging images, genomics, electronic health records, and other rich data modalities for predicting event time when $n$ is small.

\paragraph{What makes a predictor useful here differs from both accuracy and calibration.}
A predictor selected by the typical metrics for discrimination or calibration in survival analysis does not necessarily provide the greatest efficiency gain.
Instead, the gain is governed by $\rho^2$, the time-integrated squared correlation between the predicted conditional survival functions and the influence function of the KM estimator (Eq.~\eqref{eq:are-rho}).
Specifically, the KM estimator needs about $n/(1 - \rho^2/(1 + n/N))$ labeled individuals, or approximately $n / (1 - \rho^2)$ when $N \gg n$ (Eq.~\eqref{eq:are-rho}).
Estimating $\rho^2$ from historical data could therefore inform sample-size calculations---for example, $\rho^2 = 0.2$ and $N \gg n$ yields about $25\%$ more patients.

\paragraph{Future directions.}
Several extensions are natural to consider next: importance weighting of the covariate-only predictions to correct for covariate shift between the labeled and covariate-only data; survival estimands in randomized two-arm trials, where both arms can share the covariate-only data (see Appendix~\ref{app:two-arm} for a sketch); and covariate-dependent censoring, $T \indep C \mid X$, through inverse-probability-of-censoring weighting with a flexibly estimated censoring model (Appendix~\ref{app:conditional-censoring}).

\section{Acknowledgments}

We are grateful to Rajesh Ranganath, Andy Shen, and Godwin Yung for helpful feedback on this work.

In this work, we used generative AI tools to assist in writing code, managing experiments, generating plots, editing mathematical proofs, and editing the manuscript.
We have not used such tools to generate writing from scratch or citations, and have reviewed and take full responsibility for the final form of the work.

\bibliographystyle{apalike}
\bibliography{bibliography}

\clearpage

\appendix

\section*{Appendix contents}
 
\begin{list}{}{\setlength{\leftmargin}{0pt}
\setlength{\itemsep}{1pt}}

\item \hyperref[app:efficiency]{\ref*{app:efficiency}
\quad Where the efficiency gain comes from}\dotfill\pageref*{app:efficiency}

\item \hyperref[app:estimator-details]{\ref*{app:estimator-details}
\quad Estimator details: the Kaplan-Meier influence function and post-processing}\dotfill\pageref*{app:estimator-details}

\item \hyperref[app:median-rmst]{\ref*{app:median-rmst}
\quad AI-powered median and restricted mean survival time estimators}\dotfill\pageref*{app:median-rmst}

\item \hyperref[app:experiments]{\ref*{app:experiments}\quad Experiment details}\dotfill\pageref*{app:experiments}

\item \hyperref[app:extensions]{\ref*{app:extensions}
\quad Extensions}\dotfill\pageref*{app:extensions}

\item \hyperref[sec:proofs]{\ref*{sec:proofs}\quad Proofs}\dotfill\pageref*{sec:proofs}

\end{list}

\section{Where the efficiency gain comes from}
\label{app:efficiency}

How much can the predictions tighten confidence intervals?
In this section, we build intuition by writing the relative efficiency of the $\lambda^\star$-weighted prediction-powered Kaplan-Meier (PP-KM) estimator in terms of a particular correlation, $\rho$ (Appendix~\ref{app:efficiency-rho}), and show that $\rho^2$ is capped by how much of the Kaplan-Meier (KM) influence function the covariates explain, regardless of the predictor (Appendix~\ref{app:ceiling}).
Throughout, we state results for a fixed predictor, $\hat S$, though by Eq.~\eqref{eq:xpp-tuned-avar}, the same ideas hold for the cross-prediction-powered estimator with $\hat S$ replaced by the expected predictor, $\bar S$.

\subsection{Power-tuning and the time-integrated variance}
\label{app:power-tuning}

For any fixed $\lambda \in \mathbb{R}$, the $\lambda$-weighted PP-KM estimator is pointwise asymptotically normal with variance $\sigma^2_{\mathrm{PP},\lambda}(t)$ in Eq.~\eqref{eq:var-tuned-ppkm}.
Expanding $\Var(\phi(t) - \lambda \hat S_X(t))$, using $\Var(\phi(t)) = \sigma^2_{\mathrm{KM}}(t)$, and integrating over $[0, \tau]$ gives
\begin{equation}
\label{eq:pp-lambda-quadratic}
\mathcal{V}(\lambda) = \int_0^\tau \sigma^2_{\mathrm{PP},\lambda}(t)\,dt
= \int_0^\tau \sigma^2_{\mathrm{KM}}(t)\,dt - 2\lambda\int_0^\tau \Cov\left(\phi(t), \hat S_X(t)\right)dt + (1+p)\,\lambda^2\int_0^\tau \sigma^2_{\hat S}(t)\,dt.
\end{equation}
If $\int_0^\tau \sigma^2_{\hat S}(t)\,dt > 0$, this is strictly convex in $\lambda$, with the unique minimizer $\lambda^\star$ given in Section~\ref{sect:power-tuning-pp-km} achieving a minimum value of
\begin{equation}
\label{eq:v-lambda-star}
\mathcal{V}(\lambda^\star) = \int_0^\tau \sigma^2_{\mathrm{KM}}(t)\,dt - \frac{\left(\int_0^\tau \Cov\left(\phi(t), \hat S_X(t)\right)dt\right)^2}{(1+p)\int_0^\tau \sigma^2_{\hat S}(t)\,dt}
\le \int_0^\tau \sigma^2_{\mathrm{KM}}(t)\,dt = \mathcal V(0).
\end{equation}
That is, the time-integrated asymptotic variance of the $\lambda^\star$-weighted PP-KM estimator is no greater than that of the KM estimator, $\mathcal{V}(0)$.
Furthermore, because $\mathcal V$ is convex, its minimizer over $[0, 1]$ is $\lambda^\star$ clipped to $[0, 1]$, so the same statement holds for the PP-KM estimator weighted by clipped $\lambda^\star$.
Note that this statement regards the time-integrated variance; it does not imply a variance reduction at every time.

\subsection{Relative efficiency in terms of time-integrated prediction correlation}
\label{app:efficiency-rho}

Let $\rho \in [-1, 1]$ be the time-integrated correlation in Eq.~\eqref{eq:are-rho}, with which we can write Eq.~\eqref{eq:v-lambda-star} as
\[
\mathcal V(\lambda^\star) = \left(1 - \frac{\rho^2}{1+p}\right) \int_0^\tau \sigma^2_{\mathrm{KM}}(t)\,dt,
\]
since \mbox{$\left(\int_0^\tau \Cov(\phi(t), \hat S_X(t))\,dt\right)^2 = \rho^2 \int_0^\tau \sigma^2_{\mathrm{KM}}(t)\,dt \int_0^\tau \sigma^2_{\hat S}(t)\,dt$}.
Using this expression for $\mathcal V(\lambda^\star)$ then gives the relative efficiency, with respect to time-integrated asymptotic variance, as
\[
\frac{\int_0^\tau \sigma^2_{\mathrm{KM}}(t)\,dt}{\mathcal V(\lambda^\star)} = \frac{1}{1 - \rho^2/(1+p)}
\]
(Eq.~\eqref{eq:are-rho}, first expression).
That is, the predictions remove a $\rho^2/(1+p)$-fraction of the time-integrated variance of the KM estimator.
When $\lambda^\star$ is clipped to $[0, 1]$, this relative efficiency lies between $1$ and $1/(1 - \rho^2/(1+p))$.
In particular, if $\rho \le 0$, then $\lambda^\star = \rho\,\sqrt{\int_0^\tau \sigma^2_\mathrm{KM}(t)\,dt \big/ \int_0^\tau \sigma^2_{\hat S}(t)\,dt}\,\big/\,(1 + p) \le 0$ is clipped to $0$, and the estimator reduces to the KM estimator.

\subsection{Upper bound on the gain determined by covariate predictiveness}
\label{app:ceiling}
\label{app:var-reduction-perfect-predictions}

Regardless of the predictor, the time-integrated correlation in Eq.~\eqref{eq:are-rho} that determines the relative efficiency is capped based on how predictive the covariates, $X$, are of the KM influence function, as captured by the variance over $X$ of $\E[\phi(t) \mid X]$.
\begin{proposition}
\label{prop:ceiling}
Let $g: [0,\tau] \times \mathcal{X} \to [0,1]$ be jointly measurable---for example, a fixed predictor, $g(t, x) = \hat S_x(t)$, or the expected cross-fitted predictor, $g(t, x) = \bar S_x(t)$---with $\int_0^\tau \Var(g(t, X))\,dt > 0$, and suppose $\int_0^\tau \sigma^2_{\mathrm{KM}}(t)\,dt > 0$.
Under Assumptions~\ref{ass:indep_cens}--\ref{ass:risk_set_positivity},
\[
\rho_g^2 = \frac{\left(\int_0^\tau \Cov\left(\phi(t), g(t, X)\right) dt\right)^2}{\int_0^\tau \sigma^2_{\mathrm{KM}}(t)\,dt \int_0^\tau \Var\left(g(t, X)\right) dt}
\;\le\;
R^2_X = \frac{\int_0^\tau \Var\left(\E[\phi(t) \mid X]\right) dt}{\int_0^\tau \sigma^2_{\mathrm{KM}}(t)\,dt}.
\]
If $R^2_X > 0$, equality holds if and only if $g$ is an affine function of $\E[\phi(t) \mid X]$.
That is, any $g$ that can be written as follows attains the bound: there exist a constant $c \neq 0$ and a function $a: [0,\tau] \to \mathbb{R}$ such that $g(t, X) = c \E[\phi(t) \mid X] + a(t)$.
Consequently, for any predictor, the time-integrated asymptotic relative efficiency in Eq.~\eqref{eq:are-rho} is at most $1/(1 - R^2_X/(1+p))$.
\end{proposition}

\begin{proof}
Under Assumptions~\ref{ass:indep_cens}--\ref{ass:risk_set_positivity}, $\phi(t)$ is bounded on $[0, \tau]$ (see the proof of Theorem~\ref{thm:pp-clt}), and $g$ is bounded, so all moments below are finite and Fubini's theorem applies.
Let $m(t, X)$ be a jointly measurable version of $\E[\phi(t) \mid X = x]$.
Since $g(t, X)$ is a function of $X$, the law of total expectation gives, for each $t$,
\[
\Cov\left(\phi(t), g(t, X)\right)
= \E\left[m(t, X)\, g(t, X)\right] - \E\left[m(t, X)\right] \E\left[g(t, X)\right]
= \Cov\left(m(t, X), g(t, X)\right).
\]
Applying the Cauchy–Schwarz inequality to the inner product $\langle u, v \rangle = \int_0^\tau \E[u(t, X) v(t, X)] \, dt$, with centered functions $u(t, X) = m(t, X) - \E[m(t, X)]$ and $v(t, X) = g(t, X) - \E[g(t, X)]$, gives
\[
\left(\int_0^\tau \Cov\left(\phi(t), g(t, X)\right) dt\right)^2
\le \int_0^\tau \Var\left(m(t, X)\right) dt \int_0^\tau \Var\left(g(t, X)\right) dt,
\]
and dividing by $\int_0^\tau \sigma^2_{\mathrm{KM}}(t)\,dt \int_0^\tau \Var(g(t, X))\,dt$ gives $\rho_g^2 \le R^2_X$ as desired.
Equality holds when the Cauchy–Schwarz inequality holds with equality, which is if and only if the two centered functions are proportional almost everywhere: $g(t, X) - \E[g(t, X)] = c\cdot(m(t, X) - \E[m(t, X)])$, which, rearranging and using $\E[m(t, X)] = \E[\phi(t)] = 0$, is the stated condition of $g(t, X) = c\E[\phi(t) \mid X] + a(t)$ with $a(t) = \E[g(t, X)]$.
\end{proof}

This result holds under independent event and censoring times (Assumption~\ref{ass:indep_cens}).
When censoring is also independent of the covariates, the part of the KM influence function explained by the covariates is simply the deviation of the conditional survival function from the population survival function, and the ceiling is attained by perfect predictions.

\begin{proposition}
\label{prop:ceiling-indep}
If, in addition, $C \indep (T, X)$, then $\E[\phi(t) \mid X] = S_X(t) - S(t)$ for $t \in [0, \tau]$, so
\[
R^2_X = \frac{\int_0^\tau \Var\left(S_X(t)\right) dt}{\int_0^\tau \sigma^2_{\mathrm{KM}}(t)\,dt},
\]
and the bound in Proposition~\ref{prop:ceiling} is attained by the true conditional survival functions, $g(t, x) = S_x(t)$.
\end{proposition}

\begin{proof}
By a standard result \citep{robins1992recovery, tsiatis2006semiparametric},
the influence function in Eq.~\eqref{eq:km-if} is equivalent to the following augmented inverse-probability-of-censoring-weighted (IPCW) form:
\[
\phi(t) = \frac{\Delta}{G(T^-)} (\mathbf{1}\{T > t\} - S(t))
  + \int_0^\infty \frac{\E[\mathbf{1}\{T > t\} - S(t) \mid T \ge u]}{G(u)}\,dM_C(u),
\]
where recall that $G(t) = P_C(C > t)$ is the survival function of the censoring times, and $M_C(u) = N_C(u) - \int_0^u \mathbf{1}[Y \ge s]\,d\Lambda_C(s)$ is the censoring martingale.
By $C \indep (T, X)$ and the law of total expectation, the conditional expectation of the first term is $\E[\Delta (\mathbf{1}\{T > t\} - S(t)) /G(T^-) \mid X] = S_X(t) - S(t)$.
For the second term, $C \indep (T, X)$ means that at every time $u$, individuals still at risk are censored at the same rate, regardless of their covariates.
So, for any value of $X$, the observed number censored at $u$ matches the expected number on average, which means each increment $dM_C(u)$ has mean zero given $X$.
The weight on each increment, $\E[\mathbf{1}\{T > t\} - S(t) \mid T \ge u]/G(u)$, is a fixed, bounded function of time, so the integral is a weighted sum of zero-mean terms and thus is also mean-zero given $X$.
Altogether, we have $\E[\phi(t) \mid X] = S_X(t) - S(t)$, and $g(t, x) = S_x(t)$ attains the ceiling in Proposition~\ref{prop:ceiling} with $c = 1$ and $a(t) = S(t)$.
\end{proof}


\paragraph{Intuition.}
The influence function separates into the part explained by the covariates, $\E[\phi(t) \mid X]$, and a remainder, $\phi(t) - \E[\phi(t) \mid X]$, with which no function of the covariates can covary.
The fraction of the KM estimator's time-integrated variance explained by the covariates, $R^2_X$, characterizes a cap on the gain that no predictor can exceed, and $\rho^2$ quantifies how much of this cap a given predictor reaches.
Perfect predictions of $\E[\phi(t)\mid X]$ are not necessary to reach the bound; by Proposition~\ref{prop:ceiling}, any $g = c\E[\phi(t)\mid X] + a(t)$ with $c > 0$ attains it.
That is, predictions that are systematically too high or too low (a shift by any function of time) or too spread out or compressed (scaling by a positive constant) need not necessarily lose efficiency.
We can see this intuitively by observing that a shift cancels in the difference of the two sample means in Eq.~\eqref{eq:ppkm-tuned}, and that scaling is absorbed by power-tuning $\lambda$.

\section{Estimator details}
\label{app:estimator-details}

\subsection{Kaplan-Meier influence function}
\label{app:km-if}

The Kaplan-Meier influence function, reprinted here from Eq.~\eqref{eq:km-if}, is
\begin{align*}
  \phi_i(t) = -S(t)\int_0^t\frac{dM_i(u)}{S(u)G(u^-)},
\end{align*}
where $G(u) = P_C(C > u)$ is the survival function of the censoring time, and $M_i(u)$ is known as the counting process martingale for the $i$-th individual:
\begin{align*}
    M_i(u) = N_i(u)-\int_0^u \mathbf{1}[Y_i \ge s] \, d\Lambda(s),
    \qquad
    N_i(u)=\mathbf{1}[Y_i \le u, \Delta_i=1].
\end{align*}
The quantity $N_i(u)$, called the event counting process, is a step function that jumps when the event takes place (if it does).
The counting process martingale, $M_i(u)$, then quantifies the deviation between the event counting process we observe, $N_i(u)$, and the expected number of events up until time $u$, which depends on the cumulative hazard function of the event time, $\Lambda(t) = \int_0^t dF(s)/S(s^-)$ (which equals $-\log S(t)$ when $S(t)$ is continuous).
If the event occurs (and $N_i(u)$ jumps) unexpectedly early, then $M_i(u)$ is positive; if, on the other extreme, the event never occurs, then $M_i(u)$ is negative.
The influence function reweights and integrates this counting process martingale over time.

The empirical influence function, which we use for plug-in estimators of asymptotic variances throughout (Eqs.~\eqref{eq:ppkm_est_var}, \eqref{eq:xpp-var-est}, \eqref{eq:xpp-tuned-var-est}), is given by
\begin{equation}
\label{eq:phi-hat}
    \hat\phi_i(t) = -\Skm(t) \sum_{t_j \le t} \frac{d\hat{M}_i(t_j)}
    {\Skm(t_j)\Gkm(t_j^-)}, 
    \qquad d\hat{M}_i(t_j) = dN_i(t_j) - \mathbf{1}[Y_i \ge t_j]\frac{d(t_j)}{\mathcal{Y}(t_j)}.
\end{equation}

\subsection{Post-processing and the exponential Greenwood interval}
\label{app:monotonicity}

The prediction-powered Kaplan-Meier (PP-KM; Eq.~\eqref{eq:simple-ppKM}) and cross-prediction-powered Kaplan-Meier (XPP-KM; Eq.~\eqref{eq:xppkm}) point estimates need not be non-increasing or lie in $[0, 1]$, because the correction added to the Kaplan-Meier (KM) estimate is not monotone. 
Algorithm~\ref{alg:xpp-km} therefore clips the point estimate to $[0,1]$, forms the confidence interval on the $\log(-\log)$ scale, and sorts the point estimates and the bounds over the time grid \citep{Chernozhukov2009-sf}.

For any estimate of the survival function, $\hat S(t) \in (0,1)$, with asymptotic variance estimate $\hat\sigma^2(t)$, the $\log(-\log)$-scale interval is
\begin{align*}
    \left[\exp\left(-\exp(c_+(t))\right), \, \exp\left(-\exp(c_-(t))\right)\right],
\qquad
c_\pm(t) = \log(-\log \hat S(t)) \pm z_{1-\alpha/2}\sqrt{\frac{\hat\sigma^2(t)}{n\,\hat S(t)^2 (\log \hat S(t))^2}},
\end{align*}
with both bounds set to $\hat S(t)$ if $\hat S(t) \in \{0, 1\}$, by standard convention.
With $\hat S(t) = \Skm(t)$ and the Greenwood variance estimate as $\hat{\sigma}^2(t)$, this expression is the standard \emph{exponential Greenwood} interval for the KM estimator \citep{Kalbfleisch2002-ss}, which we refer to as the KM interval and compare to throughout the experiments. 
None of these post-processing steps affects asymptotic validity: when $0 < S(t) < 1$, clipping and the edge-case rule are inactive with probability tending to one, the transformation is handled by the delta method, and rearrangement preserves uniform consistency on the grid \citep{Chernozhukov2009-sf} and, under the conditions of Corollary~\ref{cor:alg1-coverage}, leaves the pointwise intervals unchanged with probability tending to one (see its proof in Appendix~\ref{app:proof-cor-alg1}).

\section{AI-powered median and restricted mean survival time estimators}
\label{app:median-rmst}

Section~\ref{sect:median-rmst} defines the AI-powered estimators of the median survival time and the restricted mean survival time (RMST); here we explicitly write their confidence intervals, algorithms, and guarantees.

\subsection{Median survival time}
\label{sec:median}
\label{app:median-width}

For an AI-powered median confidence interval (Alg.~\ref{alg:xpp-median}), let $[l(t), u(t)]$ denote the confidence interval constructed for time $t$ in Algorithm~\ref{alg:xpp-km} before the final rearrangement step, and take
\begin{equation}
\label{eq:median-ci}
 I^{\mathrm{XPP},\hat\lambda}_\mathrm{med} = \left\{t \in [0,\tau]: 0.5 \in [l(t), u(t)]\right\},
\end{equation}
which is an interval whenever the confidence intervals are non-increasing in $t$.

If $S(t)$ has a positive density $f(t)$ at $\theta_\mathrm{med}$, linearizing an estimate $\hat S(t)$ near $\theta_\mathrm{med}$ gives $\hat\theta_\mathrm{med} - \theta_\mathrm{med} \approx (\hat S(\theta_\mathrm{med}) - S(\theta_\mathrm{med}))/f(\theta_\mathrm{med})$.
The interval endpoints in Eq.~\eqref{eq:median-ci} are then roughly where $S(t) \, \pm \, z_{1-\alpha/2}\, \sigma(t) \, / \, \sqrt n$ crosses $0.5$ , so its width is approximately $2 \, z_{1-\alpha/2} \, \sigma(\theta_\mathrm{med})/(\sqrt n f(\theta_\mathrm{med}))$, where $\sigma^2(t)$ is the asymptotic variance of $\hat{S}(t)$.
(This result does not require an estimate of $f(t)$ \citep{brookmeyer1982confidence}.)
The ratio of the AI-KM and KM interval widths is then roughly $\sigma_{\mathrm{XPP},\lambda^\star}(\theta_\mathrm{med})/\sigma_{\mathrm{KM}}(\theta_\mathrm{med})$, meaning the variance reduction provided by the AI-KM estimator at $\theta_\mathrm{med}$ translates to a tighter interval for the median survival time.

\begin{algorithm}[ht!]
\caption{AI-powered median survival time estimator and confidence interval.}
\label{alg:xpp-median}
\begin{algorithmic}[1]

    \Input Labeled data $\{(X_i, Y_i, \Delta_i)\}_{i = 1}^n$, covariate-only data $\{(X'_i)\}_{i = 1}^N$, number of folds $K$, time horizon $\tau$, time grid $\mathcal{T} = \{t_1 < t_2 < \dots < t_M = \tau \}$ at which to estimate $S(t)$, level $\alpha$.

    \State Run Algorithm~\ref{alg:xpp-km} to obtain, for each $t \in \mathcal{T}$, the point estimate $\hat{S}^{\star\mathrm{XPP},\hat\lambda}(t)$, as well as the confidence interval $[l(t), u(t)]$ before the final rearrangement step.

    \State Compute the point estimate:
    \[\hat{\theta}^{\mathrm{XPP},\hat\lambda}_\mathrm{med} \leftarrow \min\left\{t \in \mathcal{T} : \hat{S}^{\star\mathrm{XPP},\hat\lambda}(t) \leq 0.5\right\}.
    \]

    \State Compute the confidence interval:
    \[
    I^{\mathrm{XPP},\hat\lambda}_\mathrm{med} \leftarrow \left\{t \in \mathcal{T} : l(t) \leq 0.5 \leq u(t)\right\}.
    \]
    
    \Output Point estimate, $\hat{\theta}^{\mathrm{XPP},\hat\lambda}_\mathrm{med}$, and confidence interval, $ I^{\mathrm{XPP},\hat\lambda}_\mathrm{med}$, where either is reported as $> \tau$ if the corresponding set is empty or extends to $\tau$.
    
\end{algorithmic}
\end{algorithm}

\begin{corollary}\label{cor:median}
    Suppose $S(\theta_\mathrm{med}) = 0.5$ (e.g., $S$ is continuous at $\theta_\mathrm{med}$) and $\theta_\mathrm{med} \le \tau$.
    Under Assumptions~\ref{ass:indep_cens}--\ref{ass:S_nonincr} and~\ref{ass:stability2}, if $\Var(\phi(\theta_\mathrm{med}) - \E[\phi(\theta_\mathrm{med}) \mid X]) > 0$ and $\liminf_{n\to\infty}\int_0^\tau \sigma^2_{\bar S}(s)\,ds > 0$, then the confidence interval in Eq.~\eqref{eq:median-ci} is asymptotically valid:
    \begin{align*}
        \lim_{\substack{n, N\to\infty \\ n / N \to p}} \mathbb{P}\left(\theta_\mathrm{med} \in I^{\mathrm{XPP},\hat\lambda}_\mathrm{med} \right)= 1 - \alpha.
    \end{align*}
\end{corollary}
See Appendix~\ref{app:proof-cor-median} for the proof.

\subsection{Restricted mean survival time}
\label{app:rmst}

Since the asymptotically linear representation of the KM estimator in Eq.~\eqref{eq:asymp-linear} holds uniformly over $t \in [0,\tau]$ \citep{gill1983,vandervaart1996weak}, integrating it over $[0, \taurmst]$ gives an asymptotically linear representation for the KM-based RMST estimator,
\begin{equation}
\label{eq:rmst-km-linear}
\sqrt{n}\left(\hat\theta^\mathrm{KM}_\mathrm{mean} - \theta_\mathrm{mean}\right) = \frac{1}{\sqrt{n}}\sum_{i=1}^n \psi_i + o_p\left(1\right),\qquad\psi_i = \int_0^{\taurmst} \phi_i(t)\,dt.
\end{equation}
Hence $\sqrt{n}(\hat\theta^\mathrm{KM}_\mathrm{mean} - \theta_\mathrm{mean}) \xrightarrow{d} \mathcal{N}(0, \sigma^2_\mathrm{mean,KM})$ with $\sigma^2_\mathrm{mean,KM} = \Var(\psi)$.
We estimate $\sigma^2_\mathrm{mean,KM}$ by the empirical variance of $\hat\psi_i = \int_0^{\taurmst} \hat\phi_i(t)\,dt$, which coincides with the standard Greenwood-type variance estimate of the RMST (Appendix~\ref{app:greenwood}), and form the Wald interval $\hat\theta^\mathrm{KM}_\mathrm{mean} \pm z_{1-\alpha/2}\,\hat\sigma_\mathrm{mean,KM}/\sqrt{n}$.

Integrating the $\lambda$-weighted XPP-KM estimator in Eq.~\eqref{eq:xppkm-tuned} over $[0,\taurmst]$ in the same way gives the AI-powered RMST estimator in Eq.~\eqref{eq:pp-rmst}, which for a given $\lambda$ can be written as
\begin{equation}
\label{eq:mean-pp}
\hat\theta^{\mathrm{XPP},\lambda}_\mathrm{mean} = \int_0^{\taurmst} \hat S^{\mathrm{XPP},\lambda}(t)\,dt
= \hat\theta^\mathrm{KM}_\mathrm{mean} + \lambda\left(\frac{1}{N}\sum_{i=1}^N \hat\mu^{\mathrm{avg}}_{X'_i} - \frac{1}{n}\sum_{i=1}^n \hat\mu^{(j(i))}_{X_i}\right),
\end{equation}
where $\hat\mu^{(j)}_x = \int_0^{\taurmst} \hat S^{(j)}_x(t)\,dt$ is the RMST for covariates $x$ predicted by the $j$-th model and $\hat\mu^{\mathrm{avg}}_x = \frac{1}{K}\sum_{j=1}^K \hat\mu^{(j)}_x$.
That is, the KM-based estimate is corrected by $\lambda$ times the difference between the average predicted RMST of the covariate-only and the labeled individuals, analogous to how the $\lambda$-weighted XPP-KM estimator in Eq.~\eqref{eq:xppkm-tuned} corrects $\Skm(t)$.
Likewise, $\sqrt{n}(\hat\theta^{\mathrm{XPP},\lambda}_\mathrm{mean} - \theta_\mathrm{mean}) \xrightarrow{d} \mathcal{N}(0, \sigma^2_{\mathrm{mean},\lambda})$, where, with $\bar\mu_x = \int_0^{\taurmst} \bar S_x(t)\,dt$,
\[
\sigma^2_{\mathrm{mean},\lambda} = p\,\lambda^2 \Var\left(\bar\mu_X\right) + \Var\left(\psi - \lambda\,\bar\mu_X\right),
\]
which is the $\lambda$-weighted XPP-KM asymptotic variance in Eq.~\eqref{eq:xpp-tuned-avar} with $\phi(t)$ and $\bar S_X(t)$ replaced by $\psi$ and $\bar\mu_X$, respectively.

\paragraph{Power-tuning for the RMST.}
Rather than use the $\hat\lambda$ of Algorithm~\ref{alg:xpp-km}, which is tuned for the whole survival function, we tune $\hat\lambda$ based on the variance of the AI-powered RMST estimator: $\sigma^2_{\mathrm{mean},\lambda}$ is minimized by
\begin{equation}
\label{eq:lambda-star-rmst}
\lambda^\star_\mathrm{RMST} = \frac{\Cov\left(\psi, \bar\mu_X\right)}{(1 + p)\Var\left(\bar\mu_X\right)}.
\end{equation}
As for $\hat\lambda$ of Algorithm~\ref{alg:xpp-km}, we estimate $\lambda^\star_\mathrm{RMST}$ using the cross-fitted predictions, clip it to $[0,1]$, take the plug-in estimate $\hat{\sigma}^2_{\mathrm{mean},\hat\lambda}$, and form the Wald interval $\hat\theta^{\mathrm{XPP},\hat\lambda}_\mathrm{mean} \pm z_{1-\alpha/2}\,\hat\sigma_{\mathrm{mean},\hat\lambda}/\sqrt{n}$ (Algorithm~\ref{alg:xpp-RMST}).

\begin{algorithm}[ht!]
\caption{The AI-powered restricted mean survival time (RMST) estimator and confidence interval.}
\label{alg:xpp-RMST}
\begin{algorithmic}[1]

    \Input Labeled data $\{(X_i, Y_i, \Delta_i)\}_{i = 1}^n$, covariate-only data $\{X'_i\}_{i = 1}^N$, number of folds $K$, RMST time horizon $\taurmst \in (0, \tau]$, time grid $\mathcal{T} = \{t_1 < t_2 < \dots < t_M=\taurmst\}$, level $\alpha$.

    \State Run Algorithm~\ref{alg:xpp-km} to get $\hat\phi_i(t)$, $\hat S^{(j(i))}_{X_i}(t)$, and $\hat S^{\mathrm{avg}}_{X'_i}(t)$ for each $t \in \mathcal{T}$.

    \State Integrate over $[0,\taurmst]$ for each individual:
    \[
    \hat\psi_i \leftarrow \int_0^{\taurmst} \hat\phi_i(t)\,dt, \qquad
    \hat\mu^{(j(i))}_{X_i} \leftarrow \int_0^{\taurmst} \hat S^{(j(i))}_{X_i}(t)\,dt, \qquad
    \hat\mu^{\mathrm{avg}}_{X'_i} \leftarrow \int_0^{\taurmst} \hat S^{\mathrm{avg}}_{X'_i}(t)\,dt.
    \]

    \State Compute $\hat{\lambda}$:
    \[
    \hat\lambda \leftarrow \max \left\{0, \, \min \left\{1, \, \frac{\widehat{\mathrm{Cov}}_n(\hat\psi_i,\hat\mu^{(j(i))}_{X_i})}{\Bigl(1+\frac nN\Bigr)\hatVar_N(\hat\mu^{\mathrm{avg}}_{X'_i})} \right \} \right\}
    \]

    \State Compute the point estimate, using $\hat S^{\mathrm{XPP},\hat\lambda}(t)$ from Eq.~\eqref{eq:xppkm-tuned}:
    \[
    \hat\theta^{\mathrm{XPP},\hat\lambda}_\mathrm{mean} \leftarrow \int_0^{\taurmst} \hat S^{\mathrm{XPP},\hat\lambda}(t)\,dt
    \]

    \State Compute the variance estimate:
    \[
    \hat\sigma^2_{\text{mean},\hat{\lambda}} \leftarrow \hat{\lambda}^2 \, \frac nN \, \hatVar_N(\hat\mu^{\mathrm{avg}}_{X'_i})
    + \hatVar_n(\hat\psi_i - \hat\lambda\,\hat\mu^{(j(i))}_{X_i})
    \]

    \Output Point estimate, $\hat\theta^{\mathrm{XPP},\hat\lambda}_\mathrm{mean}$, and confidence interval, $\hat\theta^{\mathrm{XPP},\hat\lambda}_\mathrm{mean} \pm z_{1-\alpha/2} \frac{\hat\sigma_{\mathrm{mean},\hat\lambda}}{\sqrt{n}}$.

\end{algorithmic}
\end{algorithm}

\begin{corollary}
\label{cor:pprmst}
Suppose Assumptions~\ref{ass:indep_cens}--\ref{ass:S_nonincr} and~\ref{ass:stability2} hold, $\Var(\psi - \mathbb{E}[\psi \mid X]) > 0$ and $\liminf_{n\to\infty}\Var(\bar\mu_X)>0$.
Then the confidence interval constructed by Algorithm~\ref{alg:xpp-RMST} is asymptotically valid:
\begin{align*}
    \lim_{\substack{n, N\to\infty \\ n / N \to p}} \mathbb{P}\left(\theta_\mathrm{mean} \in \hat\theta^{\mathrm{XPP},\hat\lambda}_\mathrm{mean} \pm z_{1-\alpha/2}\,\frac{\hat\sigma_{\mathrm{mean},\hat\lambda}}{\sqrt{n}}\right) = 1 - \alpha.
\end{align*}
\end{corollary}
See Appendix~\ref{app:proof-cor-rmst} for the proof.

\section{Experiment details}
\label{app:experiments}

The following settings were shared by all experiments.
\paragraph{Sample sizes and trials.}
We sampled $n \in \{25, 50, \dots, 200\}$ labeled individuals, excluding $(\text{dataset}, n)$ tuples for which more than $5\%$ of random draws of $n$ rows would be expected to contain fewer than two events or fewer than two censored rows.
This excluded $n = 25$ for \texttt{dataDIVAT1}, \texttt{LeukSurv}, \texttt{nwtco}, \texttt{smarto}, and TCGA-BRCA; $n \in \{25, 50\}$ for \texttt{actg}; and $n \in \{25, 50, 75\}$ for \texttt{dataDIVAT3}, \texttt{hdfail}, and \texttt{prostateSurvival}.
We also skipped any SurvPFN \citep{Bohm2026-hb} trial where any training fold during cross-fitting contained less than $3$ events, since the SurvPFN implementation does not fit on such a training set. 

\paragraph{Cross-fitting.}
We used $K = \min(10, n_1, n_0)$ folds for cross-fitting in Algorithm~\ref{alg:xpp-km}, where $n_1$ and $n_0$ are the numbers of events and censorings in the labeled data.

\paragraph{Predictors.} 
Hyperparameters were set as follows.
The Cox model used a ridge penalty of $10$ (except for the image-based datasets; see Appendix~\ref{app:image-datasets}); the random survival forest used $100$ trees of depth at most $5$; the gradient-boosted survival model used $100$ trees of depth $1$.
DeepSurv and DeepHit used two hidden layers of $32$ units, weight decay parameter $0.01$, the Adam optimizer with learning rate $0.01$, and up to $256$ epochs with early stopping on a $20\%$ validation split.
For DeepHit, time was discretized into up to $10$ equal-width intervals.
SurvPFN and SurvivalPFN were used without fine-tuning.
For SurvPFN, whose released checkpoint was pretrained on tabular datasets with at most $10$ covariates, datasets with more than $10$ covariates were reduced to their first $10$ principal components.

\begin{figure}[!t]
\centering
\includegraphics[width=\textwidth]{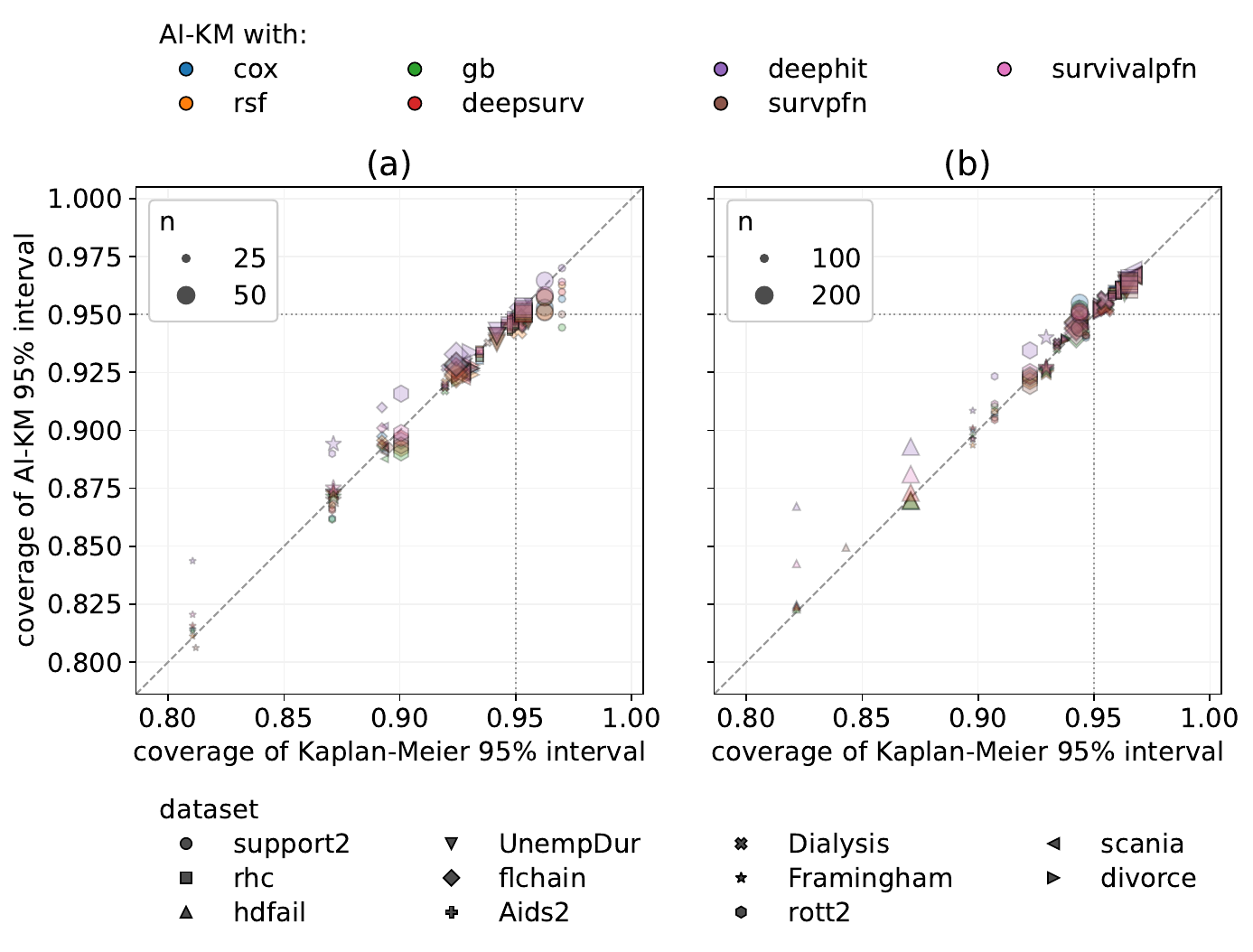}
\caption{
\emph{Empirical coverage of the AI-powered Kaplan-Meier (AI-KM) confidence intervals, averaged over time.}
Empirical coverage of the $95\%$ Kaplan-Meier and AI-KM confidence intervals, averaged over time, for the eleven tabular datasets that contain at least $1000$ events, such that the full-dataset KM estimate is a reliable proxy for the true survival function for computing coverage.
Each marker is one dataset (shape), predictor (color), and number of labeled individuals, $n$ (size), $n \in \{25, 50\}$ in (a) and $n \in \{100, 200\}$ in (b).
For each marker, both coverages are computed on the same trials, and averaged over the same time points as in Figs.~\ref{fig:tabular-coverage-grid1} and \ref{fig:tabular-coverage-grid2}: those at which at least $100$ trials have labeled data extending past that time, and where the full-dataset KM estimate is in $(0, 1)$.
Dotted lines are the nominal $95\%$, and the diagonal dashed line marks equal coverage.
}
\label{fig:tabular-coverage-all-datasets}
\end{figure}

\begin{figure}[!p]
\centering
\includegraphics[width=\textwidth]{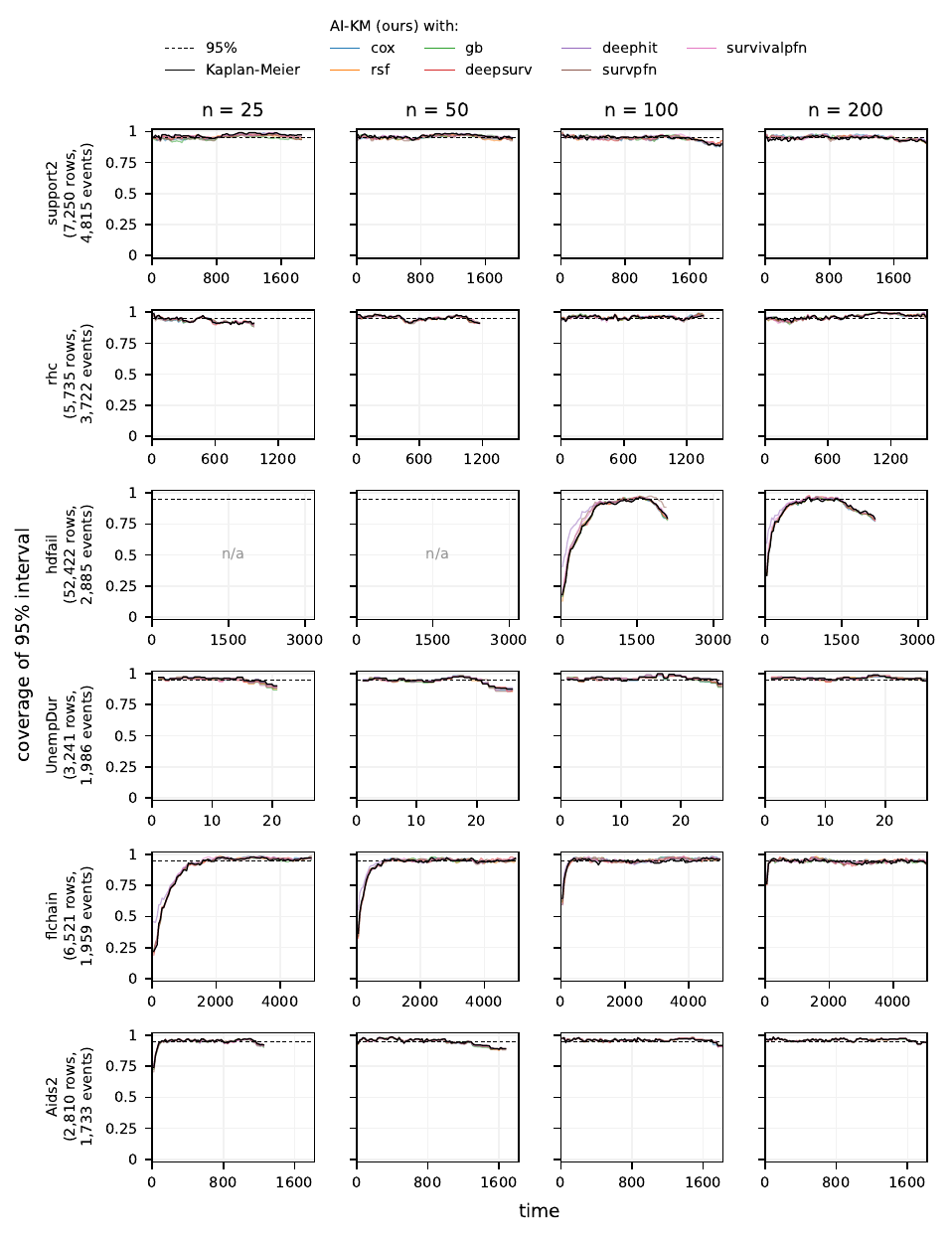}
\caption{
\scriptsize
\emph{Empirical coverage of the AI-powered Kaplan-Meier (AI-KM) confidence intervals over time.}
Empirical coverage of the $95\%$ Kaplan-Meier (black) and AI-KM (colors, one per predictor) confidence intervals over time, for the eleven tabular datasets with at least $1000$ events (rows; continued in Fig.~\ref{fig:tabular-coverage-grid2}) and $n \in \{25, 50, 100, 200\}$ labeled individuals (columns).
At each time, coverage is averaged over the trials whose labeled data extends past that time, and is shown for time points at which at least $100$ trials do so and where the full-data KM estimate (which serves as a proxy for the true survival function in computing coverage) is in $(0, 1)$. 
Dashed line is the nominal $95\%$.
}
\label{fig:tabular-coverage-grid1}
\end{figure}

\begin{figure}[!p]
\centering
\includegraphics[width=\textwidth]{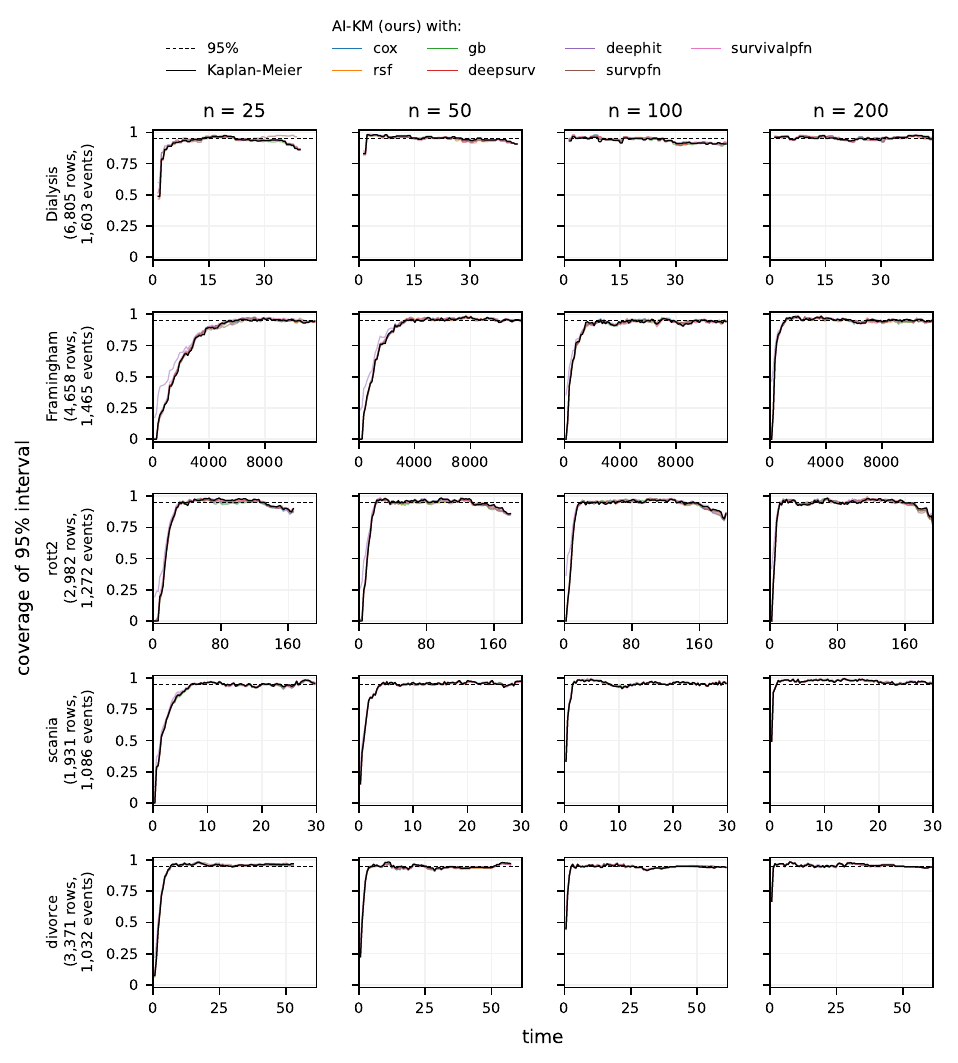}
\caption{
\emph{Empirical coverage of the AI-powered Kaplan-Meier (AI-KM) confidence intervals over time (continued from Fig.~\ref{fig:tabular-coverage-grid1}).}
}
\label{fig:tabular-coverage-grid2}
\end{figure}

\paragraph{Time horizons and time grid.} For each dataset, the time horizon $\tau$ was defined to be the time at which $20$ rows of the full dataset remain at risk, with the intention of exposing the tail of the event-time distribution while maintaining enough at-risk that the full-dataset Kaplan-Meier estimate remains a reasonable proxy for the true survival function.
For plotting and evaluating coverage (Figs.~\ref{fig:tabular-coverage-all-datasets}, \ref{fig:tabular-coverage-grid1}, \ref{fig:tabular-coverage-grid2}), survival functions were estimated at $100$ equally spaced times spanning $[0, \tau]$.
For experiments involving estimating the restricted mean survival time (RMST; Fig.~\ref{fig:tabscalar-rmst}), the time horizon $\taurmst$ that defines the estimand for each dataset was set to be the time at which half of the full dataset remains at risk.

\subsection{Tabular datasets}
\label{app:tabular-datasets}

We used the thirty-four tabular event-time datasets in SurvSet \citep{Drysdale2022-na}, summarized in Table~\ref{tab:datasets}, that satisfy three criteria: 1) no time-varying covariates, 2) one row per individual, and 3) at least $400$ rows after the processing described below, so that the largest labeled sample size, $n = 200$, is at most half of the dataset.
Of the seventy-seven datasets in SurvSet, this excluded eight with time-varying covariates, two with several rows per individual, and thirty-two with fewer than $400$ rows; we also excluded \texttt{acath}, whose outcome is not time until an event.

Each dataset was processed as follows.
We dropped rows with a non-positive observed time, $Y \le 0$; covariates that are a deterministic function of another single covariate (e.g., a categorized version of a continuous covariate); covariates missing in more than $20\%$ of rows; and covariates that reveal the outcome in a way that suggests they were based on, and therefore collected after, the outcome itself.
Specifically, we removed any levels of categorical covariates that only contain event rows or only contain censored rows, and where this number of rows would have probability below $10^{-6}$ if the categorical level were independent of the event indicator; and continuous covariates that exactly match the event time, $T$, at a rate that would have probability below $10^{-6}$ if they were independent.
This removed one covariate each from \texttt{support2} and \texttt{grace}.
We then dropped rows with any missing covariate.
For datasets with multiple events (e.g., relapse or death in \texttt{follic}) we consider the first of them as the event.
For the three gene-expression datasets (\texttt{chop}, \texttt{dataOvarian1}, and \texttt{phpl04K8a}), we replaced the gene-expression values with their leading principal components, keeping the components whose eigenvalues exceed the Marchenko--Pastur upper bound expected under pure noise \citep{Marcenko1967-oa, Laloux1999-df}.

\subsection{Image-based datasets}
\label{app:image-datasets}

\paragraph{TCGA.}
We used the TCGA-BRCA, TCGA-KIRC, and TCGA-LUAD collections from the Genomic Data Commons (GDC, data release 46.0) \citep{tcga2013}.
From each collection, we took every open-access H\&E diagnostic whole-slide image of a primary tumor, which yielded cohorts of $1{,}052$, $513$, and $459$ patients with at least one slide each, respectively.
Each slide was divided into $224 \times 224$-pixel tiles at $0.5\,\mu$m per pixel, keeping the tiles that were at least $50\%$ tissue.
Each tile was embedded with H-optimus-1 \citep{Scalbert2026-fq}, and the tile embeddings of each slide were averaged into a single $1{,}536$-dimensional vector.
Most patients ($94\%$ for TCGA-BRCA, $99\%$ for TCGA-KIRC, $96\%$ for TCGA-LUAD) had one slide; for patients with several, we averaged the slide vectors.
We fit principal components analysis on the per-patient vectors of all patients in each dataset and kept the first four components.
The tabular covariates are age at diagnosis, sex (omitted for TCGA-BRCA, where nearly all patients are female), and AJCC pathologic stage from $0$ to $4$.
The event is death, with event indicator $1$ if the GDC vital status is ``Dead'', in which case the observed time is the number of days from diagnosis to death; otherwise the observed time is the last recorded follow-up, in days.
As for the tabular datasets, we dropped patients with no follow-up ($Y \le 0$) and patients missing any covariate (mostly an unassessable stage), which yielded the cohort sizes in Table~\ref{tab:image-datasets}.
For the Cox model, we used ridge penalties of $10$ on the four embedding components and $0.1$ on the tabular covariates, so that the few strong clinical covariates are penalized less.

\paragraph{MIMIC-CXR.}
We used MIMIC-CXR-JPG (version 2.1.0) \citep{johnson2019mimiccxr, johnson2024physionet, pollard_physionet_2026}, linked to MIMIC-IV (version 3.1) \citep{Johnson2023-gh, johnson2024physionet-mimiciv-3.1, pollard_physionet_2026} for outcomes and demographics.
For each of $48{,}626$ patients, we considered as the index study their earliest radiography study containing a frontal image.
Each frontal image of the index study was embedded with RAD-DINO \citep{Perez-Garcia2025-ln} to produce a $768$-dimensional embedding, and if there were multiple frontal images, their embeddings were averaged.
Principal component analysis was fit on all $48{,}626$ patients' embeddings, and the first four components were kept.
The tabular covariates were age at the index study, whether the frontal view was anteroposterior, and whether the study was a portable acquisition.
The event is death, based on the date of death recorded in MIMIC-IV, and times are measured in days from the index study.
For patients with a recorded date of death, the event indicator is $1$ and the observed time is the time of death, including when the death occurred after their last hospital discharge (about two-thirds of the deaths).
For patients without a recorded date of death, the event indicator is $0$ and the observed time is their last hospital discharge on or after the index study.
After dropping patients with no follow-up ($Y \le 0$), $47{,}136$ patients remained.
To streamline computation, we used a fixed random subset of $5{,}000$ of them, drawn once before the experiment.

\subsection{Efficiency and predictor-quality metrics}
\label{app:metrics}

\begin{figure}[!t]
\centering
\includegraphics[width=\textwidth]{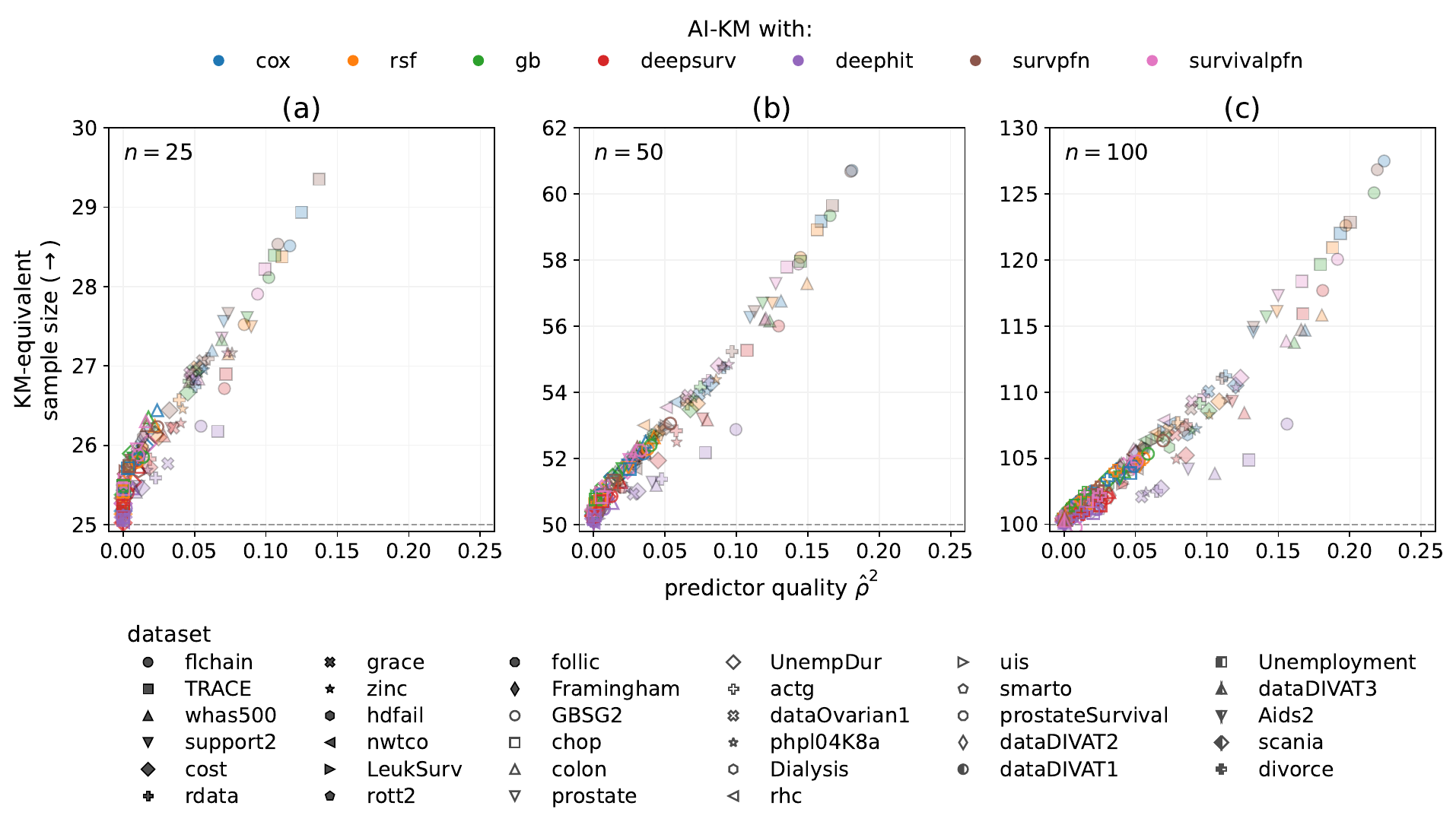}
\caption{
\emph{AI-powered Kaplan-Meier (AI-KM) efficiency gains for estimating the whole survival curve track predictor quality across thirty-four tabular datasets and seven predictors.}
As in Fig.~\ref{fig:tabular}(g-i), for $n = 25$, $n = 50$, and $n = 100$ labeled individuals, the KM-equivalent sample size for estimating the whole survival function (y-axis; $> n$ favors AI-KM) versus predictor quality, $\hat\rho^2$ (x-axis; see Appendix~\ref{app:metrics} for details), for all thirty-four tabular datasets (markers) and all seven predictors (colors).
}
\label{fig:tabcurve-row3-all}
\end{figure}

\paragraph{Kaplan-Meier-equivalent sample size.}
The quantity plotted on the y-axes of Fig.~\ref{fig:tabular}(g-i) and Fig.~\ref{fig:tabcurve-row3-all} is $n$ times the time-integrated asymptotic relative efficiency of the AI-KM estimator with respect to the KM estimator,
\begin{align*}
    \displaystyle n \frac{\int_0^{\tau} \bar{\sigma}_\text{KM}^2 (t)\,dt}{\int_0^{\tau} \bar{\sigma}_{\text{XPP}, \hat{\lambda}}^2 (t)\,dt},
\end{align*}
where $\bar{\sigma}_\text{KM}^2(t)$ and $\bar{\sigma}_{\text{XPP}, \hat{\lambda}}^2(t)$ denote the averages of the Greenwood and AI-KM variance estimates, $\hat{\sigma}_\text{KM}^2(t)$ and $\hat{\sigma}_{\text{XPP}, \hat{\lambda}}^2(t)$.
Following Eq.~\eqref{eq:are-rho}, this quantity is roughly $n / (1 - \rho^2/(1 + p))$, increasing in the metric for predictor quality, $\rho^2$.
Since $p \approx n/N$ is small in our experiments, the shape of this relationship, after dividing by $n$, is very similar for all considered values of $n$.

In Figs.~\ref{fig:tabscalar-rmst} and \ref{fig:tcga-mimic-main}(a), the quantity plotted is the analogous $n$-scaled relative efficiency for the RMST, where the numerator integrand is the average of KM-based variance estimates, $\hat{\sigma}^2_{\mathrm{mean}, \mathrm{KM}}$, and the denominator integrand is the average of AI-powered variance estimates, $\hat{\sigma}^2_{\mathrm{mean},\hat\lambda}$ (Appendix~\ref{app:rmst}).

\paragraph{Estimating predictor quality.}
The x-axis of Fig.~\ref{fig:tabular}(g-i) and Fig.~\ref{fig:tabcurve-row3-all} is an estimate, $\hat\rho^2$, of $\rho^2$, computed as follows.
For a given dataset, predictor, and $n$, let $\bar A(t)$, $\bar B(t)$, and $\bar C(t)$ denote the averages over the $R = 200$ trials of $\hatVar_n(\hat\phi_i(t))$, $\hatCov_n(\hat\phi_i(t), \hat S^{(j(i))}_{X_i}(t))$, and $\hatVar_N(\hat S^{\mathrm{avg}}_{X'_i}(t))$, respectively.
As in the estimate $\hat\lambda$ in Eq.~\eqref{eq:lambda-hat-xpp}, the covariance uses the out-of-fold predictions for the labeled individuals, and the variance of the predictions uses the fold-averaged predictions for the covariate-only individuals. 
Then
\begin{align*}
    \hat\rho^2 = \frac{\left(\int_0^{\tau} \bar B(t)\,dt \right)^2}{\int_0^{\tau} \bar A(t)\,dt\, \int_0^{\tau} \bar C(t)\,dt},
\end{align*}
which we set to $0$ when $\int_0^{\tau} \bar B(t)\,dt < 0$.

\begin{table*}[p!]
\centering
\caption{The thirty-four tabular event-time datasets, ordered by number of events.
$N_0$ is the number of rows after the processing described in the text; \textit{Events} is the number of rows where the observed time was the event time, $Y = T$, with their percentage of $N_0$ in parentheses; and \textit{Features} is the number of feature columns after the processing described in Appendix~\ref{app:tabular-datasets}.}
\label{tab:datasets}
\fontsize{6.5}{7.5}\selectfont
\begin{tabular}{@{}lrrrp{0.52\textwidth}@{}}
\toprule
Dataset & $N_0$ & Events (\%) & Features & Summary of event and features \\
\midrule
support2 & 7{,}250 & 4{,}815 (66.4) & 31 & Death of seriously ill hospitalized adults; demographics, comorbidities, day-3 physiology, do-not-resuscitate order, model-based prognostic scores \\
rhc & 5{,}735 & 3{,}722 (64.9) & 63 & Death of critically ill adults in intensive care; right-heart catheterization, admission diagnosis categories, comorbidities, admission physiology and laboratory values \\
hdfail & 52{,}422 & 2{,}885 (5.5) & 9 & Failure of data center hard drives (Backblaze); temperature, drive model, binary self-monitoring error indicators \\
UnempDur & 3{,}241 & 1{,}986 (61.3) & 6 & Re-employment after job loss (US); age, unemployment-insurance (UI) claim, replacement and disregard rates of UI, wages and tenure in lost job \\
flchain & 6{,}521 & 1{,}959 (30.0) & 8 & Death in a sample of Olmsted County, Minnesota, residents; age, sex, serum free light chains levels, creatinine level, MGUS diagnosis \\
Aids2 & 2{,}810 & 1{,}733 (61.7) & 6 & Death after AIDS diagnosis (Australia); state, sex, transmission category, age \\
Dialysis & 6{,}805 & 1{,}603 (23.6) & 5 & Death of hemodialysis patients (Rio de Janeiro State, Brazil); age, primary renal disease, calendar month dialysis began \\
Framingham & 4{,}658 & 1{,}465 (31.5) & 17 & Coronary heart disease (Framingham Heart Study); systolic and diastolic blood pressure, serum cholesterol, age, BMI, sex, month of baseline exam \\
rott2 & 2{,}982 & 1{,}272 (42.7) & 11 & Death after surgery for primary breast cancer (Rotterdam tumor bank); age, menopausal status, tumor size and grade, positive nodes, hormone receptors, adjuvant therapies, year of surgery \\
scania & 1{,}931 & 1{,}086 (56.2) & 8 & Death after age 50 in 19th-century Scania, Sweden; birth date, sex, parish, socio-economic status, immigrant status \\
divorce & 3{,}371 & 1{,}032 (30.6) & 4 & Divorce in US marriages; husband's education and race, ethnically mixed marriage \\
dataDIVAT1 & 5{,}943 & 976 (16.4) & 4 & Return to dialysis or death after kidney transplantation (DIVAT cohort, France); recipient age and sex, transplant year, delayed graft function \\
TRACE & 1{,}878 & 958 (51.0) & 6 & Death from myocardial infarction (TRACE registry, Denmark, other deaths considered censored); age, sex, wall-motion index, heart failure, diabetes, ventricular fibrillation \\
LeukSurv & 1{,}043 & 879 (84.3) & 14 & Death from acute myeloid leukemia (north-west England); age, sex, white-cell count, Townsend deprivation index, district, residential coordinates \\
prostateSurvival & 14{,}065 & 799 (5.7) & 6 & Death from prostate cancer (SEER program, other deaths considered censored); tumor grade, stage, age group \\
dataDIVAT2 & 1{,}837 & 582 (31.7) & 4 & Return to dialysis or death with a functioning graft after kidney transplantation (DIVAT cohort, France); recipient age, high HLA incompatibility, re-transplantation, expanded-criteria donor \\
nwtco & 4{,}028 & 571 (14.2) & 6 & Relapse of Wilms' tumor (National Wilms Tumor Study 3 and 4); age, stage, local and central histology, study, subcohort membership \\
rdata & 1{,}040 & 547 (52.6) & 3 & Death after cancer diagnosis (example data from \texttt{R}'s \texttt{relsurv}); age, sex, date of diagnosis \\
dataOvarian1 & 910 & 544 (59.8) & 17 & Recurrence of ovarian cancer; study, residual tumor size, 158 gene-expression values (as 13 principal components) \\
uis & 575 & 464 (80.7) & 11 & Return to drug use after residential treatment (UMass AIDS Research Unit IMPACT study); treatment length, site, age, depression score, drug-use and intravenous-use history, prior treatments, race \\
colon & 888 & 430 (48.4) & 11 & Death in an adjuvant-chemotherapy trial for stage B/C colon cancer; treatment arm, age, sex, positive nodes, differentiation, obstruction, perforation, adherence to nearby organs \\
cost & 518 & 404 (78.0) & 13 & Death after stroke (Copenhagen Stroke Study); age, sex, stroke severity score, cholesterol, stroke subtype, cardiovascular history, diabetes, smoking, alcohol \\
follic & 541 & 348 (64.3) & 4 & Relapse or death in early-stage follicular lymphoma; age, hemoglobin, clinical stage, chemotherapy \\
prostate & 467 & 328 (70.2) & 21 & Death in a trial of estrogen therapy for stage 3--4 prostate cancer; treatment dose, stage, performance status, cardiovascular history, ECG, bone metastases, age, weight, blood pressure, hemoglobin, tumor size and grade, acid phosphatase, entry date \\
grace & 1{,}000 & 324 (32.4) & 4 & Death within six months of an acute coronary syndrome (GRACE study); age, systolic blood pressure, revascularization, ST-segment change \\
GBSG2 & 686 & 299 (43.6) & 9 & Recurrence or death in node-positive breast cancer (German Breast Cancer Study Group 2 trial); hormone therapy, age, menopausal status, tumor size and grade, positive nodes, hormone receptors \\
smarto & 2{,}888 & 277 (9.6) & 25 & Cardiovascular event in patients with vascular disease or risk factors (SMART study); demographics, smoking, alcohol, BMI, lipids, diabetes, prior atherosclerosis by site, homocysteine, creatinine clearance, albuminuria, intima-media thickness, carotid stenosis \\
Unemployment & 450 & 254 (56.4) & 7 & End of the first unemployment spell (US, 1993); race, sex, reason for unemployment, job-search indicator, use of a public employment agency \\
dataDIVAT3 & 4{,}267 & 241 (5.6) & 6 & Death after kidney transplantation (DIVAT); recipient age and sex, diabetes, pre-transplant immunization, transplant year, donor age \\
phpl04K8a & 442 & 236 (53.4) & 7 & Death after resection of lung adenocarcinoma (Shedden et al.\ multi-site study); age, sex, 19 microarray probes of a prognostic gene panel (as 5 principal components) \\
whas500 & 461 & 176 (38.2) & 17 & Death after acute myocardial infarction among patients discharged alive (Worcester Heart Attack Study); age, sex, vital signs, BMI, comorbidities, infarction type and order, length of stay, cohort year, admission week \\
chop & 412 & 163 (39.6) & 17 & Death in diffuse large B-cell lymphoma treated with CHOP or R-CHOP; 3{,}833 gene-expression values (as 17 principal components) \\
actg & 1{,}151 & 96 (8.3) & 14 & AIDS-defining event or death in HIV infection (ACTG 320 trial); treatment arm, CD4 stratum and count, Karnofsky score, prior zidovudine, age, sex, race, intravenous drug use, hemophilia \\
zinc & 431 & 81 (18.8) & 8 & Esophageal cancer in a Linxian, China cohort; age, sex, smoking, drinking, baseline histology, selection for zinc measurement \\
\bottomrule
\end{tabular}
\end{table*}

\begin{table*}[!t]
\centering
\footnotesize
\begin{tabular}{@{}lrrrp{0.52\textwidth}@{}}
\toprule
Dataset & $N_0$ & Events (\%) & Features & Summary of event and features \\
\midrule
TCGA-BRCA & 1{,}011 & 135 (13.4) & 6 & Death in breast invasive carcinoma; H\&E diagnostic whole-slide image (4 principal components), age at diagnosis, AJCC pathologic stage \\
TCGA-KIRC & 506 & 168 (33.2) & 7 & Death in kidney renal clear cell carcinoma; H\&E diagnostic whole-slide image (4 principal components), age at diagnosis, sex, AJCC pathologic stage \\
TCGA-LUAD & 438 & 157 (35.8) & 7 & Death in lung adenocarcinoma; H\&E diagnostic whole-slide image (4 principal components), age at diagnosis, sex, AJCC pathologic stage \\
MIMIC-CXR & 5{,}000 & 1{,}336 (26.7) & 7 & Death after the first frontal chest radiograph; chest radiograph (4 principal components), age, anteroposterior view, portable acquisition \\
\bottomrule
\end{tabular}
\caption{Image-based event-time datasets.
Columns as in Table~\ref{tab:datasets}.
For each dataset, the features are the first four principal components of vision foundation model embeddings---from H-optimus-1 \citep{Scalbert2026-fq} for histopathology datasets from The Cancer Genome Atlas (TCGA), and from RAD-DINO \citep{Perez-Garcia2025-ln} for MIMIC-CXR chest radiographs---in addition to the listed tabular covariates.
MIMIC-CXR is a fixed random subset of 5{,}000 of the 47{,}136 total patients.
All event times are in days.}
\label{tab:image-datasets}
\end{table*}

\begin{figure}[!t]
\centering
\includegraphics[width=\textwidth]{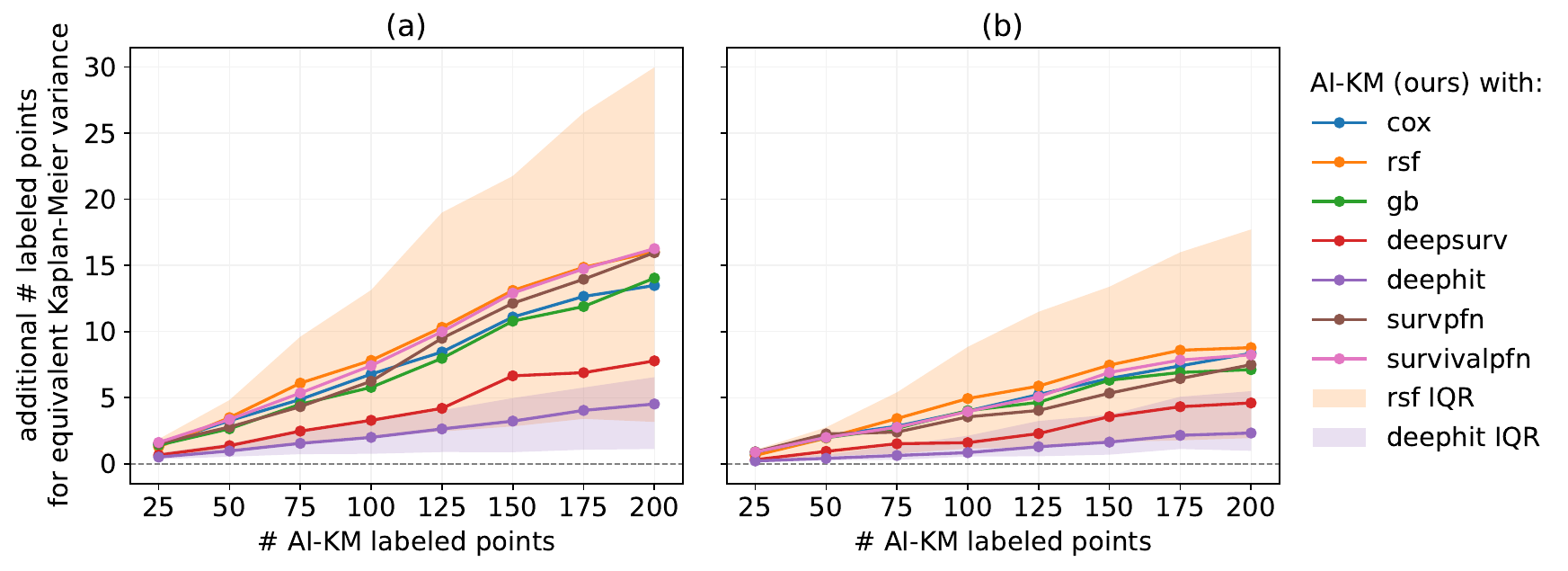}
\caption{
\emph{Efficiency gains of the AI-powered estimators of restricted mean survival time (RMST) and median survival time, by predictor.}
Additional number of labeled individuals the Kaplan-Meier (KM)-based estimator would need to match the variance of the AI-powered estimator (see Appendix~\ref{app:metrics} for details), for
(a) the RMST, comparing the AI-powered RMST estimator (Alg.~\ref{alg:xpp-RMST}) with its KM-based counterpart, and (b) the survival function at the median survival time, comparing the AI-powered Kaplan-Meier (AI-KM) estimator (Alg.~\ref{alg:xpp-km}) with the KM estimator.
Specifically, lines are medians over tabular datasets, and shaded regions are interquartile ranges over tabular datasets for random survival forests (orange) and DeepHit (purple), the predictors with the largest and smallest medians for the most values of $n$, respectively.
Since all the predictors' interquartile ranges overlap considerably, for clarity of visualization, only these two most extreme interquartile ranges are shown.
}
\label{fig:predictors}
\end{figure}

\begin{figure}[t!]
\centering
\includegraphics[width=\textwidth]{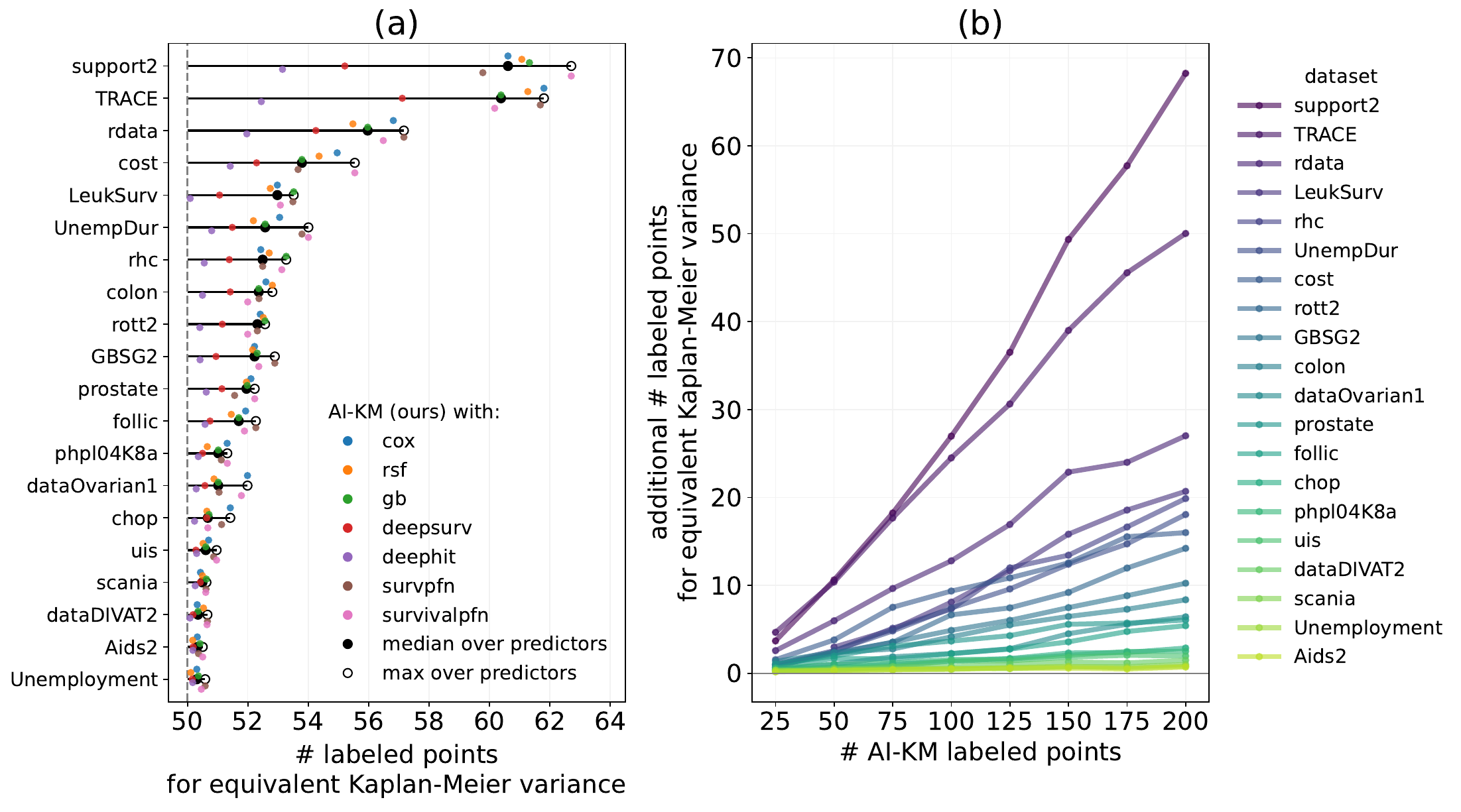}
\caption{
\emph{The AI-powered Kaplan-Meier (AI-KM) estimator increases effective sample size at the median survival time across real tabular datasets.}
(a) Number of labeled individuals the Kaplan-Meier (KM) estimator would need to match the variance of the AI-KM estimator with $n = 50$ labeled individuals (vertical dashed gray line), specifically at the median survival time, for each dataset (rows) and predictor (colors).
Rows are ordered by the median over predictors.
(b) Additional number of labeled individuals the KM estimator would need for the same variance, against the number of labeled individuals, $n$, used by the AI-KM estimator, for the median over predictors in each dataset.
Variances are as estimated in Alg.~\ref{alg:xpp-km}, averaged over $200$ trials, specifically at the time at which the KM estimate on the full dataset first reaches $0.5$; the $20$ datasets where this occurs are shown. 
}
\label{fig:tabscalar-median}
\end{figure}

\section{Extensions}
\label{app:extensions}

Here we sketch out two natural extensions to our proposed methods.

\subsection{Randomized two-arm trials}
\label{app:two-arm}

Clinical trials often compare the survival functions of a treatment arm, $a = 1$, and a control arm, $a = 0$.
Because randomization gives both arms the same covariate distribution, a single covariate-only dataset drawn from this distribution can serve both arms; again, no outcomes are needed for it.
The only new element is accounting for the dependence between the two arm-specific survival function estimates, which arises from sharing the covariate-only data.

Let $n_a$ be the number of labeled individuals in arm $a$, $\hat S^{\mathrm{KM}}_a(t)$ the Kaplan-Meier (KM) estimator for arm $a$, and $\hat S_{a,x}(t)$ a fixed predictor for arm $a$, which need not be correctly specified.
The $\lambda$-weighted prediction-powered Kaplan-Meier (PP-KM) estimator in Eq.~\eqref{eq:ppkm-tuned} for each arm is
\begin{equation}\label{eq:two-arm-estimator}
\hat S_a^{\mathrm{PP},\lambda}(t)=\hat S_a^{\mathrm{KM}}(t)+\lambda\left\{\frac1N\sum_{j=1}^N\hat S_{a,X'_j}(t)-\frac1{n_a}\sum_{i:A_i=a}\hat S_{a,X_i}(t)\right\},\qquad a\in\{0,1\}.
\end{equation}
and can be used in plug-in fashion to estimate various targets contrasting the two arms.
For example, take the survival difference, $D(t) = S_1(t) - S_0(t)$ as a simple estimand for illustration, and the plug-in estimator $\hat D^\lambda(t) = \hat S_1^{\mathrm{PP},\lambda}(t) - \hat S_0^{\mathrm{PP},\lambda}(t)$.
Each arm's correction term has mean zero by randomization, and uniform consistency follows by applying Theorem~\ref{thm:pp-unifc} on each arm.

The new element to address is that the two arm-specific estimators share the covariate-only data and are therefore dependent.
Applying the asymptotically linear representation in Eq.~\eqref{eq:asymp-linear} to each arm, $\sqrt n(\hat D^\lambda(t) - D(t))$ is asymptotically normal, as $n_0, n_1, N \to \infty$ with $n_a/n$ converging to positive limits, with variance
\begin{equation}\label{eq:two-arm-variance}
\sigma^2_{D,\lambda}(t) = \lambda^2\frac{n}{N}\Var\left(\hat S_{1,X}(t)-\hat S_{0,X}(t)\right) + \sum_{a=0}^1\frac{n}{n_a}\Var\left(\phi_a(t)-\lambda\hat S_{a,X}(t)\right),
\end{equation}
where $\phi_a(t)$ is the KM influence function within arm $a$.
The first variance equals $\Var(\hat S_{1,X}(t)) + \Var(\hat S_{0,X}(t)) - 2 \, \Cov(\hat S_{1,X}(t), \hat S_{0,X}(t))$, which we can estimate consistently and correspondingly construct pointwise Wald intervals by replacing each variance with its empirical counterpart.
Following Section~\ref{sect:power-tuning-pp-km}, minimizing $\int_0^\tau \sigma^2_{D,\lambda}(t)\,dt$ gives the weight
\begin{equation}\label{eq:two-arm-optimal-weight}
\lambda^\star=\frac{\int_0^\tau\sum_{a=0}^1\frac{n}{n_a}\Cov\left(\phi_a(t),\hat S_{a,X}(t)\right)dt}{\int_0^\tau\left[\frac{n}{N}\Var\left(\hat S_{1,X}(t)-\hat S_{0,X}(t)\right)+\sum_{a=0}^1\frac{n}{n_a}\Var\left(\hat S_{a,X}(t)\right)\right]dt},
\end{equation}
and since $\lambda = 0$ recovers the difference of the two KM estimators, the power-tuned estimator is at least as efficient in time-integrated asymptotic variance.
With cross-fitting, the predictor is trained within each arm across $K$ folds of that arm, with fold-averaged predictions for the covariate-only individuals and out-of-fold predictions for that arm's labeled individuals.
The joint asymptotically linear representation of the two arms should also yield estimators of other contrasts involving smooth functions of the survival functions, by the delta method, such as the survival ratio and the log cumulative hazard ratio (which equals the log hazard ratio under proportional hazards), and, by integrating over $[0, \taurmst]$, the difference in restricted mean survival times.

\subsection{Covariate-dependent censoring}
\label{app:conditional-censoring}

When the event and censoring times both depend on the covariates but are conditionally independent, $T \indep C \mid X$, neither the KM nor the AI-KM estimator is consistent in general.
Let $G_x(t) = P(C > t \mid X = x)$, and suppose conditional positivity holds, $\inf_{u \in [0, \tau]} G_X(u^-) \ge g_0 > 0$ almost surely.
The inverse-probability-of-censoring identity $\E[\Delta\,\mathbf{1}[Y \le t]/G_X(Y^-) \mid T, X] = \mathbf{1}[T \le t]$ \citep{robins1992recovery, Rotnitzky1995-ar} suggests replacing the KM estimator with the cross-fitted conditional inverse-probability-of-censoring-weighted estimator
\[
\hat S^{\mathrm{IPCW}}(t) = 1 - \frac{1}{n}\sum_{i=1}^n \frac{\Delta_i\,\mathbf{1}[Y_i \le t]}{\hat G^{(j(i))}_{X_i}(Y_i^-)},
\]
where $\hat G^{(j)}$ is a predictor of the conditional censoring survival function trained without fold $j$, and adding the same prediction correction as in the $\lambda$-weighted cross-prediction-powered KM estimator in Eq.~\eqref{eq:xppkm-tuned}.
The correction still has mean zero for any event-time predictor, but, unlike the event-time predictor, the censoring predictor must be well-specified: $\hat S^{\mathrm{IPCW}}(t)$ is consistent if each $\hat G^{(j)}$ is uniformly consistent for $G_X$ on $[0, \tau]$.
Moreover, estimation error for $G_X$ affects the first-order behavior of the estimator, so the influence function and variance estimator of the main text do not apply as is.
Deriving them, possibly with an augmented, orthogonal construction that is robust to misspecified censoring predictors, is left to future work.

\section{Proofs}
\label{sec:proofs}

\subsection{Proof of Theorem~\ref{thm:pp-unifc} (uniform consistency of the PP-KM estimator)}
\label{app:proof-pp-unifc}

\emph{Idea.} The KM estimator is uniformly consistent. The two sample means of predictions also converge uniformly to the same limit, because monotone, bounded curves form a Glivenko–Cantelli class, so the correction vanishes uniformly.

\begin{proof}
The prediction-powered Kaplan-Meier (PP-KM) estimator, $\Spp(t)$, is constructed from three quantities: (i) the Kaplan-Meier estimator, $\Skm(t)$, (ii) the sample mean of predicted conditional survival curves for the $N$ covariate-only individuals, and (iii) the sample mean of predicted conditional survival curves for the $n$ labeled individuals:
    \[
    \Spp(t)=\underbrace{\Skm(t)}_{\mathrm{(i)}} + \underbrace{\frac{1}{N} \sum_{i = 1}^N \hat{S}_{X'_i}(t)}_{\mathrm{(ii)}} - \underbrace{\frac{1}{n}\sum_{i = 1}^n \hat{S}_{X_i}(t)}_{\mathrm{(iii)}}.
    \]
    Under Assumptions~\ref{ass:indep_cens}--\ref{ass:risk_set_positivity}, quantity (i), the Kaplan-Meier estimator, is uniformly consistent for $S(t)$ over $[0, \tau]$ \citep{Kalbfleisch2002-ss}:
    \[
    \sup_{t\in[0,\tau]}|\Skm(t)-S(t)|\overset{p}{\rightarrow} 0.
    \]
    All that is needed is convergence of the difference between (ii) and (iii) to $0$, as follows.
    Consider the class of functions $\mathcal{F} = \{ g_t(\cdot): t \in [0, \tau]\}$ where $g_t(x) = \hat{S}_x(t)$.
    By Assumption~\ref{ass:S_nonincr}, for any fixed $x \in \mathcal{X}$, the mapping $t \mapsto g_t(x)$ is non-increasing in $t$ and bounded in $[0, 1]$.
    Consequently, $\mathcal{F}$ is a uniformly bounded, totally ordered class of functions, and therefore a universal Glivenko–Cantelli class \citep{vandervaart1996weak}.
    The Glivenko–Cantelli theorem gives: 
    \[
    \sup_{t \in [0,\tau]} \left| \frac{1}{N} \sum_{i=1}^N \hat{S}_{X'_i}(t)
    - \mathbb E_X\left[\hat{S}_X(t)\right] \right| \xrightarrow{p} 0, \qquad \sup_{t \in [0,\tau]} \left| \frac{1}{n} \sum_{i=1}^n \hat{S}_{X_i}(t) - \mathbb E_X\left[\hat{S}_X(t)\right] \right| \xrightarrow{p} 0.
    \]
    Combining (ii) and (iii) using the triangle inequality then gives
    \begin{align*}
        \sup_{t \in [0,\tau]} |\mathrm{(ii)} - \mathrm{(iii)}| & = \sup_{t \in [0,\tau]}
        \left| \left( \frac{1}{N} \sum_{i=1}^N \hat{S}_{X'_i}(t) - E_X\left[\hat{S}_X(t)\right]\right) - \left(\frac{1}{n} \sum_{i=1}^n \hat{S}_{X_i}(t) - E_X\left[\hat{S}_X(t)\right] \right) \right| \\
       & \leq  \underbrace{\sup_{t \in [0,\tau]} \left| \frac{1}{N} \sum_{i=1}^N \hat{S}_{X'_i}(t) - E_X\left[\hat{S}_X(t)\right] \right|}_{\xrightarrow{p} 0} + \underbrace{\sup_{t \in [0,\tau]}\left| \frac{1}{n} \sum_{i=1}^n \hat{S}_{X_i}(t) - E_X\left[\hat{S}_X(t)\right] \right|}_{\xrightarrow{p} 0} \xrightarrow{p} 0.
    \end{align*}
    Finally, combining with (i), again by the triangle inequality, gives
    \[
    \sup_{t \in [0,\tau]} \left|\Spp(t) - S(t)\right|\le\underbrace{\sup_{t \in [0,\tau]} \left|\Skm(t) - S(t)\right|}_{\xrightarrow{p} 0}+\underbrace{\sup_{t \in [0,\tau]} |\mathrm{(ii)} - \mathrm{(iii)}|}_{\xrightarrow{p} 0}\xrightarrow{p} 0.
    \]
\end{proof}

\subsection{Proof of Theorem~\ref{thm:pp-clt} (pointwise asymptotic normality of the PP-KM estimator)}
\label{app:proof-pp-clt}

\emph{Idea.}
Replacing the Kaplan-Meier (KM) estimator by its influence-function expansion turns the prediction-powered Kaplan-Meier (PP-KM) estimator into two independent sample means, over the labeled and over the covariate-only individuals, each asymptotically normal by the central limit theorem.

\begin{proof}
Starting from the PP-KM estimator in Eq.~\eqref{eq:simple-ppKM}, we subtract $S(t)$, and add and subtract the expected predicted conditional survival function, $\mathbb{E}[\hat{S}_X(t)]$, to get
\begin{align*}
\Spp(t) - S(t) & = \Skm(t)-S(t)  + \frac{1}{N}\sum_{i=1}^N \left(\hat{S}_{X'_i}(t) - \mathbb{E}[\hat{S}_X(t)]\right) + \frac{1}{n}\sum_{i=1}^n \left(-\hat{S}_{X_i}(t) + \mathbb{E}[\hat{S}_X(t)]\right).
\end{align*}
Under Assumptions~\ref{ass:indep_cens}--\ref{ass:risk_set_positivity}, the Kaplan-Meier estimator admits the asymptotically linear representation \citep{gill1983,andersen1993statistical,vandervaart1996weak}
\[
\sqrt{n}\left(\Skm(t)-S(t)\right)
=\frac1{\sqrt n}\sum_{i=1}^n \phi_i(t)+o_p(1),
\]
where the influence functions, $\phi_i(t)$ in Eq.~\eqref{eq:km-if}, are i.i.d. with mean zero and finite variance, $\Var(\phi(t))=\sigma^2_{\mathrm{KM}}(t)$, and Assumptions~\ref{ass:indep_cens}--\ref{ass:risk_set_positivity} guarantee that the integrand of $\phi_i(t)$ is bounded on $[0,\tau]$.
Substituting this representation for $\Skm(t)-S(t)$, and combining with the sample mean over labeled individuals, we have
\[
\Spp(t) - S(t) = \frac{1}{N}\sum_{i=1}^N \left(\hat{S}_{X'_i}(t)-\mathbb{E}[\hat{S}_X(t)]\right)
+ \frac{1}{n}\sum_{i=1}^n \left(\phi_i(t)-\hat{S}_{X_i}(t) + \mathbb{E}[\hat{S}_X(t)]\right) + o_p(n^{-1/2}).
\]
The predicted conditional survival functions, $\hat{S}_{X'_i}(t)$, are i.i.d. since the covariates, $X'_i$, are i.i.d., and have finite variance, $\sigma^2_{\hat{S}}(t) = \Var(\hat{S}_X(t)) < \infty$, due to being bounded in $[0,1]$ by Assumption~\ref{ass:S_nonincr}.
The central limit theorem then yields
\[
\frac{1}{\sqrt{N}}\sum_{i=1}^N \left(\hat{S}_{X'_i}(t) -\mathbb{E}[\hat{S}_X(t)]\right)\xrightarrow{d}\mathcal{N}\left(0,\sigma_{\hat{S}}^2(t)\right),
\]
and since $n/N\to p$,
\begin{align*}
    \sqrt{\frac{n}{N}}\frac{1}{\sqrt{N}}\sum_{i=1}^N \left(\hat{S}_{X'_i}(t) - \mathbb{E}[\hat{S}_X(t)]\right) \xrightarrow{d} \mathcal{N}\left(0, p \, \sigma_{\hat{S}}^2(t)\right).
\end{align*}
Similarly, the variables $\phi_i(t)-\hat{S}_{X_i}(t) + \mathbb{E}[\hat{S}_X(t)]$ are i.i.d. with mean zero, since the influence function, $\phi_i(t)$, has mean zero.
Finite variance, $\sigma_{\phi - \hat{S}}^2(t)=\Var(\phi(t)-\hat S_X(t)) < \infty$, follows from boundedness of both $\hat{S}_X(t)$ (by Assumption~\ref{ass:S_nonincr}) and of the integrand in $\phi_i(t)$ on $[0,\tau]$ (by Assumptions~\ref{ass:indep_cens}--\ref{ass:risk_set_positivity}).
Then by the central limit theorem,
\[
\frac{1}{\sqrt{n}}\sum_{i=1}^n \left( \phi_i(t) - \hat{S}_{X_i}(t) + \mathbb{E}[\hat{S}_X(t)] \right) \xrightarrow{d}\mathcal{N}\left(0, \sigma_{\phi - \hat{S}}^2(t)\right),
\]
Combining these quantities using Slutsky's theorem gives
\[
\sqrt{n} \left( \Spp(t) - S(t) \right)\xrightarrow{d}
\mathcal{N} \left( 0,\ p \, \sigma_{\hat{S}}^{2}(t) + \sigma_{\phi - \hat{S}}^{2}(t) \right).
\]
\end{proof}

\subsection{Asymptotic properties of the $\lambda$-weighted PP-KM estimator}\label{app:proof-pp-lambda}

\emph{Idea.}
The proof of Theorem~\ref{thm:pp-clt} goes through with the correction scaled by $\lambda$.
Uniform consistency also follows as in the proof of Theorem~\ref{thm:pp-unifc}, since the correction is multiplied by a constant.

Fix $t\in[0,\tau]$ and $\lambda \in \mathbb{R}$.
Applying a similar decomposition as in the proof of Theorem~\ref{thm:pp-clt} to the tuned estimator \eqref{eq:ppkm-tuned} we get
\[
\sqrt{n}\left(\hat S^{\mathrm{PP},\lambda}(t) - S(t)\right)
= \lambda\sqrt{\frac{n}{N}}\,\frac{1}{\sqrt N}\sum_{i=1}^N\left(\hat S_{X'_i}(t) - \mathbb{E}[\hat S_X(t)]\right)
+ \frac{1}{\sqrt n}\sum_{i=1}^n \eta_i(t) + o_p(1),
\]
where
\[
\eta_i(t) = \phi_i(t) - \lambda\left(\hat S_{X_i}(t) - \mathbb{E}[\hat S_X(t)]\right).
\]
The first sum is over the covariate-only cohort and the second over the labeled cohort, so the two are independent. The summands of the first are i.i.d.\ with mean zero and variance $\sigma^2_{\hat S}(t)$, and the $\eta_i(t)$ are i.i.d.\ with mean zero and variance $\Var(\phi(t) - \lambda\hat S_X(t))$, both finite by the boundedness arguments in the proof of Theorem~\ref{thm:pp-clt}.
Since $n/N \to p$, the central limit theorem and Slutsky's theorem give
\[
\sqrt{n}\left(\hat S^{\mathrm{PP},\lambda}(t) - S(t)\right) \xrightarrow{d} \mathcal{N}\left(0, \sigma^2_{\mathrm{PP},\lambda}(t)\right),
\qquad
\sigma^2_{\mathrm{PP},\lambda}(t) = p\,\lambda^2\sigma^2_{\hat S}(t) + \Var\left(\phi(t) - \lambda\hat S_X(t)\right).
\]

\subsection{Derivation of the efficiency condition in Eq.~(\ref{eq:are-condition})}
\label{app:proof-are}

By Eq.~\eqref{eq:km-normal} and Theorem~\ref{thm:pp-clt}, the asymptotic variances of $\sqrt{n}(\Skm(t) - S(t))$ and $\sqrt{n}(\Spp(t) - S(t))$ are $\sigma^2_{\mathrm{KM}}(t)$ and $\sigma^2_{\mathrm{PP}}(t) = p \, \sigma^2_{\hat{S}}(t) + \sigma^2_{\phi - \hat{S}}(t)$, respectively.
Their ratio gives
\[
  \mathrm{ARE}(t)=
  \frac{\sigma^2_{\mathrm{KM}}(t)}
       {p \sigma^2_{\hat{S}}(t) + \sigma^2_{\phi - \hat{S}}(t)}.
\]
Since $\Var(\phi(t)) = \sigma^2_{\mathrm{KM}}(t)$, expanding the variance of the difference gives
\[
  \sigma^2_{\phi - \hat{S}}(t)=
  \sigma_{\mathrm{KM}}^2(t)+
  \sigma_{\hat{S}}^2(t)-
  2\Cov\left(\phi(t),\hat{S}_X(t)
  \right).
\]
Thus $\mathrm{ARE}(t)\ge 1$ is equivalent to
\begin{align*}
\sigma_{\mathrm{KM}}^2(t) &\ge p\,\sigma_{\hat{S}}^2(t) + \sigma_{\mathrm{KM}}^2(t) + \sigma_{\hat{S}}^2(t) - 2\Cov\left(\phi(t),\hat{S}_X(t)\right)\\
0 &\ge (1+p)\,\sigma_{\hat{S}}^2(t) - 2\Cov\left(\phi(t),\hat{S}_X(t)\right),
\end{align*}
which yields Eq.~\eqref{eq:are-condition}.

\subsection{Equivalence of Greenwood's formula and the influence-function variance estimate }
\label{app:greenwood}

Assume that $\Skm(t) > 0$, i.e., $\mathcal{Y}(t_j) > d(t_j)$ for all $t_j \le t$ (otherwise Greenwood’s formula is undefined).
At each distinct observed time $u$, $\Skm$ is multiplied by $1 - d(u)/\mathcal{Y}(u)$ and $\Gkm$ by $1 - c(u)/\mathcal{Z}(u)$, where $c(u)$ is the number of individuals censored at $u$ and $\mathcal{Z}(u) = \mathcal{Y}(u) - d(u)$ is the number at risk of censoring at $u$, following the usual convention that if both events and censorings occur at a tied time, censorings are considered to occur after the events.
The former factor equals one if there is no event, and similarly the latter if there is no censoring, at $u$.
The product of these factors is
\[
\frac{\mathcal{Y}(u) - d(u)}{\mathcal{Y}(u)} \cdot \frac{\mathcal{Y}(u) - d(u) - c(u)}{\mathcal{Y}(u) - d(u)} = \frac{\mathcal{Y}(u) - d(u) - c(u)}{\mathcal{Y}(u)},
\]
the ratio of the number at risk just after $u$, to the number at risk at $u$.
The product therefore telescopes, giving $\Skm(s^-)\Gkm(s^-) = \mathcal{Y}(s)/n$ for every $s$.
Since $\Skm(t_j) = \Skm(t_j^-)(1 - d(t_j)/\mathcal{Y}(t_j))$,
\[
\Skm(t_j)\,\Gkm(t_j^-) = \frac{\mathcal{Y}(t_j) - d(t_j)}{n},
\qquad\text{so}\qquad
\hat\phi_i(t) = -n\,\Skm(t)\sum_{j:\, t_j \le t}\frac{d\hat M_i(t_j)}{\mathcal{Y}(t_j) - d(t_j)}.
\]
For each $j$, $\sum_{i=1}^n d\hat M_i(t_j) = d(t_j) - \mathcal{Y}(t_j) \cdot d(t_j)/\mathcal{Y}(t_j) = 0$.
Hence $\sum_{i=1}^n \hat\phi_i(t) = 0$ and we have $\hatVar_n(\hat\phi_i(t)) = \frac{1}{n}\sum_{i=1}^n \hat\phi_i(t)^2$, which we now calculate, first by showing that the cross-terms from expanding the square of the sum in $\hat\phi_i(t)$ disappear.

Let $j < k$. 
The increment $d\hat M_i(t_k)$ is non-zero only if $Y_i \ge t_k > t_j$, in which case individual $i$ is at risk at $t_j$ and does not experience the event there, so $d\hat M_i(t_j) = -d(t_j)/\mathcal{Y}(t_j)$ (see Eq.~\eqref{eq:phi-hat} for this empirical increment).
Therefore, since $\sum_{i} d\hat M_i(t_k) = 0$,
\[
\sum_{i=1}^n d\hat M_i(t_j)\, d\hat M_i(t_k) = -\frac{d(t_j)}{\mathcal{Y}(t_j)}\sum_{i=1}^n d\hat M_i(t_k) = 0.
\]
For $j = k$, the $d(t_j)$ individuals with an event at $t_j$ contribute squared increments of $(1 - d(t_j)/\mathcal{Y}(t_j))^2$ each, and the remaining $\mathcal{Y}(t_j) - d(t_j)$ individuals at risk contribute squared increments of $(d(t_j)/\mathcal{Y}(t_j))^2$ each, so
\[
\sum_{i=1}^n d\hat M_i(t_j)^2 = d(t_j)\left(1 - \frac{d(t_j)}{\mathcal{Y}(t_j)}\right)^2 + (\mathcal{Y}(t_j) - d(t_j))\frac{d(t_j)^2}{\mathcal{Y}(t_j)^2} = \frac{d(t_j)(\mathcal{Y}(t_j) - d(t_j))}{\mathcal{Y}(t_j)}.
\]
Combining,
\[
\frac{1}{n}\hatVar_n\left(\hat\phi_i(t)\right)
= \Skm(t)^2 \sum_{j:\, t_j \le t} \frac{1}{(\mathcal{Y}(t_j) - d(t_j))^2}\sum_{i=1}^n d\hat M_i(t_j)^2
= \Skm(t)^2 \sum_{j:\, t_j \le t} \frac{d(t_j)}{\mathcal{Y}(t_j)(\mathcal{Y}(t_j) - d(t_j))}.
\]

\paragraph{Variance estimate for restricted mean survival time.}
Integrating $\hat\phi_i(t)$ over $[0,\taurmst]$ gives
\[
\hat\psi_i = -n\sum_{j:\, t_j \le \taurmst} \frac{d\hat M_i(t_j)}{\mathcal{Y}(t_j) - d(t_j)} \int_{t_j}^{\taurmst}\Skm(t)\,dt,
\]
and the same orthogonality of the increments, $d\hat M_i(t_j)$, across $j$ gives
\[
\frac{1}{n}\hatVar_n(\hat\psi_i) = \sum_{j:\, t_j \le \taurmst} \left(\int_{t_j}^{\taurmst}\Skm(t)\,dt\right)^{2} \frac{d(t_j)}{\mathcal{Y}(t_j)\left(\mathcal{Y}(t_j) - d(t_j)\right)},
\]
the usual Greenwood-type variance estimate of the RMST.

\subsection{Proof of Theorem~\ref{thm:xpp-unifc} (uniform consistency of the XPP-KM estimator)}\label{app:proof-xpp-unifc}

\emph{Idea.}
Conditional on the labeled data outside fold $j$, the $j$-th model is a fixed predictor, so the argument for Theorem~\ref{thm:pp-unifc} applies fold-by-fold.

\begin{proof}
We start with
\[
\Sxpp(t) = \underbrace{\Skm}_{\mathrm{(i)}} + \underbrace{\frac{1}{KN} \sum_{j=1}^K\sum_{i = 1}^N \hat{S}^{(j)}_{X'_i}(t)}_{\mathrm{(ii)}} - \underbrace{\frac{1}{n}\sum_{j=1}^K\sum_{i \in I_j} \hat{S}^{(j)}_{X_i}(t)}_{\mathrm{(iii)}}, 
\]
and follow the proof of uniform consistency of the prediction-powered Kaplan-Meier estimator (Theorem~\ref{thm:pp-unifc}), but additionally condition on each fold in the cross-fitting procedure to show that (ii) and (iii) uniformly cancel in the limit.

First, the Kaplan-Meier estimator (i) is uniformly consistent (Theorem~\ref{thm:pp-unifc}).
For (ii) and (iii), note that
\[
\mathrm{(ii)}-\mathrm{(iii)}=\frac{1}{K}\sum_{j=1}^K\left(\frac{1}{N}\sum_{i=1}^N\hat{S}^{(j)}_{X'_i}(t)-
\frac{1}{|I_j|}\sum_{i\in I_j}\hat{S}^{(j)}_{X_i}(t)
\right),
\]
using $|I_j|=n/K$.
We now condition on each of the $K$ fold to analyze the summands.
For fold $j$, condition on the out-of-fold training data, $ [n]\setminus I_j$.
Since $\hat S^{(j)}$ is now fixed, the class $\{x \mapsto \hat S^{(j)}_x(t): t \in [0,\tau]\}$ is universal Glivenko–Cantelli, as in the proof of Theorem~\ref{thm:pp-unifc}, and the Glivenko–Cantelli theorem gives, as $N\to\infty$,
\[
\sup_{t\in[0,\tau]}\left|\frac{1}{N}\sum_{i = 1}^N \hat{S}^{(j)}_{X'_i}(t)-\mathbb E\left[\hat{S}^{(j)}_X(t) \right] \right| \xrightarrow{p} 0,
\]
and, as $|I_j|=n/K\to\infty$,
\[
\sup_{t\in[0,\tau]}\left|\frac{1}{|I_j|}\sum_{i\in I_j}\hat{S}^{(j)}_{X_i}(t)-\mathbb E\left[\hat{S}^{(j)}_X(t)\right]\right| \xrightarrow{p} 0,
\]
where recall that since we are conditioning on the predictor, $\hat{S}^{(j)}$, the expectations are only over the covariates, $X$.
Combining the two sample means using the triangle inequality then gives
\begin{align*}
    \sup_{t\in[0,\tau]} \left| \frac{1}{N}\sum_{i=1}^N\hat{S}^{(j)}_{X'_i}(t) - \frac{1}{|I_j|}\sum_{i\in I_j}\hat{S}^{(j)}_{X_i}(t) \right| & \leq
\sup_{t\in[0,\tau]}\left|\frac{1}{N}\sum_{i = 1}^N \hat{S}^{(j)}_{X'_i}(t)-\mathbb E\left[\hat{S}^{(j)}_X(t) \right] \right| +
\sup_{t\in[0,\tau]}\left|\frac{1}{|I_j|}\sum_{i\in I_j}\hat{S}^{(j)}_{X_i}(t)-\mathbb E\left[\hat{S}^{(j)}_X(t)\right]\right| \xrightarrow{p} 0
\end{align*}
for $j=1, \dots, K$.
The quantity $\mathrm{(ii)}-\mathrm{(iii)}$ is the average of $K$ terms, each $o_p(1)$, so itself is also $o_p(1)$ (since $K$ is fixed):
\[
\sup_{t\in[0,\tau]}|\mathrm{(ii)}-\mathrm{(iii)}|
\le\frac{1}{K}\sum_{j=1}^K\sup_{t\in[0,\tau]}\left|\frac{1}{|I_j|}\sum_{i\in I_j}\hat{S}^{(j)}_{X_i}(t)
-\frac{1}{N}\sum_{i=1}^N\hat{S}^{(j)}_{X'_i}(t)\right|\xrightarrow{p}0.
\]
Combining (i) with $\mathrm{(ii)}-\mathrm{(iii)}$ by triangle inequality then gives
\[
\sup_{t \in [0,\tau]} \left|\Sxpp(t) - S(t)\right|\le\underbrace{\sup_{t \in [0,\tau]} \left|\Skm(t) - S(t)\right|}_{\xrightarrow{p} 0}+\underbrace{\sup_{t \in [0,\tau]} |\mathrm{(ii)} - \mathrm{(iii)}|}_{\xrightarrow{p} 0}\xrightarrow{p} 0.
\]
\end{proof}

\subsection{Proof of Theorem~\ref{thm:xpp-clt} (pointwise asymptotic normality of the XPP-KM estimator)}
\label{app:proof-xpp-clt}

\emph{Idea.} Conditioned on the out-of-fold data, the stability assumption lets us replace each fold's model with the expected model, $\bar S$, and a $o_p(1)$ remainder (Lemmas~\ref{lem:unlab} and~\ref{lem:lab}).
This reduces the estimator to the PP-KM estimator with $\bar S$ as the fixed predictor.
Since $\bar S$ changes with $n$, the Lindeberg-Feller central limit theorem is applied.

The proof follows that of Theorem~1 of \citet{zrnic2024cross}, with the Kaplan-Meier (KM) influence function in place of the outcome, and with Lemmas~\ref{lem:unlab} and~\ref{lem:lab} below (analogues of their Lemmas~1 and 2) proved by a conditional second-moment argument, which suffices because the predictions are bounded.
The lemmas show that, in the sample means of both the covariate-only and labeled predictions in Eq.~\eqref{eq:xppkm}, each fold's model, $\hat{S}^{(j)}$, can be replaced by the expected model, $\bar{S}$, with $o_p(1)$ remainders.
To give some intuition, first note that to characterize the cost of replacing $\hat{S}^{(j)}$ with $\bar{S}$, we need only focus on the fluctuations of their predictions around their respective means, because means cancel in the sample mean difference (Eq.~\eqref{eq:xpp-breakdown} below).
Recall that $\mathcal{D}_{-I_j}$ denotes the labeled data used to train the $j$-th model, together with any internal randomness of the training procedure, such that conditioning on $\mathcal{D}_{-I_j}$ fixes $\hat{S}^{(j)}$.
For covariates $x$, the remainder from the replacement can therefore be written as the difference of two centered predictions,
\begin{equation}
\label{eq:tilde-pred}
\tilde{S}^{(j)}_x(t)
= \left(\hat{S}^{(j)}_x(t)-\mathbb{E}\left[\hat{S}^{(j)}_X(t)\mid \mathcal{D}_{-I_j}\right]\right)
-\left(\bar{S}_x(t)-\mathbb{E}\left[\bar{S}_X(t)\right]\right).
\end{equation}
Conditional on $\mathcal{D}_{-I_j}$, this difference has mean zero, and its variance goes to zero by Assumption~\ref{ass:stability}:
\begin{equation}
\label{eq:tilde-props}
\mathbb{E}\left[\tilde{S}^{(j)}_X(t)\;\middle|\;\mathcal{D}_{-I_j}\right]=0,
\qquad
\Var\left(\tilde{S}^{(j)}_X(t)\;\middle|\;\mathcal{D}_{-I_j}\right)
=\Var\left(\hat{S}^{(j)}_X(t)-\bar{S}_X(t)\;\middle|\;\mathcal{D}_{-I_j}\right),
\end{equation}
where the second equality holds because the two quantities differ by the constant $\mathbb{E}[\hat{S}^{(j)}_X(t)\mid \mathcal{D}_{-I_j}]-\mathbb{E}[\bar{S}_X(t)]$.

Summing this quantity over the covariate-only individuals and over the $j$-th fold labeled individuals gives the two replacement remainders that the lemmas control,
\[
\tilde{S}^N_j(t) = \frac1{\sqrt N}\sum_{i=1}^{N} \tilde{S}^{(j)}_{X_i'}(t)
\qquad\text{and}\qquad
\tilde{S}^n_j(t)=\frac1{\sqrt n}\sum_{i\in I_j} \tilde{S}^{(j)}_{X_i}(t).
\]

\begin{lemma}\label{lem:unlab}
Under Assumption~\ref{ass:stability}, 
\[
\frac1K\sum_{j=1}^{K}\tilde{S}^N_j(t)\xrightarrow{p} 0.
\]
\end{lemma}

\begin{proof}
Since $X_1',\dots,X_N'$ are i.i.d.\ and independent of $\mathcal{D}_{-I_j}$, conditional on $\mathcal{D}_{-I_j}$, the summands of $\tilde{S}^N_j(t)$ are i.i.d.\ with mean zero and variance according to Eq.~\eqref{eq:tilde-props}. The quantity $\tilde{S}^N_j(t)$ then also has mean zero and conditional variance 
\[
\mathbb{E}\left[\tilde{S}^N_j(t)^2 \,\middle|\, \mathcal{D}_{-I_j}\right]
= \Var\left(\hat{S}^{(j)}_X(t)-\bar{S}_X(t) \,\middle|\, \mathcal{D}_{-I_j}\right).
\]
This conditional variance lies in $[0,1]$ by Assumption~\ref{ass:S_nonincr}, so by Assumption~\ref{ass:stability} and the bounded convergence theorem, its expectation over  datasets $\mathcal{D}_{-I_j}$ goes to zero.
The unconditional variance of $\tilde{S}^N_j(t)$ is then $\mathbb{E}[\tilde{S}^N_j(t)^2] = \mathbb{E}[\mathbb{E}[\tilde{S}^N_j(t)^2 \mid \mathcal{D}_{-I_j}]] \to 0$.
Summing over the $K$ folds, with $K$ fixed, gives the result.
\end{proof}

\begin{lemma}\label{lem:lab}
    Under Assumption~\ref{ass:stability}, 
    \[
    \sum_{j=1}^{K}\tilde{S}^n_j(t)\xrightarrow{p} 0.
    \]
\end{lemma}
\begin{proof}

Follow the arguments of Lemma~\ref{lem:unlab}, with the $N$ covariate-only individuals replaced by the $|I_j| = n/K$ labeled individuals in fold $j$, which are also i.i.d. and independent of $\mathcal{D}_{-I_j}$.
The scaling is also by $1/\sqrt n$ rather than $1/\sqrt{|I_j|}$, which yields
$\mathbb{E}[\tilde{S}^n_j(t)^2 \mid \mathcal{D}_{-I_j}] = \frac1K \Var(\hat{S}^{(j)}_X(t)-\bar{S}_X(t) \mid \mathcal{D}_{-I_j})$.
\end{proof}

We now give the proof of Theorem \ref{thm:xpp-clt}.

\begin{proof}
We start with Eq.~\eqref{eq:xppkm},
\[
\hat{S}^\mathrm{{XPP}}(t)
=\Skm(t) + \frac{1}{KN}\sum_{j=1}^{K}\sum_{i=1}^{N}\hat{S}^{(j)}_{X_i'}(t)-\frac1n\sum_{j=1}^{K}\sum_{i\in I_j}\hat{S}^{(j)}_{X_i}(t).
\]
Let $\nu_j(t) = \mathbb{E}[\hat{S}^{(j)}_X(t) \mid \mathcal{D}_{-I_j}]$ denote what we refer to as the $j$-th model's \emph{mean prediction}.
Subtracting $S(t)$ from both sides, and adding and subtracting the mean prediction for each fold gives
\begin{align}
\label{eq:xpp-breakdown}
\hat{S}^{\mathrm{XPP}}(t)-S(t) = \Skm(t) - S(t) & +\frac1{KN}\sum_{j=1}^K\sum_{i=1}^N\left(\hat{S}^{(j)}_{X_i'}(t)-\nu_j(t)\right) + \frac1n\sum_{j=1}^K\sum_{i\in I_j} \left(-\hat{S}^{(j)}_{X_i}(t)+\nu_j(t)\right).
\end{align}
Note that since
\[
\frac1{KN}\sum_{j=1}^K\sum_{i=1}^N \nu_j(t)= \frac1K\sum_{j=1}^K \nu_j(t)= \frac1n\sum_{j=1}^K\sum_{i\in I_j} \nu_j(t),
\]
the mean prediction terms in Eq.~\eqref{eq:xpp-breakdown} cancel exactly in the covariate-only and labeled sample means, for every $n$, $N$, and predictor.

Substituting the asymptotically linear representation of the KM estimator in Eq.~\eqref{eq:asymp-linear} gives
\begin{equation}
\label{eq:xpp-linear-app}
\begin{aligned}
\sqrt{n}(\hat{S}^{\mathrm{XPP}}(t) - S(t)) & = \frac{\sqrt{n}}{KN} \sum_{j = 1}^K \sum_{i = 1}^N \left(\hat{S}^{(j)}_{X_i'}(t) - \nu_j(t)\right) \\ & + \frac{1}{\sqrt{n}}\sum_{j = 1}^K \sum_{i \in I_j} \left(\phi_i(t) - \hat{S}^{(j)}_{X_i}(t) + \nu_j(t) \right) + o_p(1),
\end{aligned}
\end{equation}
where the influence function, $\phi_i(t)$, is defined in Eq.~\eqref{eq:km-if}.
By Lemma~\ref{lem:unlab}, in the first average in Eq.~\eqref{eq:xpp-linear-app}, the mean of the $K$ mean predictions can be replaced by the expected predictor's prediction:
\begin{equation}
\label{eq:xpp-unlab-replace}
\frac{1}{K\sqrt{N}} \sum_{j = 1}^K \sum_{i = 1}^N \left(\hat{S}^{(j)}_{X_i'}(t) - \nu_j(t)\right) = \frac{1}{\sqrt N} \sum_{i = 1}^N \left(\bar{S}_{X_i'}(t) - \mathbb{E}[\bar{S}_X(t)] \right) + o_p(1),
\end{equation}
which is given by Lemma~\ref{lem:unlab} rearranged using \eqref{eq:tilde-pred}.
Similarly, by Lemma~\ref{lem:lab},
\[
\frac{1}{\sqrt{n}} \sum_{j = 1}^K \sum_{i\in I_j} \left(\hat{S}^{(j)}_{X_i}(t) - \nu_j(t)\right) = \frac{1}{\sqrt n} \sum_{i = 1}^{n} \left(\bar S_{X_i}(t) - \mathbb{E}[\bar{S}_X(t)] \right) + o_p(1)
\]
and therefore
\begin{equation}
\label{eq:xpp-lab-replace}
\frac{1}{\sqrt{n}}\sum_{j=1}^K\sum_{i\in I_j} \left(\phi_i(t)-\hat{S}^{(j)}_{X_i}(t)+\nu_j(t)\right) =\frac1{\sqrt n}\sum_{i=1}^n \left(\phi_i(t) - \bar S_{X_i}(t) + \mathbb{E}[\bar{S}_X(t)]\right) + o_p(1).
\end{equation}
Substituting Eq.~\eqref{eq:xpp-unlab-replace} and Eq.~\eqref{eq:xpp-lab-replace} into Eq.~\eqref{eq:xpp-linear-app} gives
\begin{equation}
\label{eq:xpp-two-sums}
\sqrt{n}(\hat{S}^{\mathrm{XPP}}(t)-S(t))
= \frac1{\sqrt n}\sum_{i=1}^n \left(\phi_i(t) - \bar S_{X_i}(t) + \mathbb{E}[\bar{S}_X(t)]\right)
+ \sqrt{\frac nN} \cdot \frac1{\sqrt N}\sum_{i=1}^N \left(\bar{S}_{X_i'}(t)-\mathbb{E}[\bar{S}_X(t)]\right)
+ o_p(1).
\end{equation}
The two averages in Eq.~\eqref{eq:xpp-two-sums} are computed from the labeled and covariate-only
data, so are independent, within each average the   summands are i.i.d.\ and mean-zero with variances $\sigma_{\phi - \bar{S}}^2(t) = \Var(\phi(t)-\bar S_X(t))$ and $\sigma_{\bar{S}}^2(t)=\Var(\bar{S}_X(t))$, respectively.
To apply a central limit theorem, note that since $\bar{S}$ is the expected fitted predictor over training sets of size $n - n/K$, it depends on $n$, as do $\sigma_{\bar{S}}^2(t)$ and $\sigma_{\phi - \bar{S}}^2(t)$.
The right-hand side of Eq.~\eqref{eq:xpp-two-sums} is therefore a sum of independent, mean-zero terms whose distribution changes with $n$ (a triangular array), so we apply the Lindeberg--Feller central limit theorem, first checking its two conditions.
First, its variance,
\[
\sigma_{\phi - \bar{S}}^2(t) + \frac nN \, \sigma_{\bar{S}}^2(t),
\]
differs from $\sigma_{\mathrm{XPP}}^2(t)$ by
$\left(\frac nN - p\right)\sigma_{\bar{S}}^2(t) \rightarrow 0$, since $n/N \rightarrow p$ and
$\sigma_{\bar{S}}^2(t)$ is bounded, so both converge to the same limit, $\sigma^2_\infty(t) = p\lim_n\sigma^2_{\bar S}(t) + \lim_n\sigma^2_{\phi-\bar S}(t)$, which is positive by assumption.
Second, the summands are bounded by a constant that does not depend on $n$ or $N$, since $\bar{S}_x(t) \in [0,1]$ by Assumption~\ref{ass:S_nonincr} and $\phi_i(t)$ is bounded by Assumptions~\ref{ass:indep_cens}--\ref{ass:risk_set_positivity}.
With $N \sim n/p$, every term is therefore $O(n^{-1/2})$, so for every $\varepsilon > 0$ no term exceeds $\varepsilon$ in absolute value for large $n$, and the Lindeberg condition holds trivially.
Therefore, the sum converges in distribution to $\mathcal N(0, \sigma^2_\infty(t))$, and so does $\sqrt{n}(\hat{S}^{\mathrm{XPP}}(t) - S(t))$, by Slutsky's theorem for the $o_p(1)$ remainder.
Finally, since $\sigma^2_{\mathrm{XPP}}(t) \to \sigma^2_\infty(t) > 0$,
\begin{align*}
\frac{\sqrt{n}(\hat{S}^{\mathrm{XPP}}(t)-S(t))}{\sigma_\mathrm{XPP}(t)}  \xrightarrow{d} \mathcal N(0,1).
\end{align*}
\end{proof}

\begin{remark}
In the terminology of the cross-fitting analysis of \cite{kennedy2024semiparametric}, Lemmas~\ref{lem:unlab} and~\ref{lem:lab} control the empirical process terms; because each $\hat{S}^{(j)}$ is trained without the $j$-th fold, this requires no Donsker or entropy condition on the class of fitted survival functions.
The means that cancel exactly in Eq.~\eqref{eq:xpp-breakdown} play the role of the second-order remainder term, which ordinarily must be controlled by rate conditions on the nuisance estimator.
Here, it vanishes because the prediction-powered correction in Eq.~\eqref{eq:xppkm} has mean zero for any predictor.
The predictor therefore needs neither a complexity nor a rate condition, only stability (Assumption~\ref{ass:stability}).
\end{remark}

\subsection{Proof of consistency of the XPP-KM variance estimator in Eq.~\eqref{eq:xpp-var-est}}
\label{app:proof-xpp-var}

\emph{Idea.}
Stability makes the cross-fitted predictions close to the expected predictions in mean square, and empirical variances are stable under perturbations that are small in mean square (Eq.~\eqref{eq:transfer}), so each term converges to its population counterpart.

\begin{assumption}
\label{ass:stability2}
    For every $t\in[0,\tau]$, as $n \to \infty$,
    \[
    \mathbb{E}\left[\left(\hat{S}^{(1)}_X(t)-\bar{S}_X(t)\right)^2\big|\mathcal{D}_{-I_1}\right]\xrightarrow{p}0.
    \]
    where the expectation is taken over a new $X\sim P_X$, holding the training sample $\mathcal{D}_{-I_1}$ and any internal randomness of the training algorithm fixed.
    This statement replaces the conditional variance in Assumption~\ref{ass:stability} with a conditional second moment, further constraining the conditional mean of $\hat{S}^{(1)}_X(t)-\bar{S}_X(t)$.
\end{assumption}

\begin{proof}
We show that each of the two terms in Eq.~\eqref{eq:xpp-var-est} converges to its population counterpart, $\frac nN \sigma^2_{\bar S}(t)$ and $\sigma^2_{\phi - \bar S}(t)$, as defined in Theorem~\ref{thm:xpp-clt}.
For each term, we first replace estimated quantities by idealized ones, namely, the expected predictor $\bar S$ and the influence functions $\phi_i(t)$, by showing that the two are close in mean square, and then apply a weak law to the idealized term.
We use throughout that $\hat S^{(j)}_x(t), \bar S_x(t) \in [0,1]$ by Assumption~\ref{ass:S_nonincr},  that $\phi_i(t)$ is bounded on $[0,\tau]$ under Assumptions~\ref{ass:indep_cens}--\ref{ass:risk_set_positivity}, and the following two facts.

First, let $A_i, B_i$, $i \le m$, be arrays with $\frac{1}{m}\sum_i (A_i - B_i)^2 \xrightarrow{p} 0$ and
$\frac{1}{m}\sum_i B_i^2 = O_p(1)$. Then
\begin{equation}
  \left|\widehat\Var_m(A) -\widehat\Var_m(B)\right|\xrightarrow{p} 0 .
  \label{eq:transfer}
\end{equation}
Indeed, writing $\widehat\Var_m(A) = \tfrac{1}{m}\sum_i A_i^2 - \left(\tfrac{1}{m}\sum_i A_i\right)^2$, the Cauchy-Schwarz inequality bounds the difference of second moments by $\left(\tfrac{1}{m}\sum_i (A_i - B_i)^2\right)^{1/2}\left(\tfrac{1}{m}\sum_i (A_i + B_i)^2\right)^{1/2}$, whose second factor is $O_p(1)$ by the two hypotheses; the difference of squared means is bounded in the same way after applying Jensen's inequality. 

Second, the mean-squared distances below are all controlled by
\[
  W^{(j)}_n(t)= \E\left[\left(\hat S^{(j)}_X(t) - \bar S_X(t)\right)^2 \,\Big|\, \mathcal{D}_{-I_j}\right],
\]
so that Assumption~\ref{ass:stability2} states $W^{(1)}_n(t) \xrightarrow{p} 0$.
As in the proof of Lemma~\ref{lem:unlab}, $W^{(j)}_n(t)$ has the same distribution for every $j$ and lies in $[0,1]$, so $\E[W^{(j)}_n(t)] \to 0$ for every $j$.

Turning to the covariate-only term of Eq.~\eqref{eq:xpp-var-est}, each covariate-only individual is scored by the same fold-averaged predictor, and $X'_i$ is independent of $\mathcal{D}_{-I_j}$ for every $j$.
Hence, by Jensen's inequality over the $K$ folds and then conditioning on the training data,
\[
  \E\!\left[\frac{1}{N}\sum_{i=1}^{N}\left(\hat S^{\mathrm{avg}}_{X'_i}(t) - \bar S_{X'_i}(t)\right)^2\right]\le\; \frac{1}{K}\sum_{j=1}^{K} \E\left[W^{(j)}_n(t)\right] \;\longrightarrow\; 0 ,
\]
so the average on the left is $o_p(1)$ by Markov's inequality.
Since $\tfrac{1}{N}\sum_i \bar S^2_{X'_i}(t) \le 1$, applying Eq.~\eqref{eq:transfer} gives $\widehat\Var_N\left(\hat S^{\mathrm{avg}}_{X'_i}(t)\right)= \widehat\Var_N\left(\bar S_{X'_i}(t)\right) + o_p(1)$. 
The $\bar S_{X'_i}(t)$ are i.i.d.\ and bounded in $[0,1]$, so a weak law for triangular arrays gives $\widehat\Var_N(\bar S_{X'_i}(t)) - \sigma^2_{\bar S}(t) \xrightarrow{p} 0$. 
Multiplying by $n/N$, which is bounded, preserves this.

For the labeled-only term in Eq.~\eqref{eq:xpp-var-est}, write
\[
R_i(t) = \hat\phi_i(t) - \hat S^{(j(i))}_{X_i}(t),\qquad R^\star_i(t) = \phi_i(t) - \bar S_{X_i}(t),
\]
for the labeled residuals and their idealized counterparts, and decompose the residual error as
\[
  R_i(t) - R^\star_i(t) = \left(\hat\phi_i(t) -\phi_i(t)\right) - \left(\hat S^{(j(i))}_{X_i}(t) - \bar S_{X_i}(t)\right).
\]
Bound $\tfrac{1}{n}\sum_i (R_i(t) - R^\star_i(t))^2$ by twice the sum of the two corresponding averages. 
The first is at most $\max_{i \le n} |\hat\phi_i(t) - \phi_i(t)|^2$, which is $o_p(1)$. 
For the second, conditioning on $\mathcal{D}_{-I_j}$, the covariates $\{X_i\}_{i \in I_j}$ are i.i.d.\ and independent of $\mathcal{D}_{-I_j}$, so using $|I_j| = n/K$,
\[
  \E\left[\frac{1}{n}\sum_{j=1}^{K}\sum_{i \in I_j}\left(\hat S^{(j)}_{X_i}(t) - \bar S_{X_i}(t)\right)^2\right]= \frac{1}{K}\sum_{j=1}^{K} \E\left[W^{(j)}_n(t)\right] \rightarrow 0,
\]
so $\tfrac{1}{n}\sum_i (R_i(t) - R^\star_i(t))^2 \xrightarrow{p} 0$. 
The side condition in \eqref{eq:transfer} holds because the $R^\star_i(t)$ are bounded, so $\tfrac{1}{n}\sum_i (R^\star_i(t))^2$ is bounded by a constant.
Applying \eqref{eq:transfer} gives $\widehat\Var_n(R_i(t)) = \widehat\Var_n(R^\star_i(t)) + o_p(1)$, and since the $R^\star_i(t)$ are i.i.d., a weak law for triangular arrays gives $\widehat\Var_n(R^\star_i(t)) - \sigma^2_{\phi - \bar S}(t) \xrightarrow{p} 0$.

Adding the two terms gives the claim.
\end{proof}

\subsection{Proof of Corollary~\ref{cor:alg1-coverage} (asymptotic validity of AI-KM intervals from Algorithm~\ref{alg:xpp-km})}
\label{app:proof-cor-alg1}

\emph{Idea.}
Asymptotic normality holds with the limiting weight, $\lambda^\star$.
The estimated weight $\hat\lambda$ is consistent, and because the estimator is linear in $\lambda$, plugging in $\hat\lambda$ costs only $o_p(n^{-1/2})$.
Finally, clipping, the $\log(-\log)$ transformation, and rearrangement are asymptotically inactive.

\begin{proof}

We use three facts throughout.
First, for every $\lambda \in \mathbb{R}$, the asymptotic variance in Eq.~\eqref{eq:xpp-tuned-avar} is bounded below by a positive constant that does not depend on $\lambda$:
\begin{align}
\label{eq:sigma-lower-bound}
    \sigma^2_{\mathrm{XPP},\lambda}(t) \geq \Var\!\left(\phi(t) - \E[\phi(t) \mid X]\right) > 0,
\end{align}
where the first inequality holds because $\phi(t) - \lambda \bar{S}_X(t) = \left(\phi(t) - \E[\phi(t) \mid X]\right) + \left(\E[\phi(t) \mid X] - \lambda \bar{S}_X(t)\right)$, and the first summand has conditional mean zero given $X$ and is therefore uncorrelated with the second, and the second inequality holds by assumption.
Second, Assumption~\ref{ass:stability2} implies Assumption~\ref{ass:stability}, since a conditional second moment bounds the corresponding conditional variance, so Lemmas~\ref{lem:unlab} and~\ref{lem:lab} apply.
Third, for each $s \in [0,\tau]$, the same arguments of the consistency proof for the variance estimator in Eq.~\eqref{eq:xpp-var-est} (Appendix~\ref{app:proof-xpp-var}) show that each of the following empirical variances is within $o_p(1)$ of its population version: $\hatVar_{N}(\hat{S}^\mathrm{avg}_{X'_i}(s))$ of $\sigma^2_{\bar S}(s)$, $\hatVar_n(\hat\phi_i(s))$ of $\sigma^2_{\mathrm{KM}}(s)$, $\hatVar_n(\hat\phi_i(s) - \hat S^{(j(i))}_{X_i}(s))$ of $\sigma^2_{\phi - \bar S}(s)$, and $\hatVar_n(\hat S^{(j(i))}_{X_i}(s))$ of $\sigma^2_{\bar S}(s)$.
Then by the polarization identity, $\hatCov_n(A_i, B_i) = \frac{1}{2}\{\hatVar_n(A_i) + \hatVar_n(B_i) - \hatVar_n(A_i - B_i)\}$, it follows that
\begin{equation*}
\hatCov_n\left(\hat\phi_i(s), \hat S^{(j(i))}_{X_i}(s)\right) - \Cov\left(\phi(s), \bar S_X(s)\right) \xrightarrow{p} 0.
\end{equation*}


\emph{Step 1: Central limit theorem for deterministic, bounded $\lambda_n$.}
The population minimizer $\lambda^\star$ in Eq.~\eqref{eq:lambda-star-xpp} is well-defined and bounded uniformly in $n$ for all large $n$: its denominator is at least a positive constant for all large $n$, since $\liminf_{n}\int_0^\tau \sigma^2_{\bar S}(s)\,ds > 0$ by assumption, and its numerator is bounded, since $\phi(s)$ is bounded on $[0,\tau]$ and $\bar S_x(s) \in [0,1]$.
Let $\bar\lambda^\star = \min\{1, \max\{0, \lambda^\star\}\}$ denote its clipped version, which is deterministic, lies in $[0,1]$, and depends on $n$ because $\bar S$ is the expected predictor over training sets of size $n - n / K$.

Consider the deterministic sequence, $\lambda_n = \bar\lambda^\star$.
Following the proof of Theorem~\ref{thm:xpp-clt}, the expansion in Eq.~\eqref{eq:xpp-linear-app} holds for $\hat S^{\mathrm{XPP},\lambda_n}(t)$ in Eq.~\eqref{eq:xppkm-tuned} with the prediction terms multiplied by $\lambda_n$, and Lemmas~\ref{lem:unlab} and~\ref{lem:lab}, multiplied by $\lambda_n$, replace $\hat{S}^{(j)}$ by $\bar{S}$ exactly as in Eqs.~\eqref{eq:xpp-unlab-replace}--\eqref{eq:xpp-two-sums}.
This yields a sum of independent, mean-zero terms that are each $O(n^{-1/2})$ uniformly in $n$, with variance $\frac nN\lambda_n^2\sigma^2_{\bar S}(t) + \Var(\phi(t) - \lambda_n\bar S_X(t))$, which differs from $\sigma^2_{\mathrm{XPP},\lambda_n}(t)$ by $(\frac nN - p)\lambda_n^2\sigma^2_{\bar S}(t) \to 0$.
By the Lindeberg--Feller theorem, normalized by the standard deviation of the sum, which is bounded away from zero by Eq.~\eqref{eq:sigma-lower-bound}, and Slutsky's theorem,
\begin{align}
\label{eq:tuned-star-clt}
    \frac{\sqrt n\left(\hat S^{\mathrm{XPP},\lambda^\star}(t)-S(t)\right)}{\sigma_{\mathrm{XPP},\lambda^\star}(t)} \xrightarrow{d}\mathcal N(0, 1).
\end{align}

\emph{Step 2: Consistency of the estimate $\hat\lambda$.}
We next show that $\hat\lambda - \lambda^\star = o_p(1)$.
Let $\tilde\lambda$ denote the unclipped weight given by Eq.~\eqref{eq:lambda-hat-xpp}, and let $\hat\lambda = \min\{1, \max\{0, \tilde\lambda\}\}$ denote the clipped weight used by Algorithm~\ref{alg:xpp-km}.
By the third fact above, the integrands of $\tilde\lambda$ are, for each $s$, within $o_p(1)$ of those of $\lambda^\star$.
Since they are also uniformly bounded with probability tending to one---by Assumption~\ref{ass:risk_set_positivity} and uniform consistency of $\Skm(t)$ and $\Gkm(t)$ on $[0, \tau]$, such that $\sup_{s \leq \tau}\max_{i \leq n}|\hat\phi_i(s)|$ is bounded with probability tending to one---dominated convergence, together with $n/N \to p$, means that the integrals in $\tilde\lambda$ are within $o_p(1)$ of the corresponding ones in $\lambda^\star$.
We therefore have that $\tilde\lambda - \lambda^\star = o_p(1)$.
Finally, since clipping to $[0,1]$ does not increase distances, $|\hat\lambda - \bar\lambda^\star| \le |\tilde\lambda - \lambda^\star|$, so $\hat\lambda \xrightarrow{p} \bar\lambda^\star$.


\emph{Step 3: Plugging in $\hat\lambda$.}
Since the estimator is linear in $\lambda$,
\[
\sqrt{n}\left(\hat S^{\mathrm{XPP},\hat\lambda}(t) - \hat S^{\mathrm{XPP},\bar\lambda^\star}(t)\right)= (\hat\lambda - \bar\lambda^\star) \, \sqrt{n}\left(\frac{1}{KN}\sum_{j=1}^K\sum_{i=1}^N \hat S^{(j)}_{X'_i}(t) - \frac{1}{n}\sum_{j=1}^K\sum_{i \in I_j}\hat S^{(j)}_{X_i}(t)\right).
\]
Adding and subtracting $\nu_j(t)$, which cancels exactly as in Eq.~\eqref{eq:xpp-breakdown}, and applying Lemmas~\ref{lem:unlab} and~\ref{lem:lab} as in Eqs.~\eqref{eq:xpp-unlab-replace}--\eqref{eq:xpp-lab-replace}, the last factor equals $\sqrt{n/N}\,N^{-1/2}\sum_{i=1}^N(\bar S_{X'_i}(t) - \E[\bar S_X(t)]) - n^{-1/2}\sum_{i=1}^n(\bar S_{X_i}(t) - \E[\bar S_X(t)]) + o_p(1)$, which is $O_p(1)$ by Chebyshev's inequality, since $\bar S_x(t) \in [0,1]$; the display is therefore $o_p(1)$.
Moreover, by expanding the empirical variance of the difference, the variance estimator in Eq.~\eqref{eq:xpp-tuned-var-est} is $\hat\sigma^2_{\mathrm{XPP},\lambda}(t) = \hatVar_n(\hat\phi_i(t)) - 2\lambda\hatCov_n(\hat\phi_i(t), \hat S^{(j(i))}_{X_i}(t)) + \lambda^2\{\frac{n}{N}\hatVar_N(\hat S^{\mathrm{avg}}_{X'_i}(t)) + \hatVar_n(\hat S^{(j(i))}_{X_i}(t))\}$, and $\sigma^2_{\mathrm{XPP},\lambda}(t) = \sigma^2_{\mathrm{KM}}(t) - 2\lambda\Cov(\phi(t), \bar S_X(t)) + \lambda^2(1 + p)\sigma^2_{\bar S}(t)$.
These are quadratics in $\lambda$ whose coefficients differ by $o_p(1)$, by the third fact above and $n/N \to p$.
Since $\hat\lambda - \bar\lambda^\star = o_p(1)$ and both lie in $[0,1]$, $\hat\sigma^2_{\mathrm{XPP},\hat\lambda}(t) - \sigma^2_{\mathrm{XPP},\bar\lambda^\star}(t) = o_p(1)$.
Combining with Eqs.~\eqref{eq:tuned-star-clt} and~\eqref{eq:sigma-lower-bound} by Slutsky's theorem,
\[
\frac{\sqrt{n}\left(\hat S^{\mathrm{XPP},\hat\lambda}(t) - S(t)\right)}{\hat\sigma_{\mathrm{XPP},\hat\lambda}(t)} \xrightarrow{d} \mathcal{N}(0, 1),
\]
so the Wald interval $\hat S^{\mathrm{XPP},\hat\lambda}(t) \pm z_{1-\alpha/2}\,\hat\sigma_{\mathrm{XPP},\hat\lambda}(t)/\sqrt{n}$ has asymptotic coverage $1-\alpha$.

\emph{Step 4: Clipping, transformation, and rearrangement.}
Since $0 < S(t) < 1$ and $\hat S^{\mathrm{XPP},\hat\lambda}(t)$ is consistent by Step 3, $\hat S^{\mathrm{XPP},\hat\lambda}(t)$ lies in $(0,1)$ with probability tending to one, so the $[0,1]$-clipping is inactive in the limit, and the log-log transformation preserves validity by the delta method.
Hence the interval $[l(t), u(t)]$ given by Algorithm~\ref{alg:xpp-km} evaluated at $t$, before the rearrangement step, satisfies
\begin{equation}
\label{eq:cor1-pre}
\lim_{\substack{n, N\to\infty \\ n / N \to p}} \mathbb{P}\left(S(t) \in [l(t), u(t)]\right) = 1 - \alpha.
\end{equation}
Finally, rearrangement is asymptotically inactive.
(\citet{Chernozhukov2009-sf} show that rearrangement does not reduce simultaneous coverage, but the intervals here are pointwise, so the argument differs.)
At each grid point $t_m \in \mathcal{T}$, the steps above give $\hat S^{\mathrm{XPP},\hat\lambda}(t_m) - S(t_m) = O_p(n^{-1/2})$ and $\hat\sigma_{\mathrm{XPP},\hat\lambda}(t_m) = O_p(1)$, so, since $0 < S(t_m) < 1$, both $l(t_m)$ and $u(t_m)$ converge in probability to $S(t_m)$.
Since $\mathcal{T}$ is finite and we assume $S$ is strictly decreasing on it, with probability tending to one the bounds are already non-increasing over $\mathcal{T}$, so rearrangement leaves them unchanged, and Eq.~\eqref{eq:cor1-pre} gives the result.
\end{proof} 

\subsection{Proof of Corollary~\ref{cor:median} (asymptotic validity of AI-powered median intervals from Algorithm~\ref{alg:xpp-median})}
\label{app:proof-cor-median}
\begin{proof}
Since $\theta_\mathrm{med} \in [0,\tau]$, Eq.~\eqref{eq:median-ci} gives $\theta_\mathrm{med} \in I^{\mathrm{XPP},\hat\lambda}_\mathrm{med}$ if and only if $0.5 \in [l(\theta_\mathrm{med}), u(\theta_\mathrm{med})]$, and since $S(\theta_\mathrm{med}) = 0.5$,
\[
\mathbb{P}\left(\theta_\mathrm{med} \in I^{\mathrm{XPP},\hat\lambda}_\mathrm{med}\right)
= \mathbb{P}\left(S(\theta_\mathrm{med}) \in [l(\theta_\mathrm{med}), u(\theta_\mathrm{med})]\right).
\]
Since $S(\theta_\mathrm{med}) = 0.5 \in (0, 1)$ and $\Var(\phi(\theta_\mathrm{med}) - \E[\phi(\theta_\mathrm{med}) \mid X]) > 0$, Eq.~\eqref{eq:cor1-pre} in the proof of Corollary~\ref{cor:alg1-coverage}, applied at $t = \theta_\mathrm{med}$, shows that the right-hand side converges to $1 - \alpha$.
\end{proof}

\subsection{Proof of Corollary~\ref{cor:pprmst} (asymptotic validity of AI-powered RMST intervals from Algorithm~\ref{alg:xpp-RMST})}
\label{app:proof-cor-rmst}

\begin{proof}
For fixed $\lambda$, subtracting $\theta_\mathrm{mean} = \int_0^{\taurmst} S(t)\,dt$ from both sides of the AI-powered RMST estimator in Eq.~\eqref{eq:mean-pp} gives
\[
\hat\theta^{\mathrm{XPP},\lambda}_\mathrm{mean} - \theta_\mathrm{mean}
= \left(\hat\theta^\mathrm{KM}_\mathrm{mean} - \theta_\mathrm{mean}\right)
+ \lambda\left(\frac{1}{N}\sum_{i=1}^N \hat\mu^{\mathrm{avg}}_{X'_i} - \frac{1}{n}\sum_{i=1}^n \hat\mu^{(j(i))}_{X_i}\right).
\]
By Eq.~\eqref{eq:rmst-km-linear}, $\sqrt{n}(\hat\theta^\mathrm{KM}_\mathrm{mean} - \theta_\mathrm{mean}) = n^{-1/2}\sum_{i=1}^n \psi_i + o_p(1)$, where the $\psi_i = \int_0^{\taurmst}\phi_i(t)\,dt$ are i.i.d., mean zero, and bounded, since $\phi_i(t)$ is bounded on $[0,\taurmst]$.
Our estimator therefore has the same structure as the power-tuned XPP-KM estimator at a fixed time $t$, with $\Skm(t)$, $\phi_i(t)$, $\hat\phi_i(t)$, $\hat S^{(j)}_x(t)$, and $\bar S_x(t)$ replaced by $\hat\theta^\mathrm{KM}_\mathrm{mean}$, $\psi_i$, $\hat\psi_i$, $\hat\mu^{(j)}_x$, and $\bar\mu_x$, respectively.
We now verify that the ingredients of the proof of Corollary~\ref{cor:alg1-coverage} continue to hold after this replacement.

The scalar predictions are bounded, $\hat\mu^{(j)}_x, \bar\mu_x \in [0,\taurmst]$ for all $x$, by Assumption~\ref{ass:S_nonincr}.
They also satisfy the stability condition: with $W^{(1)}_n(t)$ as in the proof of consistency of the variance estimator in Eq.~\eqref{eq:xpp-var-est}, the Cauchy--Schwarz inequality and Fubini's theorem give
\[
\mathbb{E}\left[\left(\hat\mu^{(1)}_X - \bar\mu_X\right)^2 \,\middle|\, \mathcal{D}_{-I_1}\right] \le \taurmst \int_0^{\taurmst} W^{(1)}_n(t)\,dt,
\]
and since $0 \le W^{(1)}_n(t) \le 1$ and $\mathbb{E}[W^{(1)}_n(t)] \to 0$ for every $t \in [0,\taurmst]$ by Assumption~\ref{ass:stability2}, dominated convergence gives $\mathbb{E}[\int_0^{\taurmst} W^{(1)}_n(t)\,dt] \to 0$.
Hence the integrated predictions satisfy Assumption~\ref{ass:stability2}, and therefore also Assumption~\ref{ass:stability}.
The estimated influence functions are uniformly consistent, since $|\hat\psi_i - \psi_i| \le \taurmst \sup_{t \in [0,\taurmst]}|\hat\phi_i(t) - \phi_i(t)|$ implies $\max_{i \le n}|\hat\psi_i - \psi_i| \xrightarrow{p} 0$.
As in Eq.~\eqref{eq:sigma-lower-bound}, the asymptotic variance is bounded away from zero, $\sigma^2_{\mathrm{mean},\lambda} \ge \Var(\psi - \mathbb{E}[\psi \mid X]) > 0$ for all $\lambda$.

With these ingredients, the proof of Corollary~\ref{cor:alg1-coverage} applies with the replacements above, with $\lambda^\star_{\mathrm{RMST}}$ as in Eq.~\eqref{eq:lambda-star-rmst} and $\bar\lambda^\star_{\mathrm{RMST}} = \min\{1,\max\{0,\lambda^\star_{\mathrm{RMST}}\}\}$ in place of $\lambda^\star$ and $\bar\lambda^\star$, and with the integrals over $s$ in the tuning weight replaced by the corresponding scalar moments; the population denominator, $(1+p)\Var(\bar\mu_X)$, is bounded away from zero by assumption. This gives
\[
\frac{\sqrt{n}\left(\hat\theta^{\mathrm{XPP},\hat\lambda}_\mathrm{mean} - \theta_\mathrm{mean}\right)}{\hat\sigma_{\mathrm{mean},\hat\lambda}} \xrightarrow{d} \mathcal{N}(0,1).
\]
\end{proof}

\end{document}

%% file: defs.tex
\usepackage{amsmath,amsthm,amsfonts,amssymb}
\usepackage{bm, bbm}
\usepackage[pdftex]{graphicx}
\usepackage{xcolor,xparse}
\usepackage{subcaption}
\usepackage{multirow}
\usepackage{makecell}
\usepackage{algpseudocode, algorithm}  
\usepackage{hyperref}
\usepackage{mathtools}
\usepackage{ifthen}
\mathtoolsset{showonlyrefs=false}
\usepackage{booktabs} \usepackage{tabularx}

\algnewcommand\algorithmicinput{\textbf{Input:}}
\algnewcommand\algorithmicoutput{\textbf{Output:}}
\algnewcommand\Input{\item[\algorithmicinput]}
\algnewcommand\Output{\item[\algorithmicoutput]}

\newcommand{\E}{\mathbb{E}}

\newcommand{\Var}{\mathrm{Var}}
\newcommand{\hatVar}{\widehat{\mathrm{Var}}}
\newcommand{\Cov}{\mathrm{Cov}}
\newcommand{\hatCov}{\widehat{\mathrm{Cov}}}
\newcommand{\indep}{\perp \!\!\!\! \perp}

\newtheorem{theorem}{Theorem}
\newtheorem{corollary}{Corollary}
\newtheorem{lemma}{Lemma}
\newtheorem*{remark}{Remark}

\newtheorem{proposition}{Proposition}
\newtheorem{assumption}{Assumption}

\newcommand{\Skm}{\hat{S}^{\mathrm{KM}}}
\newcommand{\Gkm}{\hat{G}^{\mathrm{KM}}}
\newcommand{\Spp}{\hat{S}^{\mathrm{PP}}}
\newcommand{\Sxpp}{\hat{S}^{\mathrm{XPP}}}
\newcommand{\taurmst}{\tau_\mathrm{mean}}